\documentclass{article}

\usepackage[margin=1in]{geometry}
\usepackage[T1]{fontenc}
\usepackage{amsmath, amssymb, amsthm, mathtools}
\usepackage[cal=euler]{mathalpha}
\usepackage{cochineal}
\usepackage{microtype}
\usepackage{graphicx}
\usepackage[numbers,sort&compress]{natbib}
\usepackage{hyperref}
\usepackage{booktabs}
\usepackage{placeins}
\usepackage{algorithm}
\usepackage[noend]{algpseudocode}
\algrenewcommand\algorithmicrequire{\textbf{Input:}}
\algrenewcommand\algorithmicensure{\textbf{Output:}}
\newcommand{\algphase}[1]{\Statex\hskip-\dimexpr\labelwidth+\labelsep\relax\textbf{#1}}
\usepackage{xcolor}

\newcommand{\akshay}[1]{}
\newcommand{\vac}[1]{}

\newtheorem{theorem}{Theorem}[section]
\newtheorem{proposition}[theorem]{Proposition}
\newtheorem{lemma}[theorem]{Lemma}
\newtheorem{corollary}[theorem]{Corollary}

\newcommand{\R}{\mathbb{R}}
\newcommand{\norm}[1]{\lVert #1 \rVert}
\newcommand{\inner}[2]{\langle #1, #2 \rangle}

\newcommand{\KL}[2]{\mathrm{KL}(#1 \,\|\, #2)}

\makeatletter
\providecommand{\bvapx@title}{}
\AtBeginDocument{\@ifundefined{@title}{}{\global\let\bvapx@title\@title}}
\newcommand{\appendixtitle}{%
  \clearpage
  \phantomsection
  \begin{center}
    {\LARGE\bfseries Appendices to ``\bvapx@title''\par}%
  \end{center}
  \vspace{1.5\baselineskip}%
}
\makeatother

\title{Steering and certified editing with nearest prototypes}
\author{Akshay Balsubramani \\ {\small \texttt{akshay@vac.bio}}}
\date{}

\allowdisplaybreaks[2]
\AtBeginDocument{%
  \setlength{\abovedisplayskip}{6pt plus 2pt minus 2pt}%
  \setlength{\belowdisplayskip}{6pt plus 2pt minus 2pt}%
  \setlength{\abovedisplayshortskip}{3pt plus 1pt minus 1pt}%
  \setlength{\belowdisplayshortskip}{3pt plus 1pt minus 1pt}%
}

\providecommand{\akshay}[1]{}\renewcommand{\akshay}[1]{}\providecommand{\vac}[1]{}\renewcommand{\vac}[1]{}
\begin{document}
\maketitle

\begin{abstract}
Editing a fact in a language model, or steering its hidden states, can disturb answers that should stay the same.
We limit this with a few stored points in the model's representation space, called prototypes.
To edit a fact, we store points for its subject and a vector that brings out the new answer. A vector is added only where a text's representation comes close to a stored point, and it is the vector of the nearest one.
Each point's radius is half its distance to the closest reference text whose predictions must not change, so no radius is trained or tuned.
One run of the unedited model shows which prompts are reached by an edit. All others are certified: up to rounding, their predictions stay the same, so only the reached ones need a new test.
After $2{,}000$ CounterFact edits, Llama-3-8B-Instruct prefers the new answer to the old one on $96\%$ of rephrased questions, and its score on questions about related subjects falls by two percentage points.
Only two of the published editors we compare match both scores, and they change the model's weights.
The edits also work in three mixture-of-experts models.
To steer a model that sorts texts into classes, we push its hidden states, so that chosen texts get a new label while the others keep theirs. Here the prototypes are the average hidden states of the classes, and a text's distances to them predict the strongest push that leaves its label unchanged.
In two 7B models, with $95\%$ of these labels kept on average, this prediction and the model's confidence together allow more of the harmless pushes than the confidence alone.
\end{abstract}

\begin{figure}[!ht]
\centering
\includegraphics[width=\textwidth]{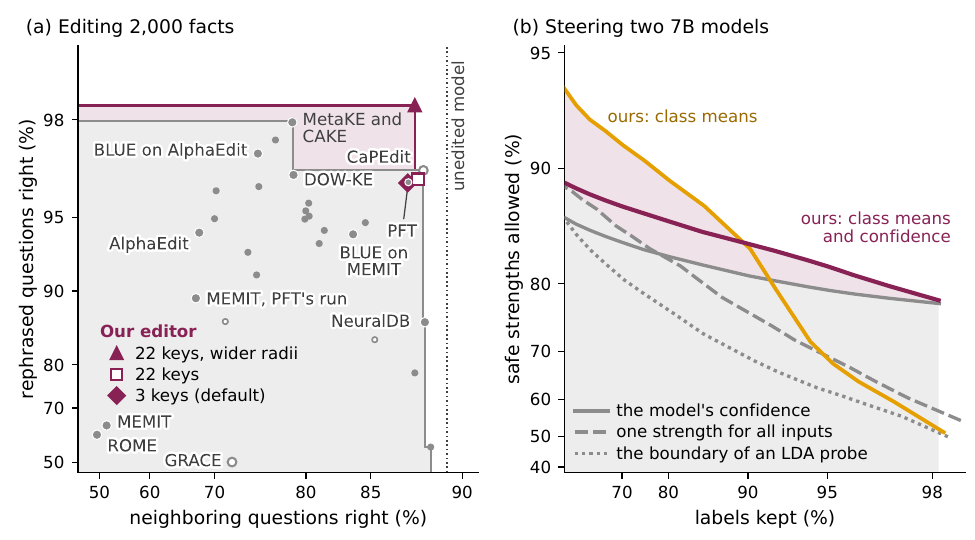}
\caption{\textbf{Of the published editors we compare, only two do as well as our default version on both scores. With $95\%$ of the labels kept, class means and confidence together allow the largest share of safe strengths.}
Up and to the right is better.
Both axes are spaced by $-\log(1 - p)$, so equal steps divide the errors by equal factors.
A point covers everything below it and to its left. The alternatives cover the gray areas.
Ours add the colored areas.
(a) Llama-3-8B-Instruct after $2{,}000$ CounterFact edits \cite{meng2022romeedit}. The other editors stand at their published scores, and Figure~\ref{fig:editors-counterfact} names every dot. Open circles stand for scores whose source table states no number of edits. The dotted line is the unedited model's score on neighboring questions. The dot of PFT lies on the diamond of our default version. Only our variant with wider radii (triangle) adds colored area, and its edits can act on the first tokens of an unrelated text (Section~\ref{sec:address}).
(b) Rules that limit the push on inputs that should keep their label, all calibrated in the same way; mean of eight settings: Qwen2.5-7B and OLMo-2-7B, classifying AG News and DBpedia-14, at two depths. \emph{Labels kept}: tested inputs whose label changes at no allowed strength. \emph{Safe strengths}: the strengths tried, small and large alike, at which an input's label has not yet changed. \emph{Confidence}: the logit gap between the model's two top labels. The probe is linear discriminant analysis (LDA), a linear classifier. Its rule allows strengths in proportion to the one at which the probe's label changes.}
\label{fig:frontier}
\end{figure}

\section{Introduction}\label{sec:intro}

Two tools change a language model without retraining.
Editing writes a new fact into the model \cite{meng2022romeedit}. Steering adds a vector to its hidden states while it runs \cite{li2023b,zou2023representation}.
With both, the difficulty is to change the intended answers and leave the others as they are (Figure~\ref{fig:frontier}).

\begin{figure}[t]
\centering
\includegraphics[width=\textwidth]{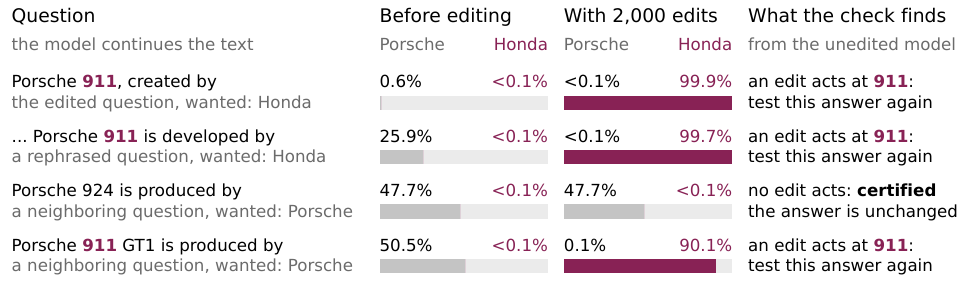}\\[6pt]
\includegraphics[width=\textwidth]{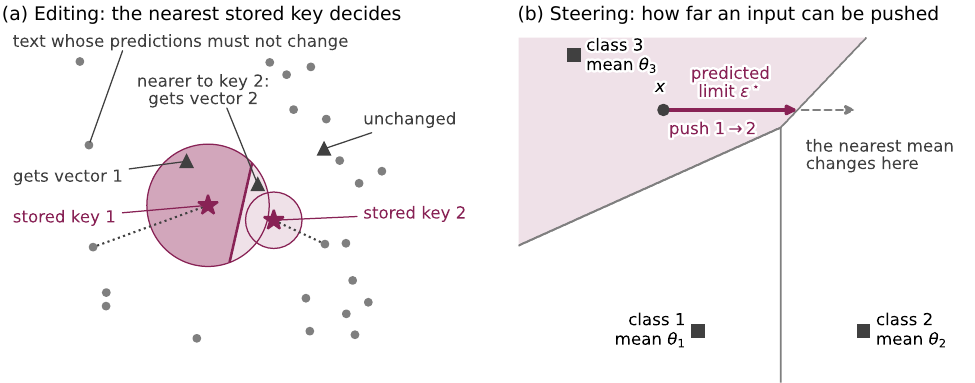}
\caption{\textbf{The nearest stored key decides which edit acts. The distances to the class means predict how far an input can be pushed.}
Shown are one stored edit on four questions and the geometry of both tasks.
Top: Llama-3-8B-Instruct before editing and with $2{,}000$ CounterFact edits stored by our method, one of which says that the Porsche 911 was created by Honda.
A bar shows how likely the next word is: \emph{Porsche} in gray, \emph{Honda} in color. The light remainder is the probability of all other words.
An edit acts at the colored token.
The dots stand for the unrelated sentence that the benchmark puts before a rephrased question.
Where no edit acts, the question is certified: the probability of its answer stays the same.
Where an edit acts, the check does not say whether the change is wanted.
Bottom: (a) Two stored keys (stars) among keys of text whose predictions must not change (gray dots).
Each reaches halfway to its nearest gray dot (circles; the dotted lines run to those dots), so no gray dot is reached.
A key within either radius gets the vector of the nearest stored key. Triangles are example keys. One lies within the radius of stored key 1 alone and is nearer to stored key 2, so it gets vector 2.
Dark and light shading mark the keys that get vector 1 and vector 2, split where both stored keys are equally near.
(b) An input $x$ that should keep its label, in the region where the class mean $\theta_3$ is nearest (shaded), pushed in the direction from class $1$ toward class $2$.
Its predicted limit $\varepsilon^\star$ is the strength at which another mean becomes the nearest.}
\label{fig:example}\label{fig:geometry}
\end{figure}

Take an edit from the benchmark CounterFact \cite{meng2022romeedit}, whose new facts are false on purpose: the Porsche 911 was created by Honda (Figure~\ref{fig:example}, top).
The edit should also hold when the question is put in other words. Asked about a \emph{neighboring} subject, one that shares the old answer, such as the Porsche 924, the model should still say Porsche.
Steering has the same difficulty. Suppose that a model sorts news articles, and that a vector is added to push articles on sports toward the label Business.
The vector also reaches articles on politics, which should keep their label.

We handle both tasks with a few points, called \emph{prototypes}, stored in the space of the model's representations, and with the distances of a new input to them.
In editing, a vector is added only within a fixed radius of a prototype, and it is the vector of the nearest one (Figure~\ref{fig:geometry}(a)). In steering, the prototypes are the class means, one average hidden state per class. Their distances to an input predict how hard it can be pushed (Figure~\ref{fig:geometry}(b)), and the prediction is then calibrated.
Algorithm~\ref{alg:edit} states the method for editing, and Algorithm~\ref{alg:steer} for steering. Figure~\ref{fig:frontier} compares both with others.

\begin{figure}[t]
\noindent
\begin{minipage}[t]{0.49\textwidth}
\vspace{0pt}
\begin{algorithm}[H]
\caption{Editing facts in a language model}
\label{alg:edit}
\small
\begin{algorithmic}[1]
\Require a model, one of its feedforward blocks, new facts (prompts about subjects, each with a new answer), reference texts whose predictions must not change
\Ensure an edited model, and a check that can certify a prompt as unaffected
\algphase{Store the facts}~(Sections~\ref{sec:nearest} and~\ref{sec:address})
\State For each subject, fit one vector that makes the new answers likely when it is added to the block's output at the last token of the subject.
\State For each fact, store this vector with three \emph{keys}, inputs of the block at that token. The first is the key in the fact's prompt. The second is its mean over the prompt as it is and after each of $20$ short texts. The third is the same mean for a later mention, with the subject's name and a full stop put first in each case. Measure distances between keys after a linear map fitted on Wikipedia.
\State Give each stored key a radius: half its distance to the nearest \emph{reference key} that differs from the stored key. The reference keys are those of the reference texts, and those of every token of the vocabulary at the start of a text.
\algphase{Run the edited model}~(Sections~\ref{sec:prototype-edit} and~\ref{sec:scope})
\State At each token whose key falls within the radius of any stored key, add one vector to the block's output, that of the nearest stored key.
\State Once the text after that token, the remainder of the prompt included, contains one of the subject's new answers, predict the following text as if the vector had never been added. A new mention of the subject can bring the vector back. A second rule, for text that moves on to another subject, can end the edit sooner (Section~\ref{sec:scope}).
\algphase{Check a prompt}~(Proposition~\ref{prop:reach})
\State Run the model, edited or not, once on the prompt. If no key falls within a radius, no prediction on the prompt changes when the edited model runs it alone in the same arithmetic.
\end{algorithmic}
\end{algorithm}
\end{minipage}\hfill
\begin{minipage}[t]{0.49\textwidth}
\vspace{0pt}
\begin{algorithm}[H]
\caption{Steering a model that sorts text into classes}
\label{alg:steer}
\small
\begin{algorithmic}[1]
\Require a model, labeled texts, the class pairs $(s,t)$ to steer, from source $s$ to target $t$, a grid of strengths, a tolerated share $\eta$ of changed labels among the texts that should keep theirs
\Ensure the strengths allowed for each text and pair
\algphase{Calibrate on example texts}~(Section~\ref{sec:shared})
\State Let the prototype $\theta_c$ of class $c$ be the mean hidden state of its texts, at the last token in a late layer. A push for the pair $(s,t)$ adds a multiple of $\theta_t - \theta_s$ there. Its strength is the length of the added vector.
\State A text is \emph{protected} for a pair when the model does not label it $s$: the push should leave its label unchanged. Take $n \ge 1/\eta - 1$ further texts, each protected for at least one pair. For each such pair, find the text's \emph{predicted limit}, the strength at which its nearest prototype changes (Proposition~\ref{prop:exact}), capped at the grid's largest. Its scale~$g_{st}$ is a geometric mean, at a weight fixed beforehand, of this prediction and the model's confidence, the gap between the logits of its two top labels.
\State For each such pair, push the text at every strength of the grid. Its limit $\tau_{st}$ is the smallest that changes its label, or $\infty$ if there is none. The text's score is its least $\tau_{st}/g_{st}$. Let $\kappa$ be the $\lfloor \eta(n+1) \rfloor$-th smallest score.
\algphase{Steer a new text}~(Proposition~\ref{prop:conformal})
\State If the model labels the text $s$, its label should change, so allow any strength for the pair $(s,t)$.
\State For every other pair, find the scale~$g_{st}$ and allow only the strengths of the grid below $\kappa g_{st}$. A text drawn like the $n$ above then keeps its label under all such pushes with probability at least $1-\eta$.
\end{algorithmic}
\end{algorithm}
\end{minipage}
\end{figure}

\paragraph{Editing.}
Our editor stores each edit beside the model, as a vector and a few \emph{stored keys}, the prototypes of editing. A key is the input of one feedforward block at a token (not a key of attention).
The stored keys are read at the edited subject's last token.
A vector is added only at a token whose key is near a stored key.
The added vector is that of the nearest stored key.
In Figure~\ref{fig:example} (top), the token \emph{911} comes near a stored key of the Porsche 911, and the model turns to Honda. No token of the question on the Porsche 924 comes near any stored key, so nothing changes there.
The question on the Porsche 911 GT1 begins with the edited name. The model reads \emph{911} before it can see that another car is meant, so the edit acts, and the answer changes against the intention.
The edit acts likewise on any question that begins with \emph{Porsche 911}, whichever fact it asks for. One run of the unedited model shows in advance where an edit acts. It does not show whether the change is wanted.
The editor differs from others in how it bounds each edit.
\begin{itemize}
\item \emph{Its reach is known in advance. No radius is trained or tuned.} Most other editors change the weights, which act on every input, or train or tune how far an edit reaches. Here each stored key reaches halfway to the nearest key of a reference text whose predictions must not change. One run of the unedited model shows whether a prompt comes within reach. If none of its tokens does, the prompt is \emph{certified}: no prediction on it changes (Proposition~\ref{prop:reach}; on mixtures of experts, up to rounding, Section~\ref{sec:mixtures}).
With $1{,}000$ edits stored on Llama-3.1-8B-Instruct, this leaves $41$ of $10{,}819$ questions from six other benchmarks to test again. With the same random numbers for choosing tokens, the text that the edited model writes after a certified prompt also stays the same, until a written token comes within reach (Proposition~\ref{prop:local}). Some other editors can be checked in the same way (Section~\ref{sec:eval-certificate}).
\item \emph{Its edits keep their radii.} Since the nearest stored key decides between edits, no edit's radius shrinks to make room for another (Proposition~\ref{prop:nearest}). With $10{,}000$ CounterFact edits stored at once, rephrased questions score as high as with each edit stored alone, and neighboring questions score $4.3$ points below the unedited model (Section~\ref{sec:eval-many}).
\item \emph{Its edits have an end.} An edit only has to make the text state one new fact, so it stops acting once the text contains the new answer. With each edit stored alone, right after the new fact is stated, questions about neighboring subjects lose $3.9$ points on average over six current models if the edit keeps acting, and $0.08$ if it ends there.
After a sentence that only names the subject, the edit keeps acting and the loss is $40.1$ points. A second rule, for text that moves on to another subject, brings this to $0.16$.
Ending an edit also gives up wanted answers. Once an edit has ended at its statement, the six models on average prefer the new fact on $59.2\%$ of later questions that call the subject only ``the one just mentioned'', as often as the unedited model does on the same text. If the edit keeps acting, the share is $94.5\%$. After a mere mention, the second rule lowers it from $94.1$ to $12.1\%$, again the unedited model's.
\end{itemize}
Most published editors that score high on rephrased questions disturb the neighboring ones.
After $2{,}000$ CounterFact edits by our editor in Llama-3-8B-Instruct, the model prefers the new answer to the old one, that is, gives its tokens the higher mean log-probability, on $96\%$ of the rephrased questions. The new answer is its first choice on $66\%$ of them. The model prefers the right answer on $87\%$ of the neighboring questions, a share two points below the unedited model's (Figure~\ref{fig:frontier}(a)).
Of the published editors we compare that score as high on rephrased questions, CaPEdit \cite{wu2026capedit} scores $88\%$ on the neighboring ones, PFT \cite{katz2026finetuning} $87\%$, and the next best, DOW-KE \cite{chen2026dowke}, $79\%$.
CaPEdit reaches its $88\%$ after training a network on about $10{,}000$ other facts of the same benchmark, and PFT its $87\%$ by fine-tuning weights in five of the model's layers. Our editor trains no network and leaves the weights unchanged.
On ZsRE questions~\cite{levy2017zeroshot} edited in batches, $16$ of $29$ published runs of editors are ahead of our default version on rephrased questions, DOW-KE by $5.3$ points and the others by at most $2.1$.
In \emph{mixtures of experts}, a \emph{router} picks a few parts of a layer, the experts, for each token. With $1{,}000$ CounterFact edits in each of three such models, the model prefers the new answer on $93$ to $97\%$ of the rephrased questions, and at most $1$ point is lost on the neighboring ones (Section~\ref{sec:eval-mixtures}).

\paragraph{Steering.}
Mean-difference steering pushes every input along the difference of two class means, at one strength \cite{rimsky2024steering}.
Some of these inputs should keep their label, like the articles on politics above, and they differ in how hard they can be pushed.
The class means predict a limit for each of them: the strength at which its nearest mean changes (Proposition~\ref{prop:exact}).
We turn this prediction into a rule that says, before the push, which strengths are allowed for an input. The rule has one factor, set on other inputs so that on average $95\%$ of the inputs that should keep their label do so at every allowed strength.
A rule is better when it allows more of the \emph{safe} strengths. These are the strengths tried, small or large, at which the label has not yet changed.
In two models of 7 billion parameters (7B), the class means alone allow $69\%$ of them, as does one strength for all inputs, and the model's confidence allows $79\%$. Class means and confidence together allow $82\%$, with one weight chosen on other settings (Figure~\ref{fig:frontier}(b)).
Weak pushes make up many of these strengths, and at a strength that steers the rules lie further apart. On news articles, the push that gives nine in ten of the intended inputs the new label is allowed by the two together for $29$ to $34\%$ of the inputs that should keep theirs, by the confidence for $16$ to $22\%$, and by one strength for all inputs for none.
At 7B, on a four-class task and with one number per class pair set on other inputs, class means also predict the share of a class's inputs moved to the target label by a push. They are a poor guide to the strength at which a single input flips (Section~\ref{sec:eval-steering}).

\section{Editing with stored keys}\label{sec:method}

\subsection{Stored edits}\label{sec:prototype-edit}

Every layer of a transformer has a feedforward block.
At each position of a text this block reads a vector, the \emph{key} of that position, and adds to the hidden state an output computed from this key alone.
We edit one block and change none of its weights, so an edit is withdrawn by deleting its keys and vector. A vector shared with other facts of the subject is instead fitted again on those facts (Section~\ref{sec:address}).
An \emph{edit} is a pair $(C, \nu)$ of a finite nonempty set $C$ of \emph{stored keys} (the prototypes here) and a vector $\nu$ in the block's output space.
A finite sequence of edits, with a radius $r(c) \ge 0$ for every stored key $c$, is a \emph{codebook}.
A key $z$ \emph{fires} when $\norm{z - c} < r(c)$ for some stored key $c$ of the codebook.
At a position whose key $z$ fires, the block adds one vector to its output: that of the edit whose stored key is nearest to $z$, or of the one stored last when two edits are equally near.
At every other position the output is unchanged.
The radii therefore say whether an edit acts at a position, and the nearest stored key says which one.

\begin{proposition}[Reach of a codebook]\label{prop:reach}
Assume that no key at the edited block depends on that block's output.
For an input sequence, let $P$ be the set of positions whose key, computed by the unedited model, fires, with $\min \emptyset = +\infty$.
\begin{enumerate}
\item[(i)] The edited model adds a stored vector at exactly the positions in $P$.
\item[(ii)] If the computation at each position depends only on that position and earlier positions of the same sequence, the hidden states and outputs at every position before $\min P$ equal those of the unedited model.
\end{enumerate}
\end{proposition}

The hypothesis holds in a transformer layer whose feedforward block reads the hidden state after the layer's attention.
One run of the unedited model therefore shows on which prompts the edits can act.
A prompt is \emph{certified} when none of its keys fires. Under the condition of part~(ii), met by a causal model, a prediction read at position $t$ cannot change when no position up to $t$ fires, so no prediction on a certified prompt changes.
On the same text and in the same arithmetic, the edited model computes the same keys at this block, so its own run gives the same certificate.
The certificate is one-sided: where a key fires, a prediction there or later may change or stay the same.
It promises only that certified predictions stay the same. Where an edit acts, a measurement has to show whether the edit gives the right answer.
The certificate also covers edits at several layers, and any other change inside feedforward blocks that leaves each output a function of its own key. With the same rule and random numbers for choosing tokens, it covers the text that the model writes after a certified prompt, up to and including the first written token with a firing key (Proposition~\ref{prop:local}).

\subsection{Radii from a reference text}\label{sec:nearest}

Collect a finite set $N$ of the unedited model's keys on text that the edits must leave alone, the \emph{reference keys}.
For a stored key $c$, let $\rho_N(c) = \tfrac12 \min\{\norm{c - n} : n \in N,\ n \ne c\}$ be half the distance to the nearest of them.
Here $N$ holds the key of every token of the vocabulary at the first position, and about $35{,}000$ to $37{,}500$ keys of Wikipedia text at later ones, depending on the model.
The editor sets $r(c) = \rho_N(c)$, so each stored key reaches halfway to the nearest reference key.
The operator chooses the reference text. A further text of the kind that matters most to the operator can be added.
A stored key that gains a nearer reference key then gets a smaller radius.

\begin{proposition}[The nearest stored key]\label{prop:nearest}
Let $r(c) \le \rho_N(c)$ for every stored key $c$ of a codebook.
\begin{enumerate}
\item[(i)] A key that fires is strictly nearer to its nearest stored key than to every key of $N$ that is not itself a stored key. A key of $N$ fires only if it is itself a stored key.
\item[(ii)] Let the radius of each stored key be set without regard to the other edits. A key fires exactly when it fires under one of the edits stored alone. A further edit therefore silences no key, and it changes the vector at a key that already fired only when one of its stored keys is at least as near to that key as every earlier stored key.
\end{enumerate}
\end{proposition}

A key can lie within the radius of one stored key and be nearer to another. It then gets the vector of the nearer one (Figure~\ref{fig:geometry}(a)).
The alternative is to cut the regions of two edits apart, as GRACE does for edits that ask for different answers \cite{hartvigsen2023aging}.
Under a cut, each stored key's radius is also at most half its distance to the nearest stored key of another edit.
A cut only stops keys from firing. A key that still fires under the cut gets the same vector as it does without the cut (Lemma~\ref{lem:cut}).

\subsection{Stored vectors and keys}\label{sec:address}

The vector of an edit is found by gradient descent with the model's weights fixed, on the objective of the weight editor ROME \cite{meng2022romeedit}. Added at the last token of the subject, the vector has to make the new answer likely after the edit's prompt in several contexts. It also has to keep the model's prediction of the word after the subject's bare name close to the unedited one.
A fit takes at most $25$ iterations for one fact and twice as many for a subject with several (Appendix~\ref{sec:eval-protocol}). On one GPU, a fit took $1.33$ seconds on average on Llama-3-8B-Instruct, and $0.6$ to $2.0$ seconds an edit on the three mixtures of experts of Section~\ref{sec:eval-mixtures}.
A subject with several facts gets one vector, fitted on all of them, because a key tells which subject a question is about and little about which fact it asks for (Appendix~\ref{sec:eval-several}).
For the same reason, an edit can act on a question that names its subject, whichever fact the question asks for, and the answer may then change. The check lists every question on which an edit acts. To withdraw one of a subject's facts, the subject's vector is fitted again on the others.

The stored keys are read at the last token of the subject.
A subject's key changes with the preceding text, so by default an edit stores three keys.
Two of them are the key in the edit's own prompt and the subject's mean key over $21$ \emph{contexts} (the empty one and $20$ short texts sampled from a language model, each put before the prompt).
The third is the same mean at a later mention: the subject's name and a full stop are put before each context, as in \emph{Porsche 911. Porsche 911, created by}, where the key is read at the second \emph{911}.
Distances between keys are taken after a linear map, estimated from Wikipedia text, that discounts how far the words before a name move its key. It keeps the $512$ directions in which keys spread most relative to that movement (Appendix~\ref{sec:eval-address}).
Propositions~\ref{prop:reach} and~\ref{prop:nearest} hold for the mapped keys.
The three keys of an edit take $1{,}536$ numbers.
The form of the map and the choice of stored keys were fixed once, on $2{,}000$ \emph{development records} per benchmark, none of them scored. The edited block is ROME's choice on GPT-2 XL. On the other models without experts, it is the best of a few candidate layers on a few unscored records. On two of the three mixtures of experts, it is the layer nearest to $0.08$ of the depth, and on the third the best of three layers (Appendices~\ref{sec:eval-protocol} and~\ref{sec:eval-moe}).

Figure~\ref{fig:frontier}(a) shows two variants as well.
Both store $22$ raw keys per edit, the subject's key in each of $21$ contexts and their mean, without the map and with one vector per edit. These keys take $90{,}112$ numbers at width $4{,}096$.
In the one with wider radii the reference keys leave out the first eight positions of a text, so its edits can act on the first tokens of an unrelated text.

\subsection{The end of an edit}\label{sec:scope}

To meet a request, the text need only state one new fact, such as that Honda created the Porsche 911.
After the statement, the text itself holds the fact. The least change to the model's distribution over texts that makes the text state that fact for certain, measured in relative entropy from the unedited model's, alters no prediction after the statement (Proposition~\ref{prop:least}).
The edit therefore stops acting as soon as the text contains its new answer.
When one vector holds several facts of a subject, a new answer for any of them ends the edit for all of them.
This \emph{statement} rule is the default.
Each edit also stores its new answers as text.
The rule looks for them as whole words in the text after the token whose key fired, the remainder of the prompt included. A question that contains the new answer after that token therefore ends the edit before the reply.
The rule compares words only. A text that uses the new answer's words without stating the fact also ends the edit, and one that states the fact in other words does not.
After a statement, a later question that does not name the subject is left to the unedited model (Section~\ref{sec:eval-ends}).
Text can also move on to another subject without stating the fact.
For such text a second rule, the \emph{passage} rule, also ends the edit at the first new sentence that does not open with a third-person pronoun. After a question that names the subject, the sentence that answers it is not held to this test (Appendix~\ref{sec:eval-scope}).
A new mention of the subject can start the edit again.
While no edit is acting, the predictions are the unedited model's (Proposition~\ref{prop:scope}). So the certificate for edits that never end also holds for edits with an end.
Later positions have read the vector through attention, so we end an edit by running the text so far again from its first token, without the vector. With $2{,}000$ edits on Llama-3-8B-Instruct, writing texts of up to $100$ tokens takes $23\%$ longer under the statement rule than without edits and $32\%$ longer under the passage rule, against $12\%$ with no end (Appendix~\ref{sec:eval-whole}).

\subsection{Mixtures of experts}\label{sec:mixtures}

Many recent models \cite{muennighoff2025olmoe,yang2025qwen3} split each feedforward block into \emph{experts}, of which a router picks a few for each token \cite{shazeer2017moe}.
The usual router has a weight vector for each expert. It scores the expert by the inner product of the key with this vector, plus a constant in some models, and picks the experts with the highest scores.
They are also the experts with the nearest prototypes. Each prototype is an expert's weight vector with one number appended, chosen so that a higher score means a smaller distance, and the key gets a zero in that place (Appendix~\ref{app:proofs-geometry}).
Such a block therefore already decides by nearest prototypes, before any edit.
A stored edit leaves the router and the experts as they are. It keeps stored keys of its own, apart from the router's prototypes, and adds one vector to the block's output.
The certificate holds as before in exact arithmetic.
An expert computes its tokens together, and in floating point their rounding can depend on the size of that group. A key that fires later in the text, or in another text of the batch, can change which tokens an expert of a later block computes together, and so move a certified prediction by rounding (Appendix~\ref{app:proofs-editing}). A batch in which no key fires is computed as by the unedited model, rounding included.

\section{Editing results}\label{sec:eval-parts}

\subsection{Questions and models}\label{sec:eval-setup}

CounterFact~\cite{meng2022romeedit} asks three kinds of questions about each edit, those of Figure~\ref{fig:example} (top).
The edited question itself gives the score \emph{efficacy}. Two rephrasings, which keep the subject's name and follow an unrelated sentence, give \emph{generalization}. \emph{Specificity} is scored on $10$ questions about neighboring subjects, which share the old answer and should keep that answer.
A question comes with the old answer and the new one. It counts as right when the model \emph{prefers} the intended one, that is, gives its tokens the higher mean log-probability. Section~\ref{sec:eval-published} adds how often the new answer is the model's first choice, and how often it is written by the model.
ZsRE~\cite{levy2017zeroshot} compares answers token by token, for the edited question, a rephrasing and an unrelated question.
Its edited questions ask for facts.
Their rephrasings keep the subject's name.
Two published protocols are followed there.
The first protocol edits $1{,}000$ questions one at a time, each toward a new answer \cite{wang2025memoir}; its \emph{locality} is the share of tokens in the unrelated answers whose prediction the edits leave unchanged.
The second edits $2{,}000$ questions in batches of $100$, each toward its original answer \cite{fang2025alphaedit}. These original answers are the benchmark's correct ones, but the unedited Llama-3-8B-Instruct predicts only $37\%$ of their tokens.
The models are GPT-2 XL~\cite{radford2019language}, two Llama-3 instruction models of 8 billion parameters~\cite{grattafiori2024llama3} and Mistral-7B~\cite{jiang2023mistral}, with six current instruction models in Section~\ref{sec:eval-ends}.
The six are Llama-3.1-8B, Qwen3-8B, Gemma-2-9B, Mistral-7B-Instruct, OLMo-2-7B and Phi-4-mini.
The editor is also run on three mixtures of experts (Section~\ref{sec:eval-mixtures}).
Every editing question is continued as plain text, without a chat template.
An edit is stored at keys of the subject's name, so it acts on text that uses this name.
Appendix~\ref{app:editing} gives the protocol and further results.
The default statement rule changes no preferred answer on the scored questions of four sets of CounterFact edits on GPT-2 XL and the two Llama models, and it lowers the ZsRE scores on edited and rephrased questions by at most $0.3$ points (Appendix~\ref{sec:eval-whole}). Unless an end rule is named, the scores are of edits without an end.

\subsection{Against published editors}\label{sec:eval-published}

Most published editors trade rephrased questions against neighboring ones (Figure~\ref{fig:frontier}(a)).
MetaKE \cite{liu2026metake}, DOW-KE \cite{chen2026dowke} and BLUE \cite{li2026rethinkingb} on AlphaEdit \cite{fang2025alphaedit} get $97$ to $98\%$ of the rephrased questions right and $75$ to $79\%$ of the neighboring ones.
NeuralDB \cite{fei2025neuraldb}, which also stores keys, gets $88\%$ of the neighboring ones right and $87\%$ of the rephrased ones.
CaPEdit \cite{wu2026capedit} does well on both, at $97\%$ and $88\%$. Its edits are written by a network that is first trained on about $10{,}000$ other facts of CounterFact.
PFT \cite{katz2026finetuning} reaches $96\%$ and $87\%$ by fine-tuning weights in five of the model's layers.
All these are published scores, at $2{,}000$ edits except CaPEdit's, whose table states no number of edits.
Ten of the source papers also report the unedited model's scores, all within $0.3$ points of ours.
Published runs of one editor can differ: MEMIT scores $64.65\%$ on rephrased questions in one and $89.3\%$ in another (Appendix~\ref{sec:eval-against}).

Without training a network or changing a weight, our editor also gives up little on either side.
With its default version, the model prefers the new answer on $96.4\%$ of the rephrased questions and the right one on $87.3\%$ of the neighboring ones, where the unedited model scores $89.3\%$. These scores are $0.4$ and $0.9$ points below CaPEdit's and equal to PFT's.
Setting CaPEdit and PFT aside, DOW-KE has the best score on neighboring questions, $78.9\%$, among the published editors that score as high on rephrased ones as our default version (Appendix~\ref{sec:eval-against}).
With $22$ keys and wider radii, our editor scores $98.3\%$ on the rephrased questions, more than any other editor in Figure~\ref{fig:frontier}(a), and $87.7\%$ on the neighboring ones.
The certificate of this variant covers less, because its edits can act on the first tokens of an unrelated text.
On held-out Wikipedia text, it fires at the first token of $3$ of $2{,}502$ texts, and the default at none. Past the first eight positions of $250$ excerpts of $256$ tokens, it fires at $81$ of the $62{,}000$ positions, and the default at $59$.
On GPT-2 XL, with $1{,}000$ edits, it fires at the first token of every text and certifies none (Appendix~\ref{sec:eval-raw}).
The keys of the variant also take about sixty times as many numbers as the default's at width $4{,}096$ (Appendix~\ref{sec:eval-address}).

Preferring one of two given answers is an easier test than producing the answer.
We therefore also ask whether the new answer is the model's first choice, at each of its tokens.
The new answer is the first choice on $99.95\%$ of the edited questions and on $65.8\%$ of the rephrased ones, against $0.3\%$ and $0.5\%$ before editing. For comparison, the unedited model ranks the old answer first on $24\%$ and $21\%$ of them. To be the first choice, an answer has to come as the next word. The vector of an edit is fitted for this on the edited question, while a rephrased question can lead to other words first. After editing, the new answer is the first choice on $91\%$ of the rephrased questions where the unedited model ranks the old answer first, and on $59\%$ of the others.
The new fact also shows in text written by the model.
After the edits, we let it write $10$ texts about each of $100$ edited subjects, from openings such as \emph{The production of Porsche 911 is overseen by}, where the edit names Honda as the car's maker. With each edit ending at its statement, the new answer appears in $67\%$ of the texts, against $1.3\%$ before editing. The old answer appears in $16\%$, against $41\%$ before editing and $11\%$ if the edits keep acting (Appendix~\ref{sec:eval-written}). The unedited model wrote $1{,}000$ texts from the same openings, and in $139$ of them the old answer comes within six words of the subject. There, the edited model writes the new answer in $94\%$ of its texts, and elsewhere in $63\%$.

On ZsRE the results are mixed (Figures~\ref{fig:editors-single} and~\ref{fig:editors-batches}).
In batches of $100$, our editor scores $91.4$ on rephrased questions, within $1.1$ points of AlphaEdit, BLUE, NeuralDB and MetaKE. It is about $2$ points behind PFT, CAKE \cite{liu2026cake} and AlphaEdit+ \cite{liu2026alphaedit}, and $5.3$ behind DOW-KE. LOKI \cite{eskandar2026loki} and MEMOIR \cite{wang2025memoir}, which we ran on the same questions one edit at a time, are $2.1$ and $1.3$ points ahead, mainly on subjects with a single edit (Appendix~\ref{sec:eval-against}).
Our editor also scores $91.4$ when the edits arrive one at a time (Appendix~\ref{sec:eval-protocol}).
On MEMOIR's own $1{,}000$ questions, edited one at a time, our editor matches MEMOIR on rephrased questions, at $85.5$ against $85$.
LOKI reports $87$ on a sample of its own but changes more unrelated answers, at locality $88$ against our $100$.
The check certifies $999$ of the $1{,}000$ unrelated questions, and $1{,}992$ of the $2{,}000$ in batches.

\subsection{The certificate at work}\label{sec:eval-certificate}

\begin{figure}[t]
\centering
\includegraphics[width=\linewidth]{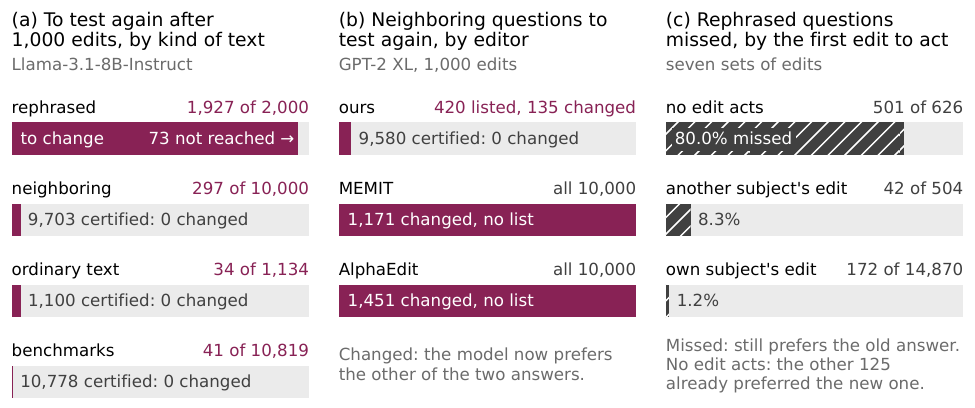}
\caption{\textbf{The check lists the answers that an update can change.}
A bar stands for all the prompts of its row. Its darker part holds those to test again in (a) and (b), and the missed ones, striped, in (c).
(a) Prompts on which an edit acts once $1{,}000$ CounterFact edits are stored: rephrased and neighboring questions, excerpts of ordinary text, and questions from six benchmarks. On the certified rest, no score changed. The answers to rephrased questions are meant to change.
(b) Three editors make the same $1{,}000$ edits in GPT-2 XL and are compared on $10{,}000$ neighboring questions. MEMIT \cite{meng2023memitedit} and AlphaEdit \cite{fang2025alphaedit}, in our own runs, moved the scores of every question.
(c) Rephrased questions on which the model still prefers the old answer, by the edit that acts first, over seven sets of CounterFact edits. After another subject's edit, the question's own edit can still act at a later token.}
\label{fig:certificate}
\end{figure}

After a model is updated, its user wants to know which answers to test again.
The check of Section~\ref{sec:prototype-edit} gives a list: the prompts on which an edit acts, that is, on which a key fires.
With $1{,}000$ edits stored on Llama-3.1-8B-Instruct, the list holds $41$ of $10{,}819$ questions from six benchmarks (ARC-Challenge, CommonsenseQA, LAMBADA, MMLU, SciQ and WSC273).
It also holds $34$ of $1{,}134$ excerpts of ordinary text, each of up to $256$ tokens from the test text of WikiText-103~\cite{merity2016pointer}, and $297$ of $10{,}000$ neighboring questions (Figure~\ref{fig:certificate}(a)).
All other prompts are certified. Run again with the edits in place, the certified benchmark questions gave exactly the same scores (Appendix~\ref{sec:eval-whole}).
In $32$ of the $34$ listed excerpts, the most likely next token changes at some position.
The list grows with the length of the texts and with the number of edits: past the first eight positions of held-out text, a key fires at $4$ of $20{,}000$ positions with these edits stored, and at $35$ with $10{,}000$.
Over seven sets of $1{,}000$ to $10{,}000$ CounterFact edits on GPT-2 XL, two Llama models and three mixtures of experts (Appendix~\ref{sec:eval-whole}), the check certifies $75{,}676$ of the $80{,}000$ neighboring questions scored: $84\%$ in the set of $10{,}000$ edits, and $94$ to $98\%$ in each other set. The preferred answer changed on none of them. It changed on $1{,}440$ of the $4{,}324$ listed ones.

An editor that changes the weights gives no such list.
In GPT-2 XL, $1{,}000$ edits made in one batch by MEMIT or AlphaEdit moved the scores of all $10{,}000$ neighboring questions and changed the preferred answer on $1{,}171$ and $1{,}451$ of them. Ours changed it on $135$, all among the $420$ on its list (Figure~\ref{fig:certificate}(b)).
An editor that changes only the output of a feedforward block, as a function of the block's own key, and only where a test on that key succeeds, gives such a list too, however the test was trained or tuned (Proposition~\ref{prop:local}).
On the rephrased questions of those $1{,}000$ edits in GPT-2 XL, MEMIT scores $80.1\%$, AlphaEdit $94.6\%$ and ours $93.6\%$, against $23.7\%$ for the unedited model. AlphaEdit's margin over ours comes from the $144$ of these questions on which no edit of ours acts. There ours scores $24.3\%$, as the unedited model does, and AlphaEdit $79.9\%$.

The same check shows in advance where an edit will miss.
No edit acts on $626$ of $16{,}000$ rephrased questions, so their answers stay unchanged. On $501$ of them, the model still prefers the old answer. If the edit of the question's own subject acts first, the model still prefers the old answer on $1.2\%$ (Figure~\ref{fig:certificate}(c)).
The check needs the stored keys alone, so it can run before any vector is fitted.

The user can also act on the list.
A listed question is protected by adding its keys to the reference keys and setting the radii again. A key of the reference text fires only if it is also a stored key (Proposition~\ref{prop:nearest}(i)). So the question, as worded, is certified from then on, unless it opens like an edit's own prompt.
After $2{,}000$ edits on Llama-3-8B-Instruct, the list holds $1{,}187$ of the $20{,}000$ neighboring questions, and $642$ of them name no edited subject.
Protecting these $642$ certifies $635$ of them. The other $7$ open with the tokens of an edit's own prompt up to the end of its subject, but there the name ends inside a longer word or number, as \emph{Chrysler 200} does in \emph{Chrysler 200C}. The list falls to $552$ questions, and the changed answers on it from $421$ to $238$.
The radii of $904$ of the $6{,}000$ stored keys shrink. The score on rephrased questions falls from $96.4$ to $95.2$, mostly because no edit acts any more on some of them. The score on neighboring questions, the protected ones among them, rises from $87.3$ to $88.1$ (Appendix~\ref{sec:eval-protect}).
Of the questions still listed, $545$ name an edited subject, and $474$ of these open like an edit's own prompt, as the question on the Porsche 911 GT1 does. At the subject's last token such a question has the key of the edit itself, so no radius can tell the two apart.

The check runs the model up to the edited block and looks up the keys there.
On Llama-3.1-8B-Instruct this block is the fourth of $32$. A test set's keys do not depend on the edits, so each update repeats only the lookup. With $1{,}000$ edits stored, the lookup adds $6.1\%$ to the time of a forward pass, and $19.4\%$ with $10{,}000$ edits. When edits are added, withdrawn or refitted, a prompt needs a retest only if one of its keys is within reach of one of these edits, or takes the vector of one of them before or after the change (Proposition~\ref{prop:local}).

\subsection{Many edits at once}\label{sec:eval-many}

\begin{figure}[t]
\centering
\includegraphics[width=\linewidth]{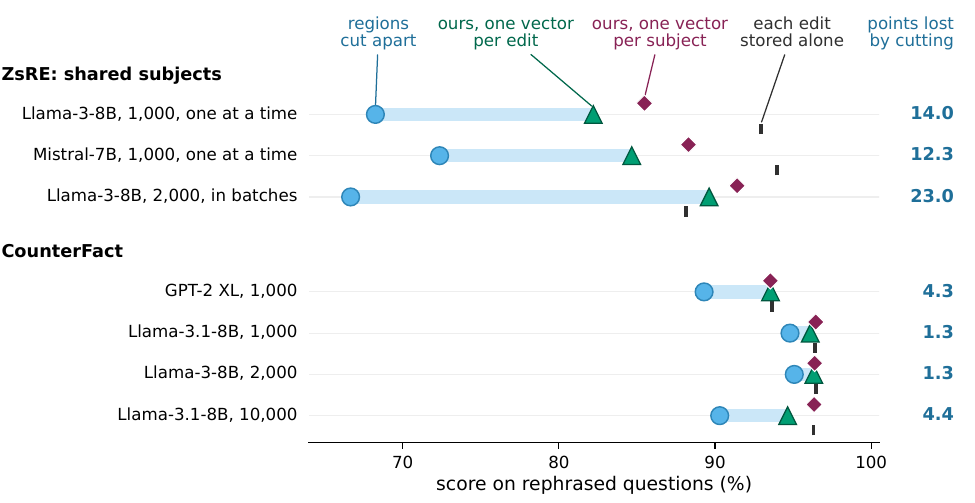}
\caption{\textbf{In every set, rephrased questions score higher with the nearest stored key than with the regions of all edits cut apart.}
Score on rephrased questions (generalization) in seven sets of stored edits, four on CounterFact and three on ZsRE, with the same radii before any cut.
On CounterFact it is the share of rephrasings on which the model prefers the new fact to the old one. On ZsRE it is the share of the answer's tokens predicted correctly.
In the ZsRE sets, many edits share a subject. Two of these sets are edited one question at a time, and one in batches of $100$.
\emph{Regions cut apart}: one vector per edit, and each stored key's radius is also at most half its distance to the nearest stored key of another edit.
\emph{Ours, one vector per edit}: no cut, and the nearest stored key decides between edits.
\emph{Ours, one vector per subject}: our default, one vector for all edits of a subject, and no cut.
\emph{Each edit stored alone}: no other edit is stored.
At the right are the points that the cut loses with one vector per edit.
Figure~\ref{fig:rules-in-full} adds two further ways of cutting, and the other two scores.}
\label{fig:rules}
\end{figure}

On CounterFact, many stored edits reach as far as single ones.
With $10{,}000$ edits in one codebook and one vector per subject, the model prefers the new answer on $96.4\%$ of the rephrased questions of the $1{,}000$ edits that are scored, against $96.3\%$ with each edit stored alone (Figure~\ref{fig:rules}).
With one vector per edit, cutting the regions of the edits apart loses up to $4.4$ points on CounterFact, and $12.3$ to $23.0$ on ZsRE, where many edits share a subject.
GRACE cuts fewer pairs of edits apart. In our runs its order of cutting loses $1.2$ to $3.9$ points on CounterFact. It loses $9.7$ and $8.1$ in the two ZsRE sets edited one at a time, where the edits of a subject mostly ask for different answers, and gains $0.6$ in the set edited in batches, where they mostly ask for one (Appendix~\ref{sec:eval-rules}).
Our default, one vector per subject, scores above both ways of cutting in all seven sets. In the set edited in batches it also scores above each edit stored alone, since a subject's edits that share an answer help one another.
In the two sets edited one at a time, it falls short of each edit stored alone: on rephrased questions it scores $85.5$ against $92.9$ on Llama-3, and $88.3$ against $94.0$ on Mistral-7B.
On the $399$ of MEMOIR's $1{,}000$ records whose subject's facts have different answers, one vector per subject also scores below one vector per edit in reliability, the one-at-a-time protocol's name for efficacy: $91.5$ against $98.0$ on Llama-3, and $92.4$ against $98.7$ on Mistral-7B.

On neighboring questions, deciding by the nearest stored key loses at most $0.39$ points compared with cutting.
With $10{,}000$ edits the score on neighboring questions is $4.3$ points below the unedited model's. Of these points, $2.9$ fall on questions that ask for exactly the fact that another stored edit has changed. The benchmark still counts the old answer as right there, although that edit asks for a new one.

\subsection{Edits that end}\label{sec:eval-ends}

\begin{figure}[t]
\centering
\includegraphics[width=\linewidth]{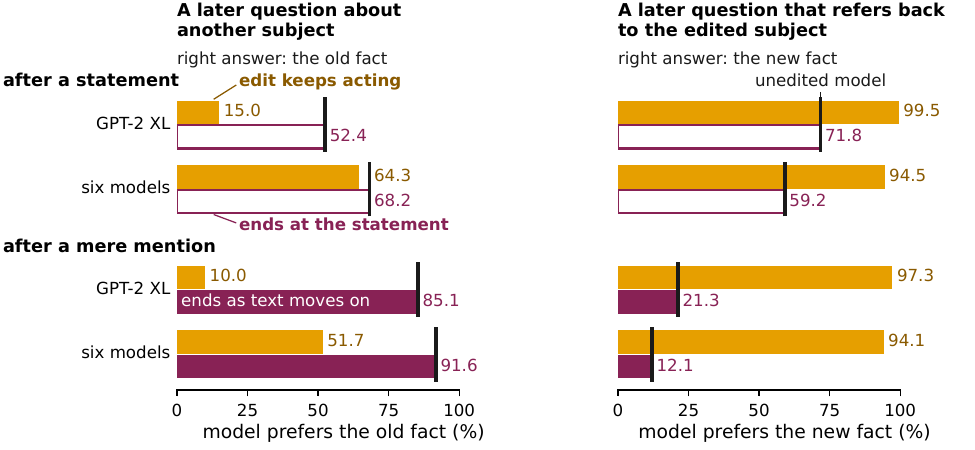}
\caption{\textbf{An edit that keeps acting spoils later answers about other subjects.}
Each edit is stored alone: $1{,}000$ edits on GPT-2 XL, and the mean of six instruction models on $200$ edits each.
Each question follows either a text that states the edit's new fact (\emph{after a statement}) or a sentence that only names the edited subject (\emph{after a mere mention}).
Left: a question about a neighboring subject, whose right answer is still the old fact.
Right: the edited question with ``the one just mentioned'' in place of the subject, which asks for the new fact.
Each bar is the share of questions on which the model prefers the fact named under the panel to the other one.
\emph{Edit keeps acting}: the edit acts to the end of the text.
\emph{Ends at the statement}: after a statement, by the statement rule, our default.
\emph{Ends as text moves on}: after a mention, at the first new sentence that does not open with a third-person pronoun such as \emph{it} or \emph{he} (the passage rule, Section~\ref{sec:scope}).
After a statement the passage rule gives the same shares. After a mention the statement rule does not end the edit, since the text states no fact.
The black tick is the unedited model.
Ending an edit also loses answers to questions that refer back to the edited subject (right).
Figure~\ref{fig:ends-every-score} has the other kinds of question.}
\label{fig:ends}
\end{figure}

An edit that keeps acting spoils later answers (Figure~\ref{fig:ends}).
Each edit is stored alone here.
Asked about a neighboring subject right after the edit's statement, as in CounterFact+ \cite{hoelscherobermaier2023detecting}, GPT-2 XL loses $37.5$ points and six current instruction models lose $3.9$ on average.
These losses are against the unedited model on the same text.
If the edit ends at its statement, they lose $0.14$ and $0.08$.
A sentence that only names the subject does more damage, $75.4$ and $40.1$ points.
Nothing is stated there, so the default statement rule does not end the edit, and the loss is the same.
The passage rule brings that loss to $0.33$ and $0.16$.
With every edit of a set stored, the statement rule leaves a loss of $0.3$ to $3.9$ points after a statement on four sets of CounterFact edits, against $0.7$ to $4.3$ on questions with nothing before them (Appendix~\ref{sec:eval-whole}).

Ending an edit also gives up wanted answers.
Once an edit has ended at its statement, a question that says ``the one just mentioned'' is left to the unedited model, which prefers the new fact on $71.8\%$ (GPT-2 XL) and $59.2\%$ (six models) of such questions. An edit with no end reaches $99.5\%$ and $94.5\%$.
After a mere mention, the passage rule gives up such questions too: the model then prefers the new fact on $21.3\%$ (GPT-2 XL) and $12.1\%$ (six models), against $97.3\%$ and $94.1\%$ with no end.
The choice between the two rules therefore depends on how far into a text a request is meant to reach: until the text has stated the new fact, however late, or only while the text stays on the subject. The statement rule suits text that refers back to a subject after a mere mention, and the passage rule suits text that moves on to other subjects without stating the fact.

\begin{figure}[t]
\centering
\includegraphics[width=\linewidth]{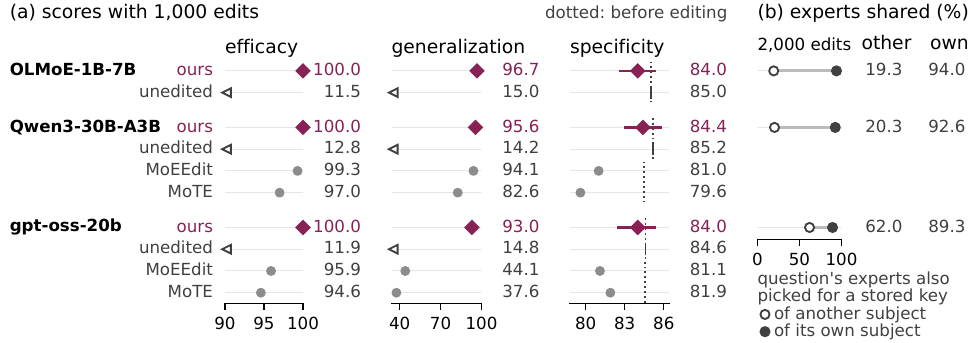}
\caption{\textbf{On mixtures of experts, stored edits reach the rephrased questions.} The router sends the keys of a subject to mostly the same experts.
(a) Scores ($\times 100$, each on its own axis) on the edited questions (efficacy), the rephrased ones (generalization) and the neighboring ones (specificity) of the first $1{,}000$ records of multi-CounterFact, the CounterFact file released with MEMIT. An open triangle at the left edge stands for a score to the left of the axis.
Bars are $95\%$ bootstrap intervals of our scores over records (Appendix~\ref{sec:eval-moe}). The published scores come without intervals.
\emph{Unedited}: the model before editing, measured here. The dotted line is the specificity before editing, as measured here beside our row and as printed in the papers of MoEEdit and MoTE beside their rows.
Our editor stores all edits at once.
MoEEdit \cite{gu2026moeedit} and MoTE \cite{maksimov2026mote} write them into the experts' weights in batches of $50$. Their scores are quoted from their papers, which do not report OLMoE-1B-7B.
(b) The mean percent of a rephrased question's experts that the router also picks for a stored key, with $2{,}000$ edits stored. A question's experts are those of its first key that fires. The mean is over questions where that key gets the vector of an edit of the question's own subject. Filled marks (``own''): the nearest stored key. Open marks (``other''): a key of a random edit on another subject.
Of the editors in (a), only ours stores keys.}
\label{fig:mixtures}
\end{figure}

\subsection{Mixtures of experts}\label{sec:eval-mixtures}

Our editor also works on mixtures of experts (Figure~\ref{fig:mixtures}, Appendix~\ref{sec:eval-moe}).
With $1{,}000$ CounterFact edits stored at once, OLMoE-1B-7B, Qwen3-30B-A3B and gpt-oss-20b prefer the new fact on every edited question and on $93.0$ to $96.7\%$ of the rephrased ones. They get $0.6$ to $1.0$ points fewer of the neighboring questions right than before editing.
Every token of the new answer is also the model's first choice on $61.5$ to $78.1\%$ of the rephrased questions. Before editing, the old answer is the first choice on $13.8$ to $19.1\%$ of them.
For the same edits on Qwen3-30B-A3B and gpt-oss-20b, MoEEdit reports $94.1$ and $44.1\%$ on rephrased questions and $81.0$ and $81.1\%$ on neighboring ones \cite{gu2026moeedit}. Our scores are $95.6$ and $93.0\%$ on rephrased questions and $84.4$ and $84.0\%$ on neighboring ones.
MoEEdit changes weights of the experts. Ours keeps the edits beside the model and looks them up at every token.

The stored keys recognize a subject about as often as on a \emph{dense} model, one without experts.
With $2{,}000$ edits stored, an edit of the question's own subject is the first to act on $91.4$ to $91.9\%$ of the rephrased questions, and $93.7$ to $96.9\%$ of the neighboring questions are certified unchanged. On Llama-3-8B-Instruct the shares are $93\%$ and $94\%$ (Figure~\ref{fig:mixture-keys}).
One run through the first two or three blocks decides both (Appendix~\ref{sec:eval-moe}).

The router of the edited block sends the keys of a subject to mostly the same experts (Figure~\ref{fig:mixtures}(b)), so it can serve as an approximate index of the stored keys (Appendix~\ref{sec:eval-moe}). When an edit of its own subject is the first to act on a rephrased question, the key that fires shares on average $89.3$ to $94.0\%$ of its experts with the nearest stored key, and $19.3$ to $62.0\%$ with a stored key of another subject.
The added vector then changes which experts the later routers choose. At the last token of an edited question they keep $72.0$ to $83.0\%$ of their choices.
On Qwen3-30B-A3B, some edits work only because the later routers respond to the added vector. With the experts and routing weights of the later blocks taken from the unedited run, efficacy falls to $92.3\%$ and generalization to $84.8\%$. On the other two, generalization falls by at most $1.2$ points.

\section{Steering with class means}\label{sec:steering}

\subsection{Strength limits for each input}\label{sec:shared}

Steering from class $s$ to class $t$ adds a multiple of $\theta_t - \theta_s$ to a hidden state, where $\theta_s \ne \theta_t$ are the means of the two classes.
The length of the added vector is the \emph{strength} of the push.
Take a model that sorts news articles, and a push from Sports toward Business.
Such a vector is usually added to every input \cite{rimsky2024steering}, so it also reaches the articles on politics, and these should keep their label.
The strength of interest depends on whether the model gives an input the label $s$:
\begin{itemize}
\item An input that the model does not label $s$ is \emph{protected}: it should keep its label. Its \emph{limit} is the strength at which its label first changes, and its \emph{safe strengths} are those below the limit.
\item An input that the model labels $s$ should change its label. Its \emph{flip strength} is the strength at which its label first becomes $t$.
\end{itemize}
Both can be measured by pushing the input harder and harder. The class means predict them without a push.
Write $\theta_1, \dots, \theta_K$ for all the class means, the prototypes here.
If the model gave each input the label of its nearest class mean, a label would change exactly where the nearest mean changes.
The strength at which the nearest mean changes is therefore the \emph{predicted limit}, and the strength at which $\theta_t$ becomes the nearest is the \emph{predicted flip strength} (Corollary~\ref{cor:entry}).

\begin{proposition}[Predicted limit]\label{prop:exact}
Let $\theta_j$ be strictly nearer to $x$ than every other prototype $\theta_i$, and let $u$ be a unit vector. With
\[
  \varepsilon^\star(x, u) = \min\Big\{ \frac{\norm{x - \theta_i}^2 - \norm{x - \theta_j}^2}{2 \inner{u}{\theta_i - \theta_j}} : \inner{u}{\theta_i - \theta_j} > 0 \Big\}
\]
and $\min \emptyset = +\infty$, the prototype $\theta_j$ is strictly nearer to $x + \varepsilon u$ than every other one for every $0 \le \varepsilon < \varepsilon^\star(x, u)$, and for no $\varepsilon > \varepsilon^\star(x, u)$.
\end{proposition}

This is the strength at which $x$ leaves the region of its nearest mean (Figure~\ref{fig:geometry}(b)).
The model does not always follow the nearest mean, so the prediction is calibrated: further protected inputs are pushed in advance, and one common factor $\kappa$ is chosen under which nearly all of them would have kept their labels.
The limit $\tau_{st}(x)$ of a protected input $x$ is read on a fixed grid of strengths. It is the smallest one at which the steering vector of class pair $(s, t)$, along $\theta_t - \theta_s$, changes the model's label of $x$, and is infinite when the label changes at no strength of the grid.
A \emph{scale} $g_{st}(x) \ge 0$ is a guess at this limit, a function of the input that is fixed before calibration and computed before steering. In our two rules, it is the predicted limit of Proposition~\ref{prop:exact}, capped at the grid's largest strength and zero when the two nearest means are equally near, or its weighted geometric mean with the model's confidence, the gap between the logits of its two top labels.
The score of $x$ is $S(x) = \min_{(s,t)} \tau_{st}(x)/g_{st}(x)$, over the class pairs for which $x$ is protected, with $\tau/0 = \infty$ and $\infty \cdot 0 = 0$. It is the largest factor by which the scales of $x$ can be multiplied before one of them passes its limit.
Inputs are \emph{exchangeable} when reordering them does not change their joint distribution.

\begin{proposition}[Allowed strengths]\label{prop:conformal}
Let $x_1, \dots, x_n, x$ be exchangeable protected inputs, let $0 < \eta < 1$ with $\eta(n+1) \ge 1$, and let $\kappa$ be the $\lfloor \eta(n+1) \rfloor$-th smallest of $S(x_1), \dots, S(x_n)$.
With probability at least $1 - \eta$, no class pair $(s,t)$ for which $x$ is protected changes the label of $x$ at a strength of the grid below $\kappa\, g_{st}(x)$.
\end{proposition}

The strengths of the grid below $\kappa\, g_{st}(x)$ are the ones \emph{allowed} for $x$ and the pair.
The proof is the exchangeability argument of split conformal prediction~\cite{papadopoulos2002,lei2018jasa}.
The guarantee covers the strengths of the grid. In the experiments, it covers only the class pairs measured for each input (Section~\ref{sec:eval-steering}). The guarantee averages over inputs drawn like the calibration inputs. It says nothing about one fixed input, or about the inputs that are allowed one fixed strength.
In this respect, it is weaker than the certificate for an edited prompt, which holds for the prompt that was checked.
For a shared vector of a given strength, the allowed strengths show, before any push, which protected inputs are at risk: those not allowed that strength. Of all inputs drawn like the calibration inputs, on average at most a share $\eta$ are protected for this vector's class pair, are allowed that strength and still change their label at a strength of the grid up to that one. For a new input, the allowed strengths are computed from one run of the model without the push. That run also gives the model's label, so a user who can choose the push for each input can leave the protected inputs unpushed. The allowed strengths serve the usual case, in which one vector is added to every input.

\subsection{Steering results}\label{sec:eval-steering}

Four instruction models between 1.5B and 7B parameters (Qwen2.5-7B, OLMo-2-7B, Qwen2.5-1.5B and SmolLM2-1.7B \cite{yang2024qwen25,team2025olmo,allal2025smollm2}) sort news articles (AG News, four classes) and encyclopedia entries (DBpedia-14, 14 classes) \cite{zhang2015characterlevel}, without examples in the prompt.
The prototypes are the class means at a late layer, at a depth where moving the representation of a correctly labeled input onto the mean of another class gives it that class's label at least half of the time.
This condition holds in all eight settings of model, task and depth at 7B and in five of the eight at 1.5--1.7B, $13$ in all (Appendix~\ref{app:steering}).
Each setting has $12$ class pairs, drawn at random on DBpedia-14, and a grid of $32$ strengths, evenly spaced in the logarithm from $0.003$ to $3$ times the median norm (length) of the representations. At 7B on AG News, the median protected input was measured on all $9$ class pairs whose source class is not its label. On DBpedia-14, where each class pair was measured on $150$ of its protected inputs, the median is $3$ of $10$ to $12$ such pairs. There the guarantee covers only the measured pairs (Appendix~\ref{sec:eval-steering-settings}).

\paragraph{Inputs that should keep their label.}
At 7B the predicted limits and the measured limits of the protected inputs have a rank correlation of $0.58$ to $0.84$ in the eight settings, against $0.20$ to $0.45$ for the model's confidence (Appendix~\ref{sec:eval-steering-settings}).
Figure~\ref{fig:frontier}(b) compares rules that limit the push, all calibrated in the same way, at the same share of labels kept.
A better rule allows more of the safe strengths: of all the strengths on the grid that lie below the tested inputs' limits, over their measured class pairs, we count the share allowed by the rule. Every strength of the grid, small or large, counts the same.
With $95\%$ of the labels kept, one strength for all inputs allows $69\%$ of them, the class means alone $69\%$, the boundary of the LDA probe $62\%$, and the model's confidence $79\%$.
The factor $\kappa$ is set by the few inputs whose limit a scale overestimates most, so a scale that ranks most inputs well can still allow little.
Class means and confidence together allow $82\%$, more than each of the four rules above in all eight settings.
The weight of the predicted limit in their geometric mean, $1/4$, is chosen on the other settings at 7B. When no tested text takes part in the choice of the weight, the two together again allow $82\%$, and more than the confidence in seven of the eight settings. With the weight chosen on the other task alone, the two together keep the lead over the confidence on DBpedia-14. On AG News they are then ahead in OLMo-2-7B and behind in Qwen2.5-7B, by up to $7.1$ points, all within sampling error (Appendix~\ref{sec:eval-steering-settings}).
If $80\%$ of the labels are enough, the class means alone allow the most, $89\%$.
At 1.5--1.7B the confidence alone does about as well as the two together.

Figure~\ref{fig:allowed} in Appendix~\ref{sec:eval-steering-settings} takes every tested input at the largest strength of the grid allowed to it, with class means and confidence together as the scale.
On average over the splits into calibration and tested inputs, labels change on $4.8$ to $5.0\%$ of the tested inputs in each of the eight settings at 7B, as Proposition~\ref{prop:conformal} promises for $\eta = 5\%$. In a single split the share can be larger.
The average allowed strength is $1.8$ to $4.4$ times the one strength that is calibrated for the same $5\%$.
Given to every input instead, and so not calibrated, this average strength changes the label of $13$ to $31\%$ of the tested inputs.

Some of the allowed strengths are large enough to steer.
On AG News at 7B, a shared strength per class pair, set on other inputs to flip $90\%$, flips $88$ to $89\%$ of correctly labeled source inputs and reaches the limit of $10$ to $12\%$ of protected inputs (Appendix~\ref{sec:eval-steering-settings}).
With $95\%$ of the labels kept, one strength for all inputs allows that push for none of the protected inputs, the class means for $6$ to $14\%$, the confidence for $16$ to $22\%$ and the two together for $29$ to $34\%$.
Of the protected inputs whose label it would change, the two together exclude at least $99.99\%$. They also exclude more than half of those whose label it would leave unchanged.

\paragraph{Inputs that should change their label.}
At 7B on the four-class task, class means predict the share of a class's inputs that get the target label at each strength, once each class pair's predicted flip strengths are scaled by that pair's median ratio of measured to predicted values on other inputs (Figure~\ref{fig:steering}(c)).
For the median class pair, the largest gap between the predicted and the observed share is $0.10$--$0.14$ of the class's inputs.
In Qwen2.5-1.5B this gap is $0.15$ to $0.19$. In SmolLM2-1.7B the prediction fails, because in most class pairs no input keeps the target label at the largest strength.

Class means are a poor guide to the strength at which a single input flips.
In the $13$ settings, the predicted and the measured flip strength have a rank correlation of $0.35$ to $0.698$ (Figure~\ref{fig:steering-settings}(a)).
Setting each input's strength from this prediction therefore does not improve on a shared strength per class pair. It was tested in the nine settings where other inputs were pushed to set these strengths, all but DBpedia-14 at 7B. In none does it both lower the average strength and lessen the side effect, the change in the model's predictions of tokens other than the labels, by more than sampling error. In eight of them, the side effect grows by more than sampling error.
The push is far from the direction along which the model's margin between the source label and the target label changes fastest, its gradient: in the $13$ settings, the median absolute cosine between the two is $0.10$ to $0.29$. The gradient's prediction, the strength at which a first-order expansion of the margin reaches zero, is a better guide to the flip strength in all $13$ settings, and in $12$ by more than sampling error: it has a rank correlation of $0.697$ to $0.94$ with the measured one. The margin itself, read before any push, already ranks the flips at $0.67$ to $0.89$ (Appendix~\ref{sec:eval-steering-settings}).

\section{Related work}\label{sec:related}

\paragraph{Editing.}
Locate-and-edit methods write a low-rank update into the feedforward weights that recall a fact \cite{dai2022knowledge,meng2022romeedit,meng2023memitedit}. Later variants project the update away from the knowledge to be preserved \cite{fang2025alphaedit}. PFT fine-tunes feedforward weights in five early layers. Its updates are built from the error signals of the subject's last tokens alone and are damped along the directions that dominate the activations on general text \cite{katz2026finetuning}. Another line of editors trains a network that writes the weight updates, as CaPEdit does \cite{wu2026capedit}.
Memory-based editors keep the edit outside the weights and decide on each input whether it applies.
Some route the input by a classifier \cite{mitchell2022memory}, by neurons trained to fire on the edited input \cite{huang2023transformerpatcher}, between two memories \cite{wang2024wise} or by a sparse code of the prompt \cite{wang2025memoir}.
Others compare it with stored keys \cite{hartvigsen2023aging,yu2024melo,fei2025neuraldb,rizwan2025resolving,fang2026horen,guo2025balancedit}.
Several of these also use the edit of the nearest stored key, as ours does (Appendix~\ref{app:related}).
In each of these editors the part that decides is trained or tuned.
In ours it is a radius, fixed by a reference text whose predictions must not change. The choice of distance and of stored keys was made once, on development records.
In a model that looks up a vector for each $n$-gram of its input, EngramEdit changes the vectors of the $n$-grams that end at the subject's last token \cite{cai2026engramedit}. The edit then acts wherever such an $n$-gram stands. Ours brings its own lookup, so the model needs none.
On mixtures of experts, MoEEdit and MoTE change the weights of the experts \cite{gu2026moeedit,maksimov2026mote}. Both project the change away from the knowledge to be preserved, and MoEEdit does so to limit how far the routers of later layers shift their choices.
Ours changes no expert, and no choice of the router before the first position that fires.

\paragraph{Guarantees.}
A gated value added just before the output layer \cite{dima2026certified}, or a gated bias on the output scores \cite{singh2026inlay}, leaves the next token's distribution unchanged by construction wherever the gate stays closed.
A vector added in the middle of a model changes later positions too, which is the case of Proposition~\ref{prop:reach}(ii).
For an edit stored as one detector neuron, the probability that a random prompt activates it has been bounded \cite{sutton2024stealth}. Our certificate instead decides, for each given text, at which positions the edits act.

\paragraph{Steering.}
Steering adds a vector to hidden states at inference \cite{turner2023steering,li2023b,zou2023representation}, most often a difference of class means scaled by one coefficient for all inputs \cite{rimsky2024steering}.
The strength of each input has also been set from a linear probe \cite{xu2024uncovering,cheng2026liseco} or from class statistics \cite{dinca2026harnessing,vogels2026indistribution}, and that of each token from a trained probe \cite{ferrando2025dynamically}.
Our strengths protect the inputs that should not change, with a guarantee calibrated on such inputs. The probe methods push along the probe's normal; Section~\ref{sec:eval-steering} keeps the push along the difference of two class means and tests a probe as a limit on its strength.
Robustness certificates for nearest-prototype classifiers bound how far an input can move before its label changes \cite{crammer2002margin,saralajew2020fast,voravcek2022provably}. For the nearest mean, the predicted limit is this distance exactly, along the direction of the push.
Appendix~\ref{app:related} covers this work in more detail.

\section*{Acknowledgments}

We acknowledge the use of large language models in preparing this work.

\bibliography{references}

\begin{thebibliography}{153}
\providecommand{\natexlab}[1]{#1}
\providecommand{\url}[1]{\texttt{#1}}
\expandafter\ifx\csname urlstyle\endcsname\relax
  \providecommand{\doi}[1]{doi: #1}\else
  \providecommand{\doi}{doi: \begingroup \urlstyle{rm}\Url}\fi

\bibitem[Abouelenin et~al.(2025)Abouelenin, Ashfaq, Atkinson, Awadalla, Bach,
  Bao, Benhaim, Cai, Chaudhary, Chen, et~al.]{abouelenin2025phi4mini}
Abdelrahman Abouelenin, Atabak Ashfaq, Adam Atkinson, Hany Awadalla, Nguyen
  Bach, Jianmin Bao, Alon Benhaim, Martin Cai, Vishrav Chaudhary, Congcong
  Chen, et~al.
\newblock Phi-4-mini technical report: Compact yet powerful multimodal language
  models via mixture-of-{LoRAs}.
\newblock \emph{arXiv preprint arXiv:2503.01743}, 2025.

\bibitem[Agarwal et~al.(2025)Agarwal, Ahmad, Ai, Altman, Applebaum, Arbus,
  Arora, Bai, Baker, Bao, et~al.]{agarwal2025gptoss}
Sandhini Agarwal, Lama Ahmad, Jason Ai, Sam Altman, Andy Applebaum, Edwin
  Arbus, Rahul~K Arora, Yu~Bai, Bowen Baker, Haiming Bao, et~al.
\newblock gpt-oss-120b \& gpt-oss-20b model card.
\newblock \emph{arXiv preprint arXiv:2508.10925}, 2025.

\bibitem[Allal et~al.(2025)Allal, Lozhkov, Bakouch, Bl{\'a}zquez, Penedo,
  Tunstall, Marafioti, Kydl{\'\i}{\v{c}}ek, Lajar{\'\i}n, Srivastav,
  et~al.]{allal2025smollm2}
Loubna~Ben Allal, Anton Lozhkov, Elie Bakouch, Gabriel~Mart{\'\i}n
  Bl{\'a}zquez, Guilherme Penedo, Lewis Tunstall, Andr{\'e}s Marafioti, Hynek
  Kydl{\'\i}{\v{c}}ek, Agust{\'\i}n~Piqueres Lajar{\'\i}n, Vaibhav Srivastav,
  et~al.
\newblock {SmolLM2}: When smol goes big--data-centric training of a small
  language model.
\newblock \emph{arXiv preprint arXiv:2502.02737}, 2025.

\bibitem[Andric(2025)]{andric2025blockcert}
Sandro Andric.
\newblock {BlockCert}: Certified blockwise extraction of transformer
  mechanisms.
\newblock \emph{arXiv preprint arXiv:2511.17645}, 2025.

\bibitem[Azizi et~al.(2025)Azizi, Potraghloo, and Pedram]{azizi2025activation}
Seyedarmin Azizi, Erfan~Baghaei Potraghloo, and Massoud Pedram.
\newblock Activation steering for chain-of-thought compression.
\newblock \emph{arXiv preprint arXiv:2507.04742}, 2025.

\bibitem[Bachrach et~al.(2014)Bachrach, Finkelstein, Gilad-Bachrach, Katzir,
  Koenigstein, Nice, and Paquet]{bachrach2014speeding}
Yoram Bachrach, Yehuda Finkelstein, Ran Gilad-Bachrach, Liran Katzir, Noam
  Koenigstein, Nir Nice, and Ulrich Paquet.
\newblock Speeding up the {Xbox} recommender system using a {Euclidean}
  transformation for inner-product spaces.
\newblock In \emph{Proceedings of the 8th ACM Conference on Recommender
  systems}, pages 257--264, 2014.

\bibitem[Bar-Hillel et~al.(2005)Bar-Hillel, Hertz, Shental, and
  Weinshall]{barhillel2005learning}
Aharon Bar-Hillel, Tomer Hertz, Noam Shental, and Daphna Weinshall.
\newblock Learning a {M}ahalanobis metric from equivalence constraints.
\newblock \emph{Journal of Machine Learning Research}, 6\penalty0
  (32):\penalty0 937--965, 2005.
\newblock URL \url{http://jmlr.org/papers/v6/bar-hillel05a.html}.

\bibitem[Baser et~al.(2026)Baser, Yildiz, Divakaran, and
  Gurusamy]{baser2026clarety}
Manit Baser, Alperen Yildiz, Dinil~Mon Divakaran, and Mohan Gurusamy.
\newblock {CLaRE}-ty amid chaos: Quantifying representational entanglement to
  predict ripple effects in {LLM} editing.
\newblock In \emph{Findings of the Association for Computational Linguistics:
  ACL 2026}, pages 29373--29405, 2026.

\bibitem[Bhattarai and Alhanai(2026)]{bhattarai2026finitesample}
Prajjwal Bhattarai and Tuka Alhanai.
\newblock Finite-sample feature recovery and gradient-aligned activation
  steering of personas.
\newblock \emph{arXiv preprint arXiv:2612.10211}, 2026.

\bibitem[Braun(2026)]{braun2026understanding}
Joschka Braun.
\newblock Understanding unreliability of steering vectors in language models:
  Geometric predictors and the limits of linear approximations.
\newblock \emph{arXiv preprint arXiv:2602.17881}, 2026.

\bibitem[Braun et~al.(2025)Braun, Eickhoff, Krueger, Bahrainian, and
  Krasheninnikov]{braun2025understanding}
Joschka Braun, Carsten Eickhoff, David Krueger, Seyed~Ali Bahrainian, and
  Dmitrii Krasheninnikov.
\newblock Understanding ({Un}){Reliability} of steering vectors in language
  models.
\newblock In \emph{ICLR 2025 Workshop on Foundation Models in the Wild}, 2025.

\bibitem[Cai et~al.(2026)Cai, Wei, Wang, Wu, Song, Li, and
  Li]{cai2026engramedit}
Hongru Cai, Ran Wei, Wenjie Wang, Chengfa Wu, Ning Song, Yongqi Li, and Wenjie
  Li.
\newblock {EngramEdit}: Decoupled knowledge updates in {LLMs} through
  conditional memory.
\newblock \emph{arXiv preprint arXiv:2610.10533}, 2026.

\bibitem[Cand{\`e}s et~al.(2023)Cand{\`e}s, Lei, and
  Ren]{cand2023conformalized}
Emmanuel Cand{\`e}s, Lihua Lei, and Zhimei Ren.
\newblock Conformalized survival analysis.
\newblock \emph{Journal of the Royal Statistical Society Series B: Statistical
  Methodology}, 85\penalty0 (1):\penalty0 24--45, 2023.

\bibitem[Chechik et~al.(2005)Chechik, Globerson, Tishby, and
  Weiss]{chechik2005information}
Gal Chechik, Amir Globerson, Naftali Tishby, and Yair Weiss.
\newblock Information bottleneck for {Gaussian} variables.
\newblock \emph{Journal of Machine Learning Research}, 6:\penalty0 165--188,
  2005.

\bibitem[Chen et~al.(2026{\natexlab{a}})Chen, Zhang, Zhou, Deng, and
  Jiang]{chen2026dowke}
Ran Chen, Junbo Zhang, Qianli Zhou, Xinyang Deng, and Wen Jiang.
\newblock {DOW-KE}: Anchor-free multi-layer knowledge editing via direct
  end-to-end weight optimization.
\newblock \emph{arXiv preprint arXiv:2608.16932}, 2026{\natexlab{a}}.

\bibitem[Chen et~al.(2026{\natexlab{b}})Chen, Xu, Tan, Wu, Zhang, Zheng, Zhang,
  Li, Zhao, Cao, and Ji]{chen2026relaxing}
Zhenghai Chen, Senbin Xu, Jiaxi Tan, Xinhua Wu, Yan Zhang, Xiawu Zheng,
  Shengchuan Zhang, Ke~Li, Sicheng Zhao, Liujuan Cao, and Rongrong Ji.
\newblock Relaxing the constraints: A dual-importance projection mechanism for
  lifelong model editing.
\newblock In \emph{Findings of the Association for Computational Linguistics:
  ACL 2026}, pages 38308--38333, 2026{\natexlab{b}}.

\bibitem[Cheng and Amo~Alonso(2026)]{cheng2026liseco}
Emily Cheng and Carmen Amo~Alonso.
\newblock {LiSeCo}: Linear semantic control for language generation.
\newblock \emph{Transactions on Machine Learning Research}, 2026.

\bibitem[Cho et~al.(2025)Cho, Sakai, Kato, Tanaka, Ishii, and
  Inoue]{cho2025token}
Hakaze Cho, Yoshihiro Sakai, Mariko Kato, Kenshiro Tanaka, Akira Ishii, and
  Naoya Inoue.
\newblock Token-based decision criteria are suboptimal in in-context learning.
\newblock In \emph{Proceedings of the 2025 Conference of the Nations of the
  Americas Chapter of the Association for Computational Linguistics: Human
  Language Technologies (Volume 1: Long Papers)}, pages 5378--5401, 2025.
\newblock \doi{10.18653/v1/2025.naacl-long.278}.

\bibitem[Clark et~al.(2018)Clark, Cowhey, Etzioni, Khot, Sabharwal, Schoenick,
  and Tafjord]{clark2018think}
Peter Clark, Isaac Cowhey, Oren Etzioni, Tushar Khot, Ashish Sabharwal, Carissa
  Schoenick, and Oyvind Tafjord.
\newblock Think you have solved question answering? {T}ry {ARC}, the {AI2}
  reasoning challenge.
\newblock \emph{arXiv preprint arXiv:1803.05457}, 2018.

\bibitem[Cohen et~al.(2019)Cohen, Rosenfeld, and Kolter]{cohen2019certified}
Jeremy Cohen, Elan Rosenfeld, and Zico Kolter.
\newblock Certified adversarial robustness via randomized smoothing.
\newblock In \emph{International Conference on Machine Learning}, pages
  1310--1320. PMLR, 2019.

\bibitem[Crammer et~al.(2002)Crammer, Gilad-Bachrach, Navot, and
  Tishby]{crammer2002margin}
Koby Crammer, Ran Gilad-Bachrach, Amir Navot, and Naftali Tishby.
\newblock Margin analysis of the {LVQ} algorithm.
\newblock \emph{Advances in neural information processing systems}, 15, 2002.

\bibitem[Csisz{\'a}r(1975)]{csiszar1975idivergence}
Imre Csisz{\'a}r.
\newblock {I}-divergence geometry of probability distributions and minimization
  problems.
\newblock \emph{The Annals of Probability}, 3\penalty0 (1):\penalty0 146--158,
  1975.
\newblock \doi{10.1214/aop/1176996454}.

\bibitem[Dai et~al.(2022)Dai, Dong, Hao, Sui, Chang, and Wei]{dai2022knowledge}
Damai Dai, Li~Dong, Yaru Hao, Zhifang Sui, Baobao Chang, and Furu Wei.
\newblock Knowledge neurons in pretrained transformers.
\newblock In \emph{Proceedings of the 60th Annual Meeting of the Association
  for Computational Linguistics (Volume 1: Long Papers)}, pages 8493--8502,
  2022.

\bibitem[Das et~al.(2024)Das, Chaudhury, Nelson, Melnyk, Swaminathan, Dai,
  Lozano, Kollias, Chenthamarakshan, Navr{\'a}til, Dan, and
  Chen]{das2024larimar}
Payel Das, Subhajit Chaudhury, Elliot Nelson, Igor Melnyk, Sarath Swaminathan,
  Sihui Dai, Aur{\'e}lie Lozano, Georgios Kollias, Vijil Chenthamarakshan,
  Ji{\v{r}}{\'i} Navr{\'a}til, Soham Dan, and Pin-Yu Chen.
\newblock Larimar: Large language models with episodic memory control.
\newblock In \emph{Proceedings of the 41st International Conference on Machine
  Learning}, volume 235 of \emph{Proceedings of Machine Learning Research},
  pages 10109--10126. PMLR, 2024.

\bibitem[Davidov et~al.(2026)Davidov, Feldman, Freidkin, and
  Romano]{davidov2025calibrated}
Hen Davidov, Shai Feldman, Gilad Freidkin, and Yaniv Romano.
\newblock Calibrated predictive lower bounds on time-to-unsafe-sampling in
  {LLM}s.
\newblock In \emph{Proceedings of the 29th International Conference on
  Artificial Intelligence and Statistics}, volume 300 of \emph{Proceedings of
  Machine Learning Research}, pages 5032--5040. PMLR, 2026.

\bibitem[Dima(2026)]{dima2026certified}
Marius Dima.
\newblock Certified knowledge editing: Closed-form reachability guarantees for
  additive edits to a frozen language model.
\newblock Zenodo preprint, 2026.

\bibitem[D'Inc{\`a} et~al.(2026)D'Inc{\`a}, Sebe, and
  Mancini]{dinca2026harnessing}
Moreno D'Inc{\`a}, Nicu Sebe, and Massimiliano Mancini.
\newblock Harnessing textual refusal directions for multimodal safety.
\newblock In \emph{The Fortieth Annual Conference on Neural Information
  Processing Systems}, 2026.

\bibitem[Dong et~al.(2025)Dong, Shen, and Xia]{dong2025memitmerge}
Zilu Dong, Xiangqing Shen, and Rui Xia.
\newblock {MEMIT}-merge: Addressing {MEMIT}'s key-value conflicts in
  same-subject batch editing for {LLM}s.
\newblock In \emph{Findings of the Association for Computational Linguistics:
  ACL 2025}, pages 7952--7960, 2025.

\bibitem[Duan et~al.(2025)Duan, Duan, Yin, Shen, Jing, Zhang, Shen, and
  Cheng]{duan2025related}
Zenghao Duan, Wenbin Duan, Zhiyi Yin, Yinghan Shen, Shaoling Jing, Jie Zhang,
  Huawei Shen, and Xueqi Cheng.
\newblock Related knowledge perturbation matters: Rethinking multiple pieces of
  knowledge editing in same-subject.
\newblock In \emph{Proceedings of the 2025 Conference of the Nations of the
  Americas Chapter of the Association for Computational Linguistics: Human
  Language Technologies (Volume 2: Short Papers)}, pages 363--373, 2025.

\bibitem[Elsayed et~al.(2018)Elsayed, Krishnan, Mobahi, Regan, and
  Bengio]{elsayed2018large}
Gamaleldin~F. Elsayed, Dilip Krishnan, Hossein Mobahi, Kevin Regan, and Samy
  Bengio.
\newblock Large margin deep networks for classification.
\newblock \emph{Advances in Neural Information Processing Systems}, 31, 2018.

\bibitem[Eshraghi et~al.(2026)Eshraghi, Gondara, Suresh, Xu, Pradeep, and
  Chevalier]{eshraghi2026right}
Nima Eshraghi, Lovedeep Gondara, Sagarika Suresh, Xiaotong Xu, Jithin Pradeep,
  and Fanny Chevalier.
\newblock Right token, right time: From per-token gating to trajectory-aware
  activation steering.
\newblock \emph{arXiv preprint arXiv:2611.18274}, 2026.

\bibitem[Eskandar et~al.(2026)Eskandar, Perell{\'o}, Ioannidis, and
  Dy]{eskandar2026loki}
Masih Eskandar, Miquel~Sirera Perell{\'o}, Stratis Ioannidis, and Jennifer Dy.
\newblock {LOKI}: Memory-free null-space constrained lifelong knowledge
  editing.
\newblock \emph{arXiv preprint arXiv:2606.19679}, 2026.

\bibitem[Fan et~al.(2026)Fan, Cheng, Li, Feizi, and Zhou]{fan2026steerable}
Chenrui Fan, Yize Cheng, Ming Li, Soheil Feizi, and Tianyi Zhou.
\newblock When is your {LLM} steerable?
\newblock \emph{arXiv preprint arXiv:2606.11599}, 2026.

\bibitem[Fang et~al.(2025)Fang, Jiang, Wang, Ma, Shi, Wang, He, and
  Chua]{fang2025alphaedit}
Junfeng Fang, Houcheng Jiang, Kun Wang, Yunshan Ma, Jie Shi, Xiang Wang,
  Xiangnan He, and Tat-Seng Chua.
\newblock {AlphaEdit}: Null-space constrained knowledge editing for language
  models.
\newblock In \emph{International Conference on Learning Representations},
  volume 2025, pages 16366--16396, 2025.

\bibitem[Fang et~al.(2026)Fang, Xie, and Ran]{fang2026horen}
Yuan Fang, Yi~Xie, and Xuming Ran.
\newblock {HoReN}: Normalized {Hopfield} retrieval for large-scale sequential
  model editing.
\newblock \emph{arXiv preprint arXiv:2605.08143}, 2026.

\bibitem[Fayyaz et~al.(2026)Fayyaz, Modarressi, Deilamsalehy, Dernoncourt,
  Rossi, Bui, Sch{\"u}tze, and Peng]{fayyaz2026steermoe}
Mohsen Fayyaz, Seyed~MohammadAli Modarressi, Hanieh Deilamsalehy, Franck
  Dernoncourt, Ryan Rossi, Trung Bui, Hinrich Sch{\"u}tze, and Nanyun~Violet
  Peng.
\newblock Steering {MoE} {LLMs} via expert (de)activation.
\newblock In \emph{International Conference on Learning Representations},
  volume 2026, pages 7803--7826, 2026.

\bibitem[Fedus et~al.(2022)Fedus, Zoph, and Shazeer]{fedus2022switch}
William Fedus, Barret Zoph, and Noam Shazeer.
\newblock {Switch Transformers}: Scaling to trillion parameter models with
  simple and efficient sparsity.
\newblock \emph{Journal of Machine Learning Research}, 23\penalty0
  (120):\penalty0 1--39, 2022.

\bibitem[Fei et~al.(2026)Fei, Shi, Xu, Peng, Li, Zhang, Bai, Han, Chen, and
  Niu]{fei2025neuraldb}
Weizhi Fei, Hao Shi, Jing Xu, Jingchen Peng, Jiazheng Li, Jingzhao Zhang,
  Bo~Bai, Wei Han, Zhenyuan Chen, and Xueyan Niu.
\newblock Scaling knowledge editing in {LLMs} to 100,000 facts with neural {KV}
  database.
\newblock In \emph{The Fourteenth International Conference on Learning
  Representations}, pages 71032--71058, 2026.

\bibitem[Ferrando et~al.(2025)Ferrando, Suau, Gonz{\`a}lez, and
  Rodriguez]{ferrando2025dynamically}
Alex Ferrando, Xavier Suau, Jordi Gonz{\`a}lez, and Pau Rodriguez.
\newblock Dynamically scaled activation steering.
\newblock \emph{arXiv preprint arXiv:2512.03661}, 2025.

\bibitem[Fu and Li(2021)]{fu2021sound}
Feisi Fu and Wenchao Li.
\newblock Sound and complete neural network repair with minimality and locality
  guarantees.
\newblock \emph{arXiv preprint arXiv:2110.07682}, 2021.

\bibitem[Galeone et~al.(2026)Galeone, Ettorre, Park, Ettorre, and
  Ligorio]{galeone2026perfect}
Cosimo Galeone, Anna Ettorre, Minsu Park, Giuseppe Ettorre, and Daniele
  Ligorio.
\newblock Perfect detection, failed control: The geometry of knowing vs.
  steering in language models.
\newblock \emph{arXiv preprint arXiv:2606.24952}, 2026.

\bibitem[Gao et~al.(2021)Gao, Tow, Biderman, Black, DiPofi, Foster, Golding,
  Hsu, McDonell, Muennighoff, et~al.]{gao2021framework}
Leo Gao, Jonathan Tow, Stella Biderman, Sid Black, Anthony DiPofi, Charles
  Foster, Laurence Golding, Jeffrey Hsu, Kyle McDonell, Niklas Muennighoff,
  et~al.
\newblock A framework for few-shot language model evaluation.
\newblock \emph{Zenodo}, 2021.

\bibitem[Gao et~al.(2023)Gao, Schulman, and Hilton]{gao2023scaling}
Leo Gao, John Schulman, and Jacob Hilton.
\newblock Scaling laws for reward model overoptimization.
\newblock In \emph{Proceedings of the 40th International Conference on Machine
  Learning (ICML)}, volume 202 of \emph{Proceedings of Machine Learning
  Research}, pages 10835--10866. PMLR, 2023.

\bibitem[Garivier et~al.(2019)Garivier, M{\'e}nard, and
  Stoltz]{garivier2019mathematics}
Aur{\'e}lien Garivier, Pierre M{\'e}nard, and Gilles Stoltz.
\newblock Explore first, exploit next: The true shape of regret in bandit
  problems.
\newblock \emph{Mathematics of Operations Research}, 44\penalty0 (2):\penalty0
  377--399, 2019.
\newblock \doi{10.1287/moor.2017.0928}.

\bibitem[{Gemma Team}(2024)]{gemmateam2024}
{Gemma Team}.
\newblock {Gemma 2}: Improving open language models at a practical size.
\newblock \emph{arXiv preprint arXiv:2408.00118}, 2024.

\bibitem[Geva et~al.(2021)Geva, Schuster, Berant, and
  Levy]{geva2021transformer}
Mor Geva, Roei Schuster, Jonathan Berant, and Omer Levy.
\newblock Transformer feed-forward layers are key-value memories.
\newblock In \emph{Proceedings of the 2021 Conference on Empirical Methods in
  Natural Language Processing}. Association for Computational Linguistics,
  2021.

\bibitem[Grattafiori et~al.(2024)Grattafiori, Dubey,
  et~al.]{grattafiori2024llama3}
Aaron Grattafiori, Abhimanyu Dubey, et~al.
\newblock The {Llama 3} herd of models.
\newblock \emph{arXiv preprint arXiv:2407.21783}, 2024.

\bibitem[Gu et~al.(2024)Gu, Xu, Ma, Lu, Ling, Chang, and Peng]{gu2024model}
Jia-Chen Gu, Hao-Xiang Xu, Jun-Yu Ma, Pan Lu, Zhen-Hua Ling, Kai-Wei Chang, and
  Nanyun Peng.
\newblock Model editing harms general abilities of large language models:
  Regularization to the rescue.
\newblock In \emph{Proceedings of the 2024 Conference on Empirical Methods in
  Natural Language Processing}, pages 16801--16819, 2024.

\bibitem[Gu et~al.(2026)Gu, Wei, Zhu, and Li]{gu2026moeedit}
Yupu Gu, Rongzhe Wei, Andy Zhu, and Pan Li.
\newblock {MoEEdit}: Efficient and routing-stable knowledge editing for
  mixture-of-experts {LLMs}.
\newblock \emph{arXiv preprint arXiv:2602.10965}, 2026.

\bibitem[Guo et~al.(2025)Guo, Hu, Guan, Hartvigsen, and Li]{guo2025balancedit}
Dongliang Guo, Mengxuan Hu, Zihan Guan, Thomas Hartvigsen, and Sheng Li.
\newblock {BalancEdit}: Dynamically balancing the generality-locality trade-off
  in multi-modal model editing.
\newblock In \emph{Proceedings of the 42nd International Conference on Machine
  Learning}, volume 267 of \emph{Proceedings of Machine Learning Research},
  pages 20843--20857, 2025.

\bibitem[Gupta et~al.(2024)Gupta, Rao, and Anumanchipalli]{gupta2024forgetting}
Akshat Gupta, Anurag Rao, and Gopala Anumanchipalli.
\newblock Model editing at scale leads to gradual and catastrophic forgetting.
\newblock In \emph{Findings of the Association for Computational Linguistics:
  ACL 2024}, pages 15202--15232. Association for Computational Linguistics,
  2024.
\newblock \doi{10.18653/v1/2024.findings-acl.902}.

\bibitem[Harkness and Rawlik(2026)]{harkness2026when}
Rachael Harkness and Konrad Rawlik.
\newblock When should an {LLM} steering edit depend on the input?
\newblock \emph{arXiv preprint arXiv:2611.04757}, 2026.

\bibitem[Hartvigsen et~al.(2023)Hartvigsen, Sankaranarayanan, Palangi, Kim, and
  Ghassemi]{hartvigsen2023aging}
Tom Hartvigsen, Swami Sankaranarayanan, Hamid Palangi, Yoon Kim, and Marzyeh
  Ghassemi.
\newblock Aging with {GRACE}: Lifelong model editing with discrete key-value
  adaptors.
\newblock \emph{Advances in neural information processing systems},
  36:\penalty0 47934--47959, 2023.

\bibitem[Hedstr{\"o}m et~al.(2025)Hedstr{\"o}m, Amoukou, Bewley, Mishra, and
  Veloso]{hedstrom2025steer}
Anna Hedstr{\"o}m, Salim~I. Amoukou, Tom Bewley, Saumitra Mishra, and Manuela
  Veloso.
\newblock To steer or not to steer? {Mechanistic} error reduction with
  abstention for language models.
\newblock In \emph{International Conference on Machine Learning}, 2025.

\bibitem[Hendrycks et~al.(2021)Hendrycks, Burns, Basart, Zou, Mazeika, Song,
  and Steinhardt]{hendrycks2021measuring}
Dan Hendrycks, Collin Burns, Steven Basart, Andy Zou, Mantas Mazeika, Dawn
  Song, and Jacob Steinhardt.
\newblock Measuring massive multitask language understanding.
\newblock In \emph{International Conference on Learning Representations
  (ICLR)}, 2021.

\bibitem[Hoelscher-Obermaier et~al.(2023)Hoelscher-Obermaier, Persson, Kran,
  Konstas, and Barez]{hoelscherobermaier2023detecting}
Jason Hoelscher-Obermaier, Julia Persson, Esben Kran, Ioannis Konstas, and Fazl
  Barez.
\newblock Detecting edit failures in large language models: An improved
  specificity benchmark.
\newblock In \emph{Findings of the Association for Computational Linguistics:
  ACL 2023}, pages 11548--11559, 2023.

\bibitem[Huang et~al.(2023)Huang, Shen, Zhang, Zhou, Rong, and
  Xiong]{huang2023transformerpatcher}
Zeyu Huang, Yikang Shen, Xiaofeng Zhang, Jie Zhou, Wenge Rong, and Zhang Xiong.
\newblock Transformer-{Patcher}: One mistake worth one neuron.
\newblock In \emph{International Conference on Learning Representations}, 2023.

\bibitem[Hundia et~al.(2026)Hundia, Agrawal, Goyal, and
  Wiegreffe]{hundia2026sweep}
Nishkal Hundia, Swastik Agrawal, Navita Goyal, and Sarah Wiegreffe.
\newblock Sweep less, steer more: Using activation steering geometry for
  reduced hyperparameter search.
\newblock \emph{arXiv preprint arXiv:2611.01496}, 2026.

\bibitem[Ioffe(2006)]{ioffe2006probabilistic}
Sergey Ioffe.
\newblock Probabilistic linear discriminant analysis.
\newblock In \emph{Computer Vision -- ECCV 2006}, volume 3954 of \emph{Lecture
  Notes in Computer Science}, pages 531--542, 2006.
\newblock \doi{10.1007/11744085_41}.

\bibitem[Jeong et~al.(2026)Jeong, Kim, and Kang]{jeong2026klod}
Hojun Jeong, Gyunyeop Kim, and Sangwoo Kang.
\newblock {KLOD}: Locality-preserving knowledge editing via non-target
  distribution preservation.
\newblock In \emph{Findings of the Association for Computational Linguistics:
  EMNLP 2026}, pages 26264--26286, 2026.

\bibitem[Jiang et~al.(2023)Jiang, Sablayrolles, Mensch, Bamford, Chaplot,
  de~las Casas, Bressand, Lengyel, Lample, Saulnier, Lavaud, Lachaux, Stock,
  Le~Scao, Lavril, Wang, Lacroix, and El~Sayed]{jiang2023mistral}
Albert~Q. Jiang, Alexandre Sablayrolles, Arthur Mensch, Chris Bamford,
  Devendra~Singh Chaplot, Diego de~las Casas, Florian Bressand, Gianna Lengyel,
  Guillaume Lample, Lucile Saulnier, L{\'e}lio~Renard Lavaud, Marie-Anne
  Lachaux, Pierre Stock, Teven Le~Scao, Thibaut Lavril, Thomas Wang,
  Timoth{\'e}e Lacroix, and William El~Sayed.
\newblock {Mistral 7B}.
\newblock \emph{arXiv preprint arXiv:2310.06825}, 2023.

\bibitem[Jiang et~al.(2025)Jiang, Fang, Zhang, Bi, Zhang, Wang, Liang, and
  Wang]{jiang2025neuronlevel}
Houcheng Jiang, Junfeng Fang, Tianyu Zhang, Baolong Bi, An~Zhang, Ruipeng Wang,
  Tao Liang, and Xiang Wang.
\newblock Neuron-level sequential editing for large language models.
\newblock In \emph{Proceedings of the 63rd Annual Meeting of the Association
  for Computational Linguistics (Volume 1: Long Papers)}, pages 16678--16702,
  2025.

\bibitem[Jung et~al.(2026)Jung, Lee, and Lim]{jung2026towards}
Dahyun Jung, Jaewook Lee, and Heuiseok Lim.
\newblock Towards scalable lifelong knowledge editing with selective knowledge
  suppression.
\newblock In \emph{Proceedings of the 64th Annual Meeting of the Association
  for Computational Linguistics (Volume 1: Long Papers)}, pages 3215--3231,
  2026.
\newblock \doi{10.18653/v1/2026.acl-long.145}.

\bibitem[Katz et~al.(2026)Katz, Caciularu, and Wolf]{katz2026finetuning}
Shahar Katz, Avi Caciularu, and Lior Wolf.
\newblock Fine-tuning was not broken but diffuse: Precise knowledge editing via
  projected error signals.
\newblock In \emph{Third Conference on Language Modeling}, 2026.

\bibitem[Kaufmann et~al.(2016)Kaufmann, Capp{\'e}, and
  Garivier]{kaufmann2016journal}
Emilie Kaufmann, Olivier Capp{\'e}, and Aur{\'e}lien Garivier.
\newblock On the complexity of best-arm identification in multi-armed bandit
  models.
\newblock \emph{Journal of Machine Learning Research}, 17\penalty0
  (1):\penalty0 1--42, 2016.

\bibitem[Khalifa et~al.(2021)Khalifa, Elsahar, and
  Dymetman]{khalifa2021distributional}
Muhammad Khalifa, Hady Elsahar, and Marc Dymetman.
\newblock A distributional approach to controlled text generation.
\newblock In \emph{International Conference on Learning Representations
  (ICLR)}, 2021.

\bibitem[Khandelwal et~al.(2020)Khandelwal, Levy, Jurafsky, Zettlemoyer, and
  Lewis]{khandelwal2020knnlm}
Urvashi Khandelwal, Omer Levy, Dan Jurafsky, Luke Zettlemoyer, and Mike Lewis.
\newblock Generalization through memorization: Nearest neighbor language
  models.
\newblock In \emph{International Conference on Learning Representations}, 2020.

\bibitem[Kim et~al.(2025)Kim, Thonet, Rozen, Lee, Jung, and
  Dymetman]{kim2025guaranteed}
Minbeom Kim, Thibaut Thonet, Jos Rozen, Hwaran Lee, Kyomin Jung, and Marc
  Dymetman.
\newblock Guaranteed generation from large language models.
\newblock In \emph{International Conference on Learning Representations}, 2025.

\bibitem[Kram{\'a}r et~al.(2024)Kram{\'a}r, Lieberum, Shah, and
  Nanda]{kramar2024atp}
J{\'a}nos Kram{\'a}r, Tom Lieberum, Rohin Shah, and Neel Nanda.
\newblock {AtP}*: An efficient and scalable method for localizing {LLM}
  behaviour to components.
\newblock \emph{arXiv preprint arXiv:2403.00745}, 2024.

\bibitem[Lee et~al.(2025)Lee, Padhi, Ramamurthy, Miehling, Dognin, Nagireddy,
  and Dhurandhar]{lee2024conditional}
Bruce~W. Lee, Inkit Padhi, Karthikeyan~Natesan Ramamurthy, Erik Miehling,
  Pierre Dognin, Manish Nagireddy, and Amit Dhurandhar.
\newblock Programming refusal with conditional activation steering.
\newblock In \emph{The Thirteenth International Conference on Learning
  Representations}, pages 90960--90985, 2025.

\bibitem[Lei et~al.(2018)Lei, G'Sell, Rinaldo, Tibshirani, and
  Wasserman]{lei2018jasa}
Jing Lei, Max G'Sell, Alessandro Rinaldo, Ryan~J. Tibshirani, and Larry
  Wasserman.
\newblock Distribution-free predictive inference for regression.
\newblock \emph{Journal of the American Statistical Association}, 113\penalty0
  (523):\penalty0 1094--1111, 2018.
\newblock \doi{10.1080/01621459.2017.1307116}.

\bibitem[Levesque et~al.(2012)Levesque, Davis, and
  Morgenstern]{levesque2012winograd}
Hector~J Levesque, Ernest Davis, and Leora Morgenstern.
\newblock The {W}inograd schema challenge.
\newblock \emph{KR}, 2012\penalty0 (13th):\penalty0 3, 2012.

\bibitem[Levy et~al.(2017)Levy, Seo, Choi, and Zettlemoyer]{levy2017zeroshot}
Omer Levy, Minjoon Seo, Eunsol Choi, and Luke Zettlemoyer.
\newblock Zero-shot relation extraction via reading comprehension.
\newblock In \emph{Proceedings of the 21st conference on computational natural
  language learning (CoNLL 2017)}, pages 333--342, 2017.

\bibitem[Li et~al.(2026{\natexlab{a}})Li, D'Antoni, and Yu]{li2026bridging}
Ian Li, Loris D'Antoni, and Rose Yu.
\newblock Bridging the gap between predictiveness and steerability on
  verifiable tasks.
\newblock \emph{arXiv preprint arXiv:2612.06690}, 2026{\natexlab{a}}.

\bibitem[Li et~al.(2023)Li, Patel, Vi{\'e}gas, Pfister, and
  Wattenberg]{li2023b}
Kenneth Li, Oam Patel, Fernanda Vi{\'e}gas, Hanspeter Pfister, and Martin
  Wattenberg.
\newblock Inference-time intervention: Eliciting truthful answers from a
  language model.
\newblock \emph{Advances in Neural Information Processing Systems},
  36:\penalty0 41451--41530, 2023.

\bibitem[Li et~al.(2024)Li, Liu, Tang, Dong, Li, Pan, and Chu]{li2024should}
Qi~Li, Xiang Liu, Zhenheng Tang, Peijie Dong, Zeyu Li, Xinglin Pan, and Xiaowen
  Chu.
\newblock Should we really edit language models? on the evaluation of edited
  language models.
\newblock \emph{Advances in Neural Information Processing Systems},
  37:\penalty0 30850--30885, 2024.

\bibitem[Li et~al.(2026{\natexlab{b}})Li, Song, Lin, and Xuan]{li2026beyond}
Weitong Li, Donglin Song, Junkai Lin, and Xi~Xuan.
\newblock Beyond bias scores: Answerability confounds in activation steering
  with gradient-constrained direction design ({GCD}).
\newblock \emph{arXiv preprint arXiv:2610.17641}, 2026{\natexlab{b}}.

\bibitem[Li et~al.(2025)Li, Wang, Li, Song, Ji, Ma, and Yu]{li2026rethinkingb}
Xiaopeng Li, Shangwen Wang, Shasha Li, Shezheng Song, Bin Ji, Jun Ma, and Jie
  Yu.
\newblock Rethinking residual distribution in locate-then-edit model editing.
\newblock In \emph{Advances in Neural Information Processing Systems},
  volume~38, pages 78348--78374. Curran Associates, Inc., 2025.
\newblock \doi{10.52202/085713-2624}.

\bibitem[Li et~al.(2026{\natexlab{c}})Li, Xu, and Xu]{li2026aloe}
Zeyan Li, Hu~Xu, and Jianfeng Xu.
\newblock {ALOE}: Semantically addressed low-rank operators for knowledge
  editing.
\newblock \emph{arXiv preprint arXiv:2609.29269}, 2026{\natexlab{c}}.

\bibitem[Liu et~al.(2025)Liu, Sun, Shen, Yang, and Wang]{liu2025edit}
Jinzhe Liu, Junshu Sun, Shufan Shen, Chenxue Yang, and Shuhui Wang.
\newblock Edit less, achieve more: Dynamic sparse neuron masking for lifelong
  knowledge editing in {LLMs}.
\newblock \emph{Advances in Neural Information Processing Systems},
  38:\penalty0 142506--142532, 2025.

\bibitem[Liu et~al.(2026{\natexlab{a}})Liu, Deng, Wu, Deng, and
  Cai]{liu2026specedit}
Junxian Liu, Zikun Deng, Xin Wu, Dazhen Deng, and Yi~Cai.
\newblock {SpecEdit}: A spectral approach for multi-round knowledge editing.
\newblock In \emph{Findings of the Association for Computational Linguistics:
  ACL 2026}, pages 18511--18524, 2026{\natexlab{a}}.

\bibitem[Liu et~al.(2026{\natexlab{b}})Liu, Zhang, Wu, Ng, and
  Du]{liu2026alphaedit}
Qing Liu, Jianhao Zhang, Ou~Wu, Michael Ng, and Yi~Du.
\newblock {AlphaEdit+}: Model editing in the presence of conflicting and
  inconsistent knowledge.
\newblock In \emph{Findings of the Association for Computational Linguistics:
  ACL 2026}, pages 14809--14835, 2026{\natexlab{b}}.

\bibitem[Liu et~al.(2027)Liu, Lin, Wang, Wang, and Fu]{liu2027structureguided}
Ruinan Liu, Fulong Lin, Qingyu Wang, Xin Wang, and Zhihua Fu.
\newblock Structure-guided neural mask knowledge editing for large language
  models via graph-aware attribution.
\newblock \emph{Information Sciences}, 759:\penalty0 124051, 2027.

\bibitem[Liu and Zhang(2026)]{liu2026cake}
Shuxin Liu and Jianhao Zhang.
\newblock {CAKE}: Causal-guided adaptive knowledge editing for {LLMs}.
\newblock In \emph{Proceedings of the 64th Annual Meeting of the Association
  for Computational Linguistics (Volume 1: Long Papers)}, pages 20040--20070,
  2026.

\bibitem[Liu et~al.(2026{\natexlab{c}})Liu, Gao, and Wu]{liu2026metake}
Shuxin Liu, Di~Gao, and Ou~Wu.
\newblock {MetaKE}: Meta-learning for knowledge editing toward a better
  accuracy-editability trade-off.
\newblock In \emph{The Fortieth Annual Conference on Neural Information
  Processing Systems}, 2026{\natexlab{c}}.

\bibitem[Liu et~al.(2026{\natexlab{d}})Liu, Xu, Liu, Deng, Li, Huang, Teh, and
  Lee]{liu2026evaluatingb}
Wei Liu, Haomei Xu, Hongkai Liu, Zhiying Deng, Ruixuan Li, Heng Huang, Yee~Whye
  Teh, and Wee~Sun Lee.
\newblock Are we evaluating the edit locality of {LLM} model editing properly?
\newblock \emph{arXiv preprint arXiv:2601.17343}, 2026{\natexlab{d}}.

\bibitem[Liu et~al.(2026{\natexlab{e}})Liu, Chen, Dong, Liu, Zhao, Wang, Yan,
  Chen, and Chen]{liu2026representation}
Xuyuan Liu, Shengyu Chen, Xinshuai Dong, Yanchi Liu, Xujiang Zhao, Haoyu Wang,
  Yujun Yan, Haifeng Chen, and Zhengzhang Chen.
\newblock Representation interventions enable lifelong knowledge memory control
  in {LLMs}.
\newblock In \emph{Proceedings of the 64th Annual Meeting of the Association
  for Computational Linguistics (Volume 1: Long Papers)}, pages 5414--5436,
  2026{\natexlab{e}}.

\bibitem[Lyu et~al.(2026)Lyu, Gu, Wang, Huang, Luan, Cui, Chang, and
  Lu]{lyu2026evoedit}
Sicheng Lyu, Yu~Gu, Xinyu Wang, Jerry Huang, Sitao Luan, Yufei Cui, Xiao-Wen
  Chang, and Peng Lu.
\newblock {EvoEdit}: Evolving null-space alignment for robust and efficient
  knowledge editing.
\newblock In \emph{Findings of the Association for Computational Linguistics:
  ACL 2026}, pages 1520--1540, 2026.

\bibitem[Maksimov et~al.(2026)Maksimov, Aletov, Bylinkin, Medyakov, Solodkin,
  and Beznosikov]{maksimov2026mote}
Roman Maksimov, Vladimir Aletov, Dmitry Bylinkin, Daniil Medyakov, Vladimir
  Solodkin, and Aleksandr Beznosikov.
\newblock Scalable knowledge editing for mixture-of-experts {LLMs} via
  tensor-structured updates.
\newblock \emph{arXiv preprint arXiv:2605.16686}, 2026.

\bibitem[Marks and Tegmark(2023)]{marks2023geometry}
Samuel Marks and Max Tegmark.
\newblock The geometry of truth: Emergent linear structure in large language
  model representations of true/false datasets.
\newblock \emph{arXiv preprint arXiv:2310.06824}, 2023.

\bibitem[Meng et~al.(2022)Meng, Bau, Andonian, and Belinkov]{meng2022romeedit}
Kevin Meng, David Bau, Alex Andonian, and Yonatan Belinkov.
\newblock Locating and editing factual associations in {GPT}.
\newblock \emph{Advances in neural information processing systems},
  35:\penalty0 17359--17372, 2022.
\newblock \doi{10.52202/068431-1262}.

\bibitem[Meng et~al.(2023)Meng, Sharma, Andonian, Belinkov, and
  Bau]{meng2023memitedit}
Kevin Meng, Arnab~Sen Sharma, Alex Andonian, Yonatan Belinkov, and David Bau.
\newblock Mass-editing memory in a transformer.
\newblock In \emph{ICLR}, 2023.

\bibitem[Merity et~al.(2016)Merity, Xiong, Bradbury, and
  Socher]{merity2016pointer}
Stephen Merity, Caiming Xiong, James Bradbury, and Richard Socher.
\newblock Pointer sentinel mixture models.
\newblock \emph{arXiv preprint arXiv:1609.07843}, 2016.

\bibitem[Mitchell et~al.(2022)Mitchell, Lin, Bosselut, Manning, and
  Finn]{mitchell2022memory}
Eric Mitchell, Charles Lin, Antoine Bosselut, Christopher~D. Manning, and
  Chelsea Finn.
\newblock Memory-based model editing at scale.
\newblock In \emph{Proceedings of the 39th International Conference on Machine
  Learning}, volume 162 of \emph{Proceedings of Machine Learning Research},
  2022.

\bibitem[Muennighoff et~al.(2025)Muennighoff, Soldaini, Groeneveld, Lo,
  Morrison, Min, Shi, Walsh, Tafjord, Lambert, et~al.]{muennighoff2025olmoe}
Niklas Muennighoff, Luca Soldaini, Dirk Groeneveld, Kyle Lo, Jacob Morrison,
  Sewon Min, Weijia Shi, Pete Walsh, Oyvind Tafjord, Nathan Lambert, et~al.
\newblock {OLMoE}: Open mixture-of-experts language models.
\newblock In \emph{International Conference on Learning Representations},
  volume 2025, pages 62061--62121, 2025.

\bibitem[Neyshabur and Srebro(2015)]{neyshabur2015symmetric}
Behnam Neyshabur and Nathan Srebro.
\newblock On symmetric and asymmetric {LSHs} for inner product search.
\newblock In \emph{International Conference on Machine Learning}, pages
  1926--1934. PMLR, 2015.

\bibitem[Ong et~al.(2026)Ong, Sim, Zhang, and Sun]{ong2026forecasting}
Chong~Yong Ong, Alson Wei~Jie Sim, Peixin Zhang, and Jun Sun.
\newblock Forecasting side effects of activation steering.
\newblock \emph{arXiv preprint arXiv:2608.11227}, 2026.

\bibitem[Paes et~al.(2026)Paes, Mackraz, Theobald, and
  Danieli]{paes2026theoretical}
Lucas~Monteiro Paes, Natalie Mackraz, Barry-John Theobald, and Federico
  Danieli.
\newblock Theoretical limits of language model alignment.
\newblock In \emph{The Fortieth Annual Conference on Neural Information
  Processing Systems}, 2026.

\bibitem[Papadopoulos et~al.(2002)Papadopoulos, Proedrou, Vovk, and
  Gammerman]{papadopoulos2002}
Harris Papadopoulos, Kostas Proedrou, Volodya Vovk, and Alex Gammerman.
\newblock Inductive confidence machines for regression.
\newblock In \emph{Machine Learning: ECML 2002}, pages 345--356. Springer,
  2002.
\newblock \doi{10.1007/3-540-36755-1_29}.

\bibitem[Paperno et~al.(2016)Paperno, Kruszewski, Lazaridou, Pham, Bernardi,
  Pezzelle, Baroni, Boleda, and Fern{\'a}ndez]{paperno2016lambada}
Denis Paperno, Germ{\'a}n Kruszewski, Angeliki Lazaridou, Ngoc-Quan Pham,
  Raffaella Bernardi, Sandro Pezzelle, Marco Baroni, Gemma Boleda, and Raquel
  Fern{\'a}ndez.
\newblock The {LAMBADA} dataset: Word prediction requiring a broad discourse
  context.
\newblock In \emph{Proceedings of the 54th annual meeting of the association
  for computational linguistics (volume 1: Long papers)}, pages 1525--1534,
  2016.

\bibitem[Papyan et~al.(2020)Papyan, Han, and Donoho]{papyan2020prevalence}
Vardan Papyan, XY~Han, and David~L Donoho.
\newblock Prevalence of neural collapse during the terminal phase of deep
  learning training.
\newblock \emph{Proceedings of the National Academy of Sciences}, 117\penalty0
  (40):\penalty0 24652--24663, 2020.

\bibitem[Park et~al.(2024)Park, Choe, and Veitch]{park2023linear}
Kiho Park, Yo~Joong Choe, and Victor Veitch.
\newblock The linear representation hypothesis and the geometry of large
  language models.
\newblock In \emph{Proceedings of the 41st International Conference on Machine
  Learning}, volume 235 of \emph{Proceedings of Machine Learning Research},
  pages 39643--39666. PMLR, 2024.

\bibitem[Pascual et~al.(2021)Pascual, Egressy, Meister, Cotterell, and
  Wattenhofer]{pascual2021plugandplay}
Damian Pascual, Beni Egressy, Clara Meister, Ryan Cotterell, and Roger
  Wattenhofer.
\newblock A plug-and-play method for controlled text generation.
\newblock In \emph{Findings of the Association for Computational Linguistics:
  EMNLP 2021}, pages 3973--3997, 2021.

\bibitem[Qi et~al.(2025)Qi, Panda, Lyu, Ma, Roy, Beirami, Mittal, and
  Henderson]{qi2024safety}
Xiangyu Qi, Ashwinee Panda, Kaifeng Lyu, Xiao Ma, Subhrajit Roy, Ahmad Beirami,
  Prateek Mittal, and Peter Henderson.
\newblock Safety alignment should be made more than just a few tokens deep.
\newblock In \emph{International Conference on Learning Representations}, 2025.

\bibitem[Radford et~al.(2019)Radford, Wu, Child, Luan, Amodei, and
  Sutskever]{radford2019language}
Alec Radford, Jeffrey Wu, Rewon Child, David Luan, Dario Amodei, and Ilya
  Sutskever.
\newblock Language models are unsupervised multitask learners.
\newblock \emph{OpenAI Technical Report}, 2019.

\bibitem[Rimsky et~al.(2024)Rimsky, Gabrieli, Schulz, Tong, Hubinger, and
  Turner]{rimsky2024steering}
Nina Rimsky, Nick Gabrieli, Julian Schulz, Meg Tong, Evan Hubinger, and
  Alexander Turner.
\newblock Steering llama 2 via contrastive activation addition.
\newblock In \emph{Proceedings of the 62nd Annual Meeting of the Association
  for Computational Linguistics (Volume 1: Long Papers)}, pages 15504--15522,
  2024.

\bibitem[Rizwan et~al.(2025)Rizwan, Rosati, Wu, and
  Sajjad]{rizwan2025resolving}
Hammad Rizwan, Domenic Rosati, Ga~Wu, and Hassan Sajjad.
\newblock Resolving lexical bias in model editing.
\newblock In \emph{Proceedings of the 42nd International Conference on Machine
  Learning}, volume 267 of \emph{Proceedings of Machine Learning Research},
  pages 51747--51769, 2025.

\bibitem[Rosati et~al.(2024)Rosati, Gonzales, Chen, Yu, Kayani, Rudzicz, and
  Sajjad]{rosati2024longform}
Domenic Rosati, Robie Gonzales, Jinkun Chen, Xuemin Yu, Yahya Kayani, Frank
  Rudzicz, and Hassan Sajjad.
\newblock Long-form evaluation of model editing.
\newblock In \emph{Proceedings of the 2024 Conference of the North American
  Chapter of the Association for Computational Linguistics: Human Language
  Technologies (Volume 1: Long Papers)}, pages 3749--3780, 2024.

\bibitem[Saralajew et~al.(2020)Saralajew, Holdijk, and
  Villmann]{saralajew2020fast}
Sascha Saralajew, Lars Holdijk, and Thomas Villmann.
\newblock Fast adversarial robustness certification of nearest prototype
  classifiers for arbitrary seminorms.
\newblock \emph{Advances in neural information processing systems},
  33:\penalty0 13635--13650, 2020.

\bibitem[Scalena et~al.(2024)Scalena, Sarti, and
  Nissim]{scalena2024multiproperty}
Daniel Scalena, Gabriele Sarti, and Malvina Nissim.
\newblock Multi-property steering of large language models with dynamic
  activation composition.
\newblock In \emph{Proceedings of the 7th BlackboxNLP Workshop: Analyzing and
  Interpreting Neural Networks for NLP}, pages 577--603, 2024.

\bibitem[Scialanga et~al.(2025)Scialanga, Laugel, Grari, and
  Detyniecki]{scialanga2025sake}
Marco Scialanga, Thibault Laugel, Vincent Grari, and Marcin Detyniecki.
\newblock {SAKE}: Steering activations for knowledge editing.
\newblock In \emph{Proceedings of the 63rd Annual Meeting of the Association
  for Computational Linguistics (Volume 1: Long Papers)}, pages 15966--15978,
  2025.

\bibitem[Shazeer et~al.(2017)Shazeer, Mirhoseini, Maziarz, Davis, Le, Hinton,
  and Dean]{shazeer2017moe}
Noam Shazeer, Azalia Mirhoseini, Krzysztof Maziarz, Andy Davis, Quoc Le,
  Geoffrey Hinton, and Jeff Dean.
\newblock Outrageously large neural networks: The sparsely-gated
  mixture-of-experts layer.
\newblock In \emph{International Conference on Learning Representations
  (ICLR)}, 2017.

\bibitem[Shen et~al.(2026)Shen, Shi, Yu, Zhang, and Xu]{shen2026genrecedit}
Chenglei Shen, Teng Shi, Weijie Yu, Xiao Zhang, and Jun Xu.
\newblock {GenRecEdit}: Adapting model editing for generative recommendation
  with cold-start items.
\newblock In \emph{Proceedings of the 49th International ACM SIGIR Conference
  on Research and Development in Information Retrieval}, pages 1601--1611,
  2026.
\newblock \doi{10.1145/3805712.3809662}.

\bibitem[Singh(2026)]{singh2026inlay}
Aditya~Pratap Singh.
\newblock On scope classification and current knowledge-editing benchmarks: A
  negative result, with {INLAY} as a gradient-free case study.
\newblock \emph{arXiv preprint arXiv:2608.26292}, 2026.

\bibitem[Sitawarin et~al.(2021)Sitawarin, Kornaropoulos, Song, and
  Wagner]{sitawarin2021adversarial}
Chawin Sitawarin, Evgenios Kornaropoulos, Dawn Song, and David Wagner.
\newblock Adversarial examples for $k$-nearest neighbor classifiers based on
  higher-order {V}oronoi diagrams.
\newblock \emph{Advances in Neural Information Processing Systems},
  34:\penalty0 15486--15497, 2021.

\bibitem[Song and Roussopoulos(2001)]{song2001knearest}
Zhexuan Song and Nick Roussopoulos.
\newblock {K}-nearest neighbor search for moving query point.
\newblock In \emph{International Symposium on Spatial and Temporal Databases},
  pages 79--96. Springer, 2001.

\bibitem[Stickland et~al.(2024)Stickland, Lyzhov, Pfau, Mahdi, and
  Bowman]{stickland2024steering}
Asa~Cooper Stickland, Alexander Lyzhov, Jacob Pfau, Salsabila Mahdi, and
  Samuel~R Bowman.
\newblock Steering without side effects: Improving post-deployment control of
  language models.
\newblock \emph{arXiv preprint arXiv:2406.15518}, 2024.

\bibitem[Su et~al.(2026)Su, Tang, Gong, and Liu]{su2026sparsity}
Ye~Su, Huayi Tang, Zixuan Gong, and Yong Liu.
\newblock Sparsity is combinatorial depth: Quantifying {MoE} expressivity via
  tropical geometry.
\newblock \emph{arXiv preprint arXiv:2602.03204}, 2026.

\bibitem[Sutton et~al.(2024)Sutton, Zhou, Wang, Higham, Gorban, Bastounis, and
  Tyukin]{sutton2024stealth}
Oliver~J. Sutton, Qinghua Zhou, Wei Wang, Desmond~J. Higham, Alexander~N.
  Gorban, Alexander Bastounis, and Ivan~Y. Tyukin.
\newblock Stealth edits to large language models.
\newblock \emph{Advances in Neural Information Processing Systems},
  37:\penalty0 51811--51844, 2024.

\bibitem[Talmor et~al.(2019)Talmor, Herzig, Lourie, and
  Berant]{talmor2019commonsenseqa}
Alon Talmor, Jonathan Herzig, Nicholas Lourie, and Jonathan Berant.
\newblock {CommonsenseQA}: A question answering challenge targeting commonsense
  knowledge.
\newblock In \emph{Proceedings of the 2019 Conference of the North American
  Chapter of the Association for Computational Linguistics: Human Language
  Technologies, Volume 1 (Long and Short Papers)}, pages 4149--4158, 2019.

\bibitem[Tan et~al.(2024)Tan, Chanin, Lynch, Paige, Kanoulas, Garriga-Alonso,
  and Kirk]{tan2024analysing}
Daniel Tan, David Chanin, Aengus Lynch, Brooks Paige, Dimitrios Kanoulas,
  Adri{\`a} Garriga-Alonso, and Robert Kirk.
\newblock Analysing the generalisation and reliability of steering vectors.
\newblock \emph{Advances in Neural Information Processing Systems},
  37:\penalty0 139179--139212, 2024.

\bibitem[Tao et~al.(2002)Tao, Papadias, and Shen]{tao2002continuous}
Yufei Tao, Dimitris Papadias, and Qiongmao Shen.
\newblock Continuous nearest neighbor search.
\newblock In \emph{VLDB'02: Proceedings of the 28th International Conference on
  Very Large Databases}, pages 287--298. Elsevier, 2002.

\bibitem[Tao and Thakur(2024)]{tao2024provable}
Zhe Tao and Aditya~V. Thakur.
\newblock Provable editing of deep neural networks using parametric linear
  relaxation.
\newblock \emph{Advances in Neural Information Processing Systems},
  37:\penalty0 113846--113883, 2024.

\bibitem[Team et~al.(2025)Team, Walsh, Soldaini, Groeneveld, Lo, Arora, Bhagia,
  Gu, Huang, Jordan, et~al.]{team2025olmo}
OLMo Team, Pete Walsh, Luca Soldaini, Dirk Groeneveld, Kyle Lo, Shane Arora,
  Akshita Bhagia, Yuling Gu, Shengyi Huang, Matt Jordan, et~al.
\newblock 2 {OLMo} 2 furious.
\newblock \emph{arXiv preprint arXiv:2501.00656}, 2025.

\bibitem[Turner et~al.(2023)Turner, Thiergart, Leech, Udell, Vazquez, Mini, and
  MacDiarmid]{turner2023steering}
Alexander~Matt Turner, Lisa Thiergart, Gavin Leech, David Udell, Juan~J
  Vazquez, Ulisse Mini, and Monte MacDiarmid.
\newblock Steering language models with activation engineering.
\newblock \emph{arXiv preprint arXiv:2308.10248}, 2023.

\bibitem[Uddin et~al.(2026)Uddin, Mazumder, and Mridha]{uddin2026certified}
Md~Sazid Uddin, Md~Khairul~Alam Mazumder, and MF~Mridha.
\newblock Certified mechanistic edits: Behavioral guarantees for skill removal
  and preservation.
\newblock \emph{arXiv preprint arXiv:2610.03502}, 2026.

\bibitem[Usama and Qadir(2026)]{usama2026where}
Muhammad Usama and Muhammad~Saad Qadir.
\newblock Where did the update go? {Certifying} declared change envelopes for
  model updates.
\newblock \emph{arXiv preprint arXiv:2611.04192}, 2026.

\bibitem[Vogels et~al.(2026)Vogels, Wong, Choho, Blangero, and
  Bhan]{vogels2026indistribution}
Arthur Vogels, Benjamin Wong, Yann Choho, Annabelle Blangero, and Milan Bhan.
\newblock In-distribution steering: Balancing control and coherence in language
  model generation.
\newblock In \emph{Proceedings of the Fifteenth Language Resources and
  Evaluation Conference}, pages 2076--2089, 2026.

\bibitem[Vor{\'a}{\v{c}}ek and Hein(2022)]{voravcek2022provably}
V{\'a}clav Vor{\'a}{\v{c}}ek and Matthias Hein.
\newblock Provably adversarially robust nearest prototype classifiers.
\newblock In \emph{International Conference on Machine Learning}, pages
  22361--22383. PMLR, 2022.

\bibitem[Wang et~al.(2018)Wang, Singh, Michael, Hill, Levy, and
  Bowman]{wang2018glue}
Alex Wang, Amanpreet Singh, Julian Michael, Felix Hill, Omer Levy, and Samuel~R
  Bowman.
\newblock {GLUE}: A multi-task benchmark and analysis platform for natural
  language understanding.
\newblock In \emph{Proceedings of the 2018 EMNLP workshop BlackboxNLP:
  Analyzing and interpreting neural networks for NLP}, pages 353--355, 2018.

\bibitem[Wang et~al.(2025{\natexlab{a}})Wang, Qin, Dimitriadis, Favero, and
  Frossard]{wang2025memoir}
Ke~Wang, Yiming Qin, Nikolaos Dimitriadis, Alessandro Favero, and Pascal
  Frossard.
\newblock {MEMOIR}: Lifelong model editing with minimal overwrite and informed
  retention for {LLMs}.
\newblock In \emph{Advances in Neural Information Processing Systems},
  volume~38, pages 89143--89170, 2025{\natexlab{a}}.
\newblock \doi{10.52202/085713-2982}.

\bibitem[Wang et~al.(2019)Wang, Liu, Yi, Zhou, and Hsieh]{wang2019nnprimaldual}
Lu~Wang, Xuanqing Liu, Jinfeng Yi, Zhi-Hua Zhou, and Cho-Jui Hsieh.
\newblock Evaluating the robustness of nearest neighbor classifiers: A
  primal-dual perspective.
\newblock \emph{arXiv preprint arXiv:1906.03972}, 2019.

\bibitem[Wang et~al.(2024{\natexlab{a}})Wang, Li, Zhang, Xu, Yao, Jiang, Xie,
  Huang, and Chen]{wang2024wise}
Peng Wang, Zexi Li, Ningyu Zhang, Ziwen Xu, Yunzhi Yao, Yong Jiang, Pengjun
  Xie, Fei Huang, and Huajun Chen.
\newblock {WISE}: Rethinking the knowledge memory for lifelong model editing of
  large language models.
\newblock \emph{Advances in Neural Information Processing Systems},
  37:\penalty0 53764--53797, 2024{\natexlab{a}}.

\bibitem[Wang et~al.(2025{\natexlab{b}})Wang, Zhou, Tang, Han, and
  Hu]{wang2025lyaplock}
Peng Wang, Biyu Zhou, Xuehai Tang, Jizhong Han, and Songlin Hu.
\newblock {LyapLock}: Bounded knowledge preservation in sequential large
  language model editing.
\newblock In \emph{Proceedings of the 2025 Conference on Empirical Methods in
  Natural Language Processing}, pages 6434--6459, 2025{\natexlab{b}}.

\bibitem[Wang et~al.(2025{\natexlab{c}})Wang, Tang, Zhou, Li, Zhu, and
  Zhang]{wang2025overattention}
Pinzheng Wang, Zecheng Tang, Keyan Zhou, Juntao Li, Qiaoming Zhu, and Min
  Zhang.
\newblock Revealing and mitigating over-attention in knowledge editing.
\newblock In \emph{The Thirteenth International Conference on Learning
  Representations}, pages 20922--20948, 2025{\natexlab{c}}.

\bibitem[Wang et~al.(2024{\natexlab{b}})Wang, Zhu, Liu, Zheng, Chen, and
  Li]{wang2024knowledge}
Song Wang, Yaochen Zhu, Haochen Liu, Zaiyi Zheng, Chen Chen, and Jundong Li.
\newblock Knowledge editing for large language models: A survey.
\newblock \emph{ACM Computing Surveys}, 57\penalty0 (3):\penalty0 1--37,
  2024{\natexlab{b}}.

\bibitem[Wang et~al.(2025{\natexlab{d}})Wang, Yang, and Peng]{wang2024sadi}
Weixuan Wang, Jingyuan Yang, and Wei Peng.
\newblock Semantics-adaptive activation intervention for {LLMs} via dynamic
  steering vectors.
\newblock In \emph{The Thirteenth International Conference on Learning
  Representations}, pages 79334--79351, 2025{\natexlab{d}}.

\bibitem[Wang et~al.(2026)Wang, Zhang, Chen, Zhang, and Lu]{wang2026labyrinth}
Zheng Wang, Kaixuan Zhang, Wanfang Chen, Jingwen Zhang, and Xiaonan Lu.
\newblock The labyrinth and the thread: Rethinking regularizations in
  sequential knowledge editing for large language models.
\newblock In \emph{Proceedings of the 43rd International Conference on Machine
  Learning}, 2026.

\bibitem[Welbl et~al.(2017)Welbl, Liu, and Gardner]{welbl2017crowdsourcing}
Johannes Welbl, Nelson~F Liu, and Matt Gardner.
\newblock Crowdsourcing multiple choice science questions.
\newblock In \emph{Proceedings of the 3rd Workshop on Noisy User-generated
  Text}, pages 94--106, 2017.

\bibitem[Wu and Papyan(2024)]{wu2024linguistic}
Robert Wu and Vardan Papyan.
\newblock Linguistic collapse: Neural collapse in (large) language models.
\newblock \emph{Advances in Neural Information Processing Systems},
  37:\penalty0 137432--137473, 2024.
\newblock \doi{10.52202/079017-4366}.

\bibitem[Wu et~al.(2026)Wu, Du, Wang, and Wang]{wu2026capedit}
Song-Li Wu, Zhaocheng Du, Xianquan Wang, and Jingyi Wang.
\newblock {CaPEdit}: Capability-preserving lifelong knowledge editing for
  language models.
\newblock In \emph{Findings of the Association for Computational Linguistics:
  ACL 2026}, pages 15710--15752, 2026.

\bibitem[Xu et~al.(2024)Xu, Huang, Chen, and Wang]{xu2024uncovering}
Zhihao Xu, Ruixuan Huang, Changyu Chen, and Xiting Wang.
\newblock Uncovering safety risks of large language models through concept
  activation vector.
\newblock \emph{Advances in Neural Information Processing Systems},
  37:\penalty0 116743--116782, 2024.

\bibitem[Yang et~al.(2024{\natexlab{a}})Yang, Yang, Zhang, Hui, Zheng, Yu, Li,
  Liu, Huang, Wei, et~al.]{yang2024qwen25}
An~Yang, Baosong Yang, Beichen Zhang, Binyuan Hui, Bo~Zheng, Bowen Yu,
  Chengyuan Li, Dayiheng Liu, Fei Huang, Haoran Wei, et~al.
\newblock {Qwen2.5} technical report.
\newblock \emph{arXiv preprint arXiv:2412.15115}, 2024{\natexlab{a}}.

\bibitem[Yang et~al.(2025{\natexlab{a}})Yang, Li, Yang, Zhang, Hui, Zheng, Yu,
  Gao, Huang, Lv, et~al.]{yang2025qwen3}
An~Yang, Anfeng Li, Baosong Yang, Beichen Zhang, Binyuan Hui, Bo~Zheng, Bowen
  Yu, Chang Gao, Chengen Huang, Chenxu Lv, et~al.
\newblock Qwen3 technical report.
\newblock \emph{arXiv preprint arXiv:2505.09388}, 2025{\natexlab{a}}.

\bibitem[Yang et~al.(2025{\natexlab{b}})Yang, Cho, Zhong, and
  Inoue]{yang2025unifying}
Haolin Yang, Hakaze Cho, Yiqiao Zhong, and Naoya Inoue.
\newblock Unifying attention heads and task vectors via hidden state geometry
  in in-context learning.
\newblock \emph{Advances in Neural Information Processing Systems},
  38:\penalty0 24585--24643, 2025{\natexlab{b}}.
\newblock \doi{10.52202/085713-0732}.

\bibitem[Yang et~al.(2024{\natexlab{b}})Yang, Sun, Tan, Ma, Su, Yin, and
  Shen]{yang2024fall}
Wanli Yang, Fei Sun, Jiajun Tan, Xinyu Ma, Du~Su, Dawei Yin, and Huawei Shen.
\newblock The fall of {ROME}: Understanding the collapse of {LLMs} in model
  editing.
\newblock In \emph{Findings of the Association for Computational Linguistics:
  EMNLP 2024}, pages 4079--4087, 2024{\natexlab{b}}.

\bibitem[Yu et~al.(2024)Yu, Chen, Zhou, and He]{yu2024melo}
Lang Yu, Qin Chen, Jie Zhou, and Liang He.
\newblock {MELO}: Enhancing model editing with neuron-indexed dynamic {LoRA}.
\newblock In \emph{Proceedings of the AAAI Conference on Artificial
  Intelligence}, volume~38, pages 19449--19457, 2024.

\bibitem[Yu et~al.(2026)Yu, Lu, Lv, Ma, Wei, Yang, and Liu]{yu2026orthogonal}
Wenhao Yu, Zhicong Lu, Bo~Lv, Fangyin Ma, Kaiwen Wei, Shihao Yang, and Nayu
  Liu.
\newblock Orthogonal representation editing: Decoupling semantic entanglement
  in batch knowledge editing of {LLMs}.
\newblock In \emph{Findings of the Association for Computational Linguistics:
  ACL 2026}, pages 37967--37979, 2026.

\bibitem[Zhang et~al.(2025)Zhang, Ye, Liu, Ren, Wu, and
  Chen]{zhang2025uncovering}
Mengqi Zhang, Xiaotian Ye, Qiang Liu, Pengjie Ren, Shu Wu, and Zhumin Chen.
\newblock Uncovering overfitting in large language model editing.
\newblock In \emph{International Conference on Learning Representations}, 2025.

\bibitem[Zhang et~al.(2015)Zhang, Zhao, and LeCun]{zhang2015characterlevel}
Xiang Zhang, Junbo Zhao, and Yann LeCun.
\newblock Character-level convolutional networks for text classification.
\newblock \emph{Advances in neural information processing systems}, 28, 2015.

\bibitem[Zheng et~al.(2023)Zheng, Li, Dong, Fan, Wu, Xu, and
  Chang]{zheng2023can}
Ce~Zheng, Lei Li, Qingxiu Dong, Yuxuan Fan, Zhiyong Wu, Jingjing Xu, and Baobao
  Chang.
\newblock Can we edit factual knowledge by in-context learning?
\newblock In \emph{Proceedings of the 2023 Conference on Empirical Methods in
  Natural Language Processing}, pages 4862--4876, 2023.
\newblock \doi{10.18653/v1/2023.emnlp-main.296}.

\bibitem[Zink et~al.(2026)Zink, Autenrieth, Sch{\"o}n, and
  Sax]{zink2026farrmac}
Moritz Zink, Daniel Autenrieth, Martin Sch{\"o}n, and Eric Sax.
\newblock {FARRMAC}: Fast approximate runtime robustness metric with
  adversarial calibration.
\newblock \emph{arXiv preprint arXiv:2612.14699}, 2026.

\bibitem[Zou et~al.(2023)Zou, Phan, Chen, Campbell, Guo, Ren, Pan, Yin,
  Mazeika, Dombrowski, et~al.]{zou2023representation}
Andy Zou, Long Phan, Sarah Chen, James Campbell, Phillip Guo, Richard Ren,
  Alexander Pan, Xuwang Yin, Mantas Mazeika, Ann-Kathrin Dombrowski, et~al.
\newblock Representation engineering: A top-down approach to {AI} transparency.
\newblock \emph{arXiv preprint arXiv:2310.01405}, 2023.

\end{thebibliography}

\appendix
\appendixtitle

\section{Further statements}\label{app:proofs}

Appendix~\ref{app:proofs-all} proves the statements of the paper.

\subsection{Nearest-prototype geometry}\label{app:proofs-geometry}

Proposition~\ref{prop:exact} is the case $k = 1$ of a statement about the $k$ nearest prototypes. The general case covers routers, which pick several experts for a token.
For prototypes $\theta_1, \dots, \theta_K \in \R^d$, write $d_i(x) = \norm{x - \theta_i}$ and order the distances as $d_{(1)}(x) \le \dots \le d_{(K)}(x)$.
For $1 \le k < K$, a set $A$ of $k$ prototype indices is the set of the $k$ nearest prototypes of $y$, written $A_k(y) = A$, when every prototype outside $A$ is strictly farther from $y$ than every prototype in $A$.
The \emph{gap} of $x$ is $\gamma_k(x) = d_{(k+1)}(x) - d_{(k)}(x)$. The set $A_k(x)$ is defined exactly when $\gamma_k(x) > 0$. When it is undefined, $A_k(x) \ne A$ counts as true for every $A$.
With $k = 1$ the set is the nearest-prototype assignment of $x$.

\begin{proposition}[How far a point keeps its $k$ nearest prototypes]\label{prop:exact-k}
Let $\gamma_k(x) > 0$ and $A = A_k(x)$, and for $i \notin A$ and $j \in A$ let $\Delta_{ij} = d_i(x)^2 - d_j(x)^2$ and $c_{ij}(u) = \inner{u}{\theta_i - \theta_j}$.
\begin{enumerate}
\item[(i)] For a unit vector $u$, $A_k(x + \varepsilon u) = A$ for every $0 \le \varepsilon < \varepsilon^\star(x, u)$ and $A_k(x + \varepsilon u) \ne A$ for every $\varepsilon > \varepsilon^\star(x, u)$, where
\[
  \varepsilon^\star(x, u) = \min\Big\{ \frac{\Delta_{ij}}{2\, c_{ij}(u)} : i \notin A,\ j \in A,\ c_{ij}(u) > 0 \Big\}
\]
and the minimum over an empty set is $+\infty$.
\item[(ii)] $A_k(x + v) = A$ for every $v$ with $\norm{v} < r^\star(x)$, where
\[
  r^\star(x) = \min_{i \notin A,\ j \in A} \frac{\Delta_{ij}}{2 \norm{\theta_i - \theta_j}}
\]
and for every $r > r^\star(x)$ some $v$ with $\norm{v} < r$ has $A_k(x + v) \ne A$.
\item[(iii)] $r^\star(x) \ge \gamma_k(x)/2$, with equality exactly when $x$ lies on the segment joining a prototype at distance $d_{(k)}(x)$ in $A$ to a prototype at distance $d_{(k+1)}(x)$ outside $A$.
\end{enumerate}
\end{proposition}

A point that moves by less than half its gap therefore keeps its nearest prototypes, whatever the direction (part~(iii)).
Along a known direction, the distance $\varepsilon^\star(x, u)$ of part~(i) is at least half the gap.
The set of points whose $k$ nearest prototypes are $A$ is the order-$k$ Voronoi cell of $A$ \cite{sitawarin2021adversarial}.
Part~(i) is the distance from $x$ to the boundary of this cell along $u$, the split point of a continuous nearest-neighbor query \cite{tao2002continuous}, and part~(ii) is the distance to its nearest facet \cite{voravcek2022provably}.
With part~(ii), part~(iii) gives the bound used in moving-query search (Theorem~2 of \cite{song2001knearest}).

The usual router of a mixture of experts also picks nearest prototypes.
It scores a key $z$ by $s_e(z) = \inner{w_e}{z} + b_e$ for every expert $e$ and sends $z$ to the $k$ experts with the largest scores.
Let $R^2 \ge \norm{w_e}^2 + 2b_e$ for every $e$, and let $\theta_e = \big(w_e, (R^2 - \norm{w_e}^2 - 2b_e)^{1/2}\big)$.
Then $\norm{(z, 0) - \theta_e}^2 = \norm{z}^2 + R^2 - 2s_e(z)$, so these experts are the $k$ nearest prototypes of $(z, 0)$.
When every $b_e$ is zero, the added coordinate turns a search for the largest inner product into a search for the nearest point \cite{bachrach2014speeding,neyshabur2015symmetric}.
The regions of keys that share their experts are known to form a power diagram for $k = 1$, and one of order $k$ in general \cite{su2026sparsity}.
A power diagram is a Voronoi diagram in which a weight is added to each point's squared distance.
By part~(i), a key whose chosen experts all score strictly higher than the others keeps these experts, when it is moved along a unit vector $u$, exactly up to the smallest ratio $(s_j(z) - s_i(z))/\inner{u}{w_i - w_j}$ with a positive denominator.
Here $j$ runs over the chosen experts and $i$ over the others.

\subsection{Certified editing}\label{app:proofs-editing}

Proposition~\ref{prop:reach}(ii) is a case of a wider statement, which also covers edits at several layers, text that the model writes, and changes to a set of stored edits.

\begin{proposition}[Reach of a local change]\label{prop:local}
Let two models share every computation except the feedforward blocks of some layers.
Let the output of each of these blocks at a position be a function of the key there, and let every other computation at a position depend only on that position and earlier positions of the same sequence.
For each of these layers $\ell$ let $F_\ell$ be the set of keys at which its two blocks have different outputs.
\begin{enumerate}
\item[(i)] If, in the run of one of the two models on an input sequence, no key at a position up to $t$ lies in the set $F_\ell$ of its layer, both models have the same hidden states and outputs at every position up to $t$.
\item[(ii)] Let both models continue a prompt one token at a time, each token chosen by the same rule from the outputs so far, with the same random numbers if the rule draws any. If one of them writes a text on which no key at a position up to $t$ lies in the set $F_\ell$ of its layer, the other writes the same text through the token after position $t$.
\end{enumerate}
\end{proposition}

With codebooks at several layers, $F_\ell$ holds only keys that fire at layer $\ell$.
When the output of an expert is switched off, and the router and the weights of the other experts stay as they are, $F_\ell$ holds only keys that the router sends to this expert.
When the router may no longer choose the expert, $F_\ell$ holds only keys that the original router sends to this expert, provided that the router takes the largest scores over all experts, breaks ties in a fixed order of the experts, and normalizes its weights over the chosen experts.
The routers of Qwen3-30B-A3B and gpt-oss-20b normalize in this way, but that of OLMoE-1B-7B normalizes over all experts.
Experts have been switched off to steer a model \cite{fayyaz2026steermoe}. When this is done in one of these two ways, the model treats a text as before if the original router sends none of its keys to these experts.

In exact arithmetic a causal mixture of experts meets the conditions of Propositions~\ref{prop:reach} and~\ref{prop:local}, unless it limits the number of tokens that an expert takes \cite{fedus2022switch}.
In floating point an expert computes the products of all its tokens at once, and their rounding can depend on the size of this group.
A position that fires can change its own experts in later blocks and those of later positions, and with them the size of a group that also holds earlier positions or tokens of other texts in the batch. Their predictions can then move by rounding.
A run in which no key fires is the unedited run, rounding included (Appendix~\ref{sec:eval-moe}).

For a stored key $c$ of an edit in a codebook, let $h(c)$ be half the distance from $c$ to the nearest stored key of another edit, infinite when there is none.

\begin{lemma}[A cut between edits]\label{lem:cut}
Let $c$ be a stored key of an edit $(C, \nu)$ of a codebook.
A key nearer to $c$ than $\min\{r(c), h(c)\}$ receives the vector $\nu$.
\end{lemma}

The radii $\min\{r(c), h(c)\}$ cut the balls of every two edits apart.
By Lemma~\ref{lem:cut}, every key that fires under the cut gets the same vector without the cut.
GRACE sets two radii to half the distance in this way when the two edits ask for different answers but widens the stored ball when they ask for the same one \cite{hartvigsen2023aging}.
PENME and BalancEdit, which set their radii from a few prompts of each edit \cite{rizwan2025resolving,guo2025balancedit}, make no cut between edits.

\begin{proposition}[Distances as information]\label{prop:address}
Let $S$ be a positive definite and $B$ a positive semidefinite $d \times d$ matrix, and write $\mathcal{N}(c, S)$ for the normal law with mean $c$ and covariance $S$.
\begin{enumerate}
\item[(i)] Let $A$ be a $k \times d$ matrix with $A S A^\top = I_k$. At every key $z$, the log-likelihood ratio in nats of the law of $Az$ under $\mathcal{N}(c, S)$ against its law under $\mathcal{N}(n, S)$ is $\tfrac12 \norm{A(z - n)}^2 - \tfrac12 \norm{A(z - c)}^2$. If $z$ lies at distance $\varepsilon < \rho$ from $c$, where $\rho$ is half the least distance from $c$ to a reference key $n$ with $An \ne Ac$, both distances measured after applying $A$, the ratio is at least $2\rho(\rho - \varepsilon)$ for every such $n$.
\item[(ii)] Let a string's key be $M + W$ with independent $M \sim \mathcal{N}(\mu, B)$, set by the string, and $W \sim \mathcal{N}(0, S)$, set by its context. Let $\lambda_1 \ge \dots \ge \lambda_d$ be the eigenvalues of $S^{-1/2}(B + S)S^{-1/2}$, with orthonormal eigenvectors $u_1, \dots, u_d$. For every $k \le d$ and every $k \times d$ matrix $A$, the mutual information between $M$ and $A(M + W)$ is at most $\tfrac12 \sum_{i \le k} \log \lambda_i$ nats, with equality when the rows of $A$ are $u_1^\top S^{-1/2}, \dots, u_k^\top S^{-1/2}$.
\end{enumerate}
\end{proposition}

Whitening by the covariance within a class, and keeping the directions that say most about the class, is relevant component analysis \cite{barhillel2005learning}. Here the class is the string.
Probabilistic linear discriminant analysis has the model of part~(ii) and keeps the same directions \cite{ioffe2006probabilistic}.
In the Gaussian information bottleneck the directions of part~(ii) enter one by one, in the same order, as the weight on information about the class grows \cite{chechik2005information}.

In the next statement $\tau$ is the first time at which the text so far states the new fact, or the end of the text when no such time exists, and $E$ is the event that the text states the new fact.

\begin{proposition}[Least-information edit]\label{prop:least}
Let $\mathcal{P}$ be the unedited model's law of a sequence of $T$ tokens, $\tau \le T$ a stopping time, and $E$ an event decided by the tokens up to $\tau$, with $\mathcal{P}(E) > 0$.
\begin{enumerate}
\item[(i)] Among the laws $\mathcal{Q}$ with $\mathcal{Q}(E) = 1$, the relative entropy $\KL{\mathcal{Q}}{\mathcal{P}}$ is least at $\mathcal{Q}^\star = \mathcal{P}(\,\cdot \mid E)$ alone, where it equals $\log 1/\mathcal{P}(E)$.
\item[(ii)] On $E$, from time $\tau$ on, the next-token distributions of $\mathcal{Q}^\star$ are those of the unedited model.
\item[(iii)] For every law $\mathcal{Q}$ with $\mathcal{Q}(E) = 1$, the expected sum under $\mathcal{Q}$ of the relative entropies between its next-token distributions and those of $\mathcal{P}$ over the steps before $\tau$ is at least $\log 1/\mathcal{P}(E)$.
\end{enumerate}
\end{proposition}

Part~(i) is a case of Csisz\'ar's projections: $\mathcal{Q}^\star$ is the projection of $\mathcal{P}$ on the laws with $\mathcal{Q}(E) = 1$ \cite{csiszar1975idivergence}.
For language models under a condition on the whole text, that law \cite{khalifa2021distributional} and its divergence, the negative logarithm of the probability of $E$ \cite{kim2025guaranteed}, are known.
Part~(iii), on when the information is spent, follows by the chain rule and data processing up to a stopping time, as in lower bounds for sequential experiments \cite{kaufmann2016journal,garivier2019mathematics}.

A \emph{fire} is a position whose key fires. Count positions from $1$, and write $\bar p$ for the end of a fire at position $p$, infinite when the fire never ends.
The fire is \emph{in force} at $t$ when $p \le t < \bar p$.
The codebook's prediction after position $t$ is that of the model with the vectors of exactly the fires in force at $t$ added.
When a prompt of $t_0$ tokens is continued to $T$ tokens in all, let $\mathcal{F}$ be the set of steps $t$ with $t_0 \le t < T$ at which a fire is in force.

\begin{proposition}[A codebook with ends]\label{prop:scope}
Let the model meet the conditions of Proposition~\ref{prop:reach}, part~(ii) included, and let every fire have an end $\bar p > p$, possibly infinite, such that the event $\bar p \le t$ is determined by the tokens up to $t$.
\begin{enumerate}
\item[(i)] The codebook's predictions define one law of continuations for every prompt, and where no fire is in force they are the unedited model's.
\item[(ii)] The total variation distance of this law from the unedited model's over the first $T$ tokens is at most the unedited model's probability that $\mathcal{F}$ is not empty.
\item[(iii)] The relative entropy of this law from the unedited model's over the first $T$ tokens is the expected sum over $\mathcal{F}$, under this law, of the relative entropies between the two next-token distributions.
\end{enumerate}
\end{proposition}

\subsection{Steering along class-mean differences}\label{app:proofs-steering}

\begin{corollary}[Where the target's class mean is the nearest]\label{cor:entry}
Let $s \ne t$ be two classes with $\theta_s \ne \theta_t$, and let $\hat u = (\theta_t - \theta_s)/\norm{\theta_t - \theta_s}$.
For $i \ne t$ let $a_i = 2\inner{\hat u}{\theta_t - \theta_i}$ and $b_i = d_t(x)^2 - d_i(x)^2$, with $\max \emptyset = -\infty$ and $\min \emptyset = +\infty$.
The nearest prototype of $x + \varepsilon \hat u$ is $\theta_t$ exactly for $\varepsilon$ in the open interval
\[
  \Big( \max_{i \ne t,\ a_i > 0} \frac{b_i}{a_i},\ \min_{i \ne t,\ a_i < 0} \frac{b_i}{a_i} \Big)
\]
provided $b_i < 0$ for every $i$ with $a_i = 0$, and for no $\varepsilon$ otherwise.
The term $i = s$ has $a_s = 2\norm{\theta_t - \theta_s} > 0$ and $b_s/a_s = \inner{\hat u}{m - x}$ with $m = (\theta_s + \theta_t)/2$.
\end{corollary}

\begin{corollary}[The steering curve under nearest-prototype assignment]\label{cor:curve}
In the setting of Corollary~\ref{cor:entry} with $K = 2$, let $x$ be drawn from a distribution $\mathcal{D}$ with mean $\mu$, and let $\sigma_\parallel$ be the standard deviation of $\inner{\hat u}{x}$ under $\mathcal{D}$.
Write $\delta = \norm{\theta_t - \theta_s}$ and $\alpha(x) = \inner{\hat u}{m - x}/\delta$.
The fraction of $\mathcal{D}$ assigned to $\theta_t$ after the push $x \mapsto x + \alpha \delta \hat u$ is $\mathcal{D}(\alpha(x) < \alpha)$. The mean and standard deviation of $\alpha(x)$ are $\inner{\hat u}{m - \mu}/\delta$ and $\sigma_\parallel/\delta$.
\end{corollary}

\section{Editing: protocol and further results}\label{app:editing}

\subsection{Protocol}\label{sec:eval-protocol}

Our edits below store one vector for each subject, fitted with ROME's objective on the unedited model (Appendix~\ref{sec:eval-several}), except where a version uses another vector.
CounterFact~\cite{meng2022romeedit} gives each prompt two answers, the old one and the new one. The model \emph{prefers} the answer whose tokens have the higher mean log-probability, each token given the preceding tokens. A score is the share of prompts on which it prefers the intended answer: the new fact on the edited question (\emph{efficacy}) and on two rephrasings (\emph{generalization}), and the old fact on 10 prompts about neighboring subjects, the \emph{neighboring questions} (\emph{specificity}).
ZsRE questions~\cite{levy2017zeroshot} are scored under two published protocols: MEMOIR's $1{,}000$ questions edited one at a time, each toward a new answer \cite{wang2025memoir}, and AlphaEdit's $2{,}000$ questions edited in batches of $100$, each toward its original answer \cite{fang2025alphaedit}.
Both score the share of an answer's tokens predicted by the model, on the edited question (\emph{reliability} in the first protocol, efficacy in the second), on a rephrasing (generalization) and on an unrelated question.
There the first protocol counts the tokens whose prediction the edits leave unchanged (\emph{locality}), and the second the correct ones (specificity).
On Llama, the published code of the second protocol counts the begin-of-text token as the first token of every unrelated answer. With or without edits, the model does not predict this token or the answer's first token after it on any of the $2{,}000$ records, so the unedited model itself scores only $31.9$.
The models are GPT-2 XL~\cite{radford2019language}, two Llama-3 instruction models of 8 billion parameters~\cite{grattafiori2024llama3} and Mistral-7B-v0.1, with six current instruction models for the contexts of Section~\ref{sec:eval-ends}.
On all of these models, each prompt that the unedited pass certifies kept its scores exactly.
The mixtures of experts are described in Appendix~\ref{sec:eval-moe}.
For Figure~\ref{fig:certificate}(b), MEMIT and AlphaEdit are run on GPT-2 XL with their published update rules and hyperparameters, on the first $1{,}000$ CounterFact records in one batch, at layers $13$ to $17$. The unedited model prefers the same answers in these two runs and in the run of our editor.
With $10{,}000$ edits stored, $1{,}000$ of their records are scored.
Intervals in brackets are $95\%$ bootstrap intervals over the scored records, paired where two rules are compared. Differences are computed before rounding.

One block is edited in each model, with layers counted from $0$: layer $17$ of GPT-2 XL, $3$ of Llama-3.1-8B-Instruct, $5$ of Mistral-7B, and $1$ (CounterFact) or $2$ (ZsRE) of Llama-3-8B-Instruct.
The six instruction models of Section~\ref{sec:eval-ends} are Llama-3.1-8B-Instruct~\cite{grattafiori2024llama3}, Qwen3-8B~\cite{yang2025qwen3}, Gemma-2-9B-it~\cite{gemmateam2024}, Mistral-7B-Instruct-v0.3~\cite{jiang2023mistral}, OLMo-2-1124-7B-Instruct~\cite{team2025olmo} and Phi-4-mini-instruct~\cite{abouelenin2025phi4mini}, edited at layer $6$ (Qwen3-8B) or $3$ (the other five).
Keys are read at the input of the edited block.
Every editing question is continued as plain text, without a chat template.
Layer $17$ is ROME's choice for GPT-2 XL. Each other layer is, among a few candidates fixed in advance, the one with the highest harmonic mean of the three scores on records outside the scored ones; ties go to the earlier layer. For this choice, keys were read at the input of the block's output projection (Appendix~\ref{sec:eval-raw}). The layers of the mixtures of experts are given in Appendix~\ref{sec:eval-moe}.

The key at the first position of a text is a function of its first token alone, so the keys that can occur there form a finite list, one per token of the vocabulary.
The reference set holds all of them, with $20{,}000$ keys drawn at random from positions $8$ and later, counted from $0$, in windows of up to $256$ tokens of WikiText-103 validation text~\cite{merity2016pointer}, and $15{,}000$ to $17{,}500$ keys at the other positions before $8$.
Held-out text is the test text of the same corpus.
By Proposition~\ref{prop:nearest}(i) no text fires at its first position unless the key of its first token there is itself a stored key, as for an edit whose prompt opens with a one-token subject.
Such a key is the edit's own, so it does not count as a reference key; the four CounterFact codebooks on dense models hold $4$ to $32$ of them.

For each model the editor estimates the covariance $S$ of a string's key between contexts from the keys of $3{,}000$ capitalized strings of WikiText-103 training text, each placed after nine left contexts of which the first is empty.
It estimates $B + S$ from its reference keys at later positions.
The $512$ most informative directions of Proposition~\ref{prop:address}(ii) are kept.
A ridge of $0.01$ times the mean eigenvalue of $S$ is added to $S$.
The first stored key of an edit is the key in its own prompt, which therefore fires at any positive radius, whatever else is stored.
The second is the mean of the subject's keys over ROME's context templates, each placed before that prompt. These are the empty text and $20$ short texts of at most $10$ tokens, each drawn from the unedited model by top-$5$ sampling and followed by a full stop. The three mixtures of experts share one set (Appendix~\ref{sec:eval-moe}).
The third is the same mean with the subject's name and a full stop at the start of each of these texts, which makes the name in the prompt a later mention.

The vector of an edit starts at zero and is added at the subject's last token. Adam fits it with a learning rate of $0.5$ in at most $25$ iterations ($20$ on GPT-2 XL), and in twice as many for a subject with several facts. The last iteration only measures the loss.
The loss has three terms. The first is the negative log-probability per token of the new answer after the prompt, averaged over the $21$ contexts and over the facts of the subject. The second is $0.0625$ times the relative entropy of the edited model's next-token distribution from the unedited model's at the end of the subject's name, with nothing before the name. The third is $10^{-3}$ ($0.5$ on GPT-2 XL) times the length of the vector, divided by the squared length of the block's output at the subject's last token in the prompt alone.
After each iteration, the vector is shortened to at most $4$ times the length of that output. The fit stops once the loss is below $0.05$.

A codebook changes no weight, so each of its vectors can be fitted on the unedited model when its request arrives, and refitted on all of its subject's requests when a further one arrives.
Storing the requests one at a time therefore gives the codebook reported here.
An edit is withdrawn by deleting its stored keys and vector, which leaves the other edits' radii unchanged. To change or withdraw one of several facts of a subject, the subject's vector is fitted again on its current facts only.
An editor of the weights fits each edit, or each batch, in the model that holds the earlier ones.
The codebooks run in bfloat16, and AlphaEdit's code loads the model in float32.
On an NVIDIA L40S, one fit on Llama-3-8B-Instruct took $1.33$ seconds on average over the $2{,}000$ edits.
AlphaEdit edits layers $4$ to $8$ and NeuralDB layer $7$.
AlphaEdit's paper describes its records as drawn at random, while its code takes the first $2{,}000$; the code is followed here.
MEMOIR's run script prepends $10$ self-generated prefixes of $10$ tokens to each edit; the codebook uses its own $21$ contexts.

\subsection{Against published editors}\label{sec:eval-against}

\begin{figure}[tbp]
\centering
\includegraphics[width=\linewidth]{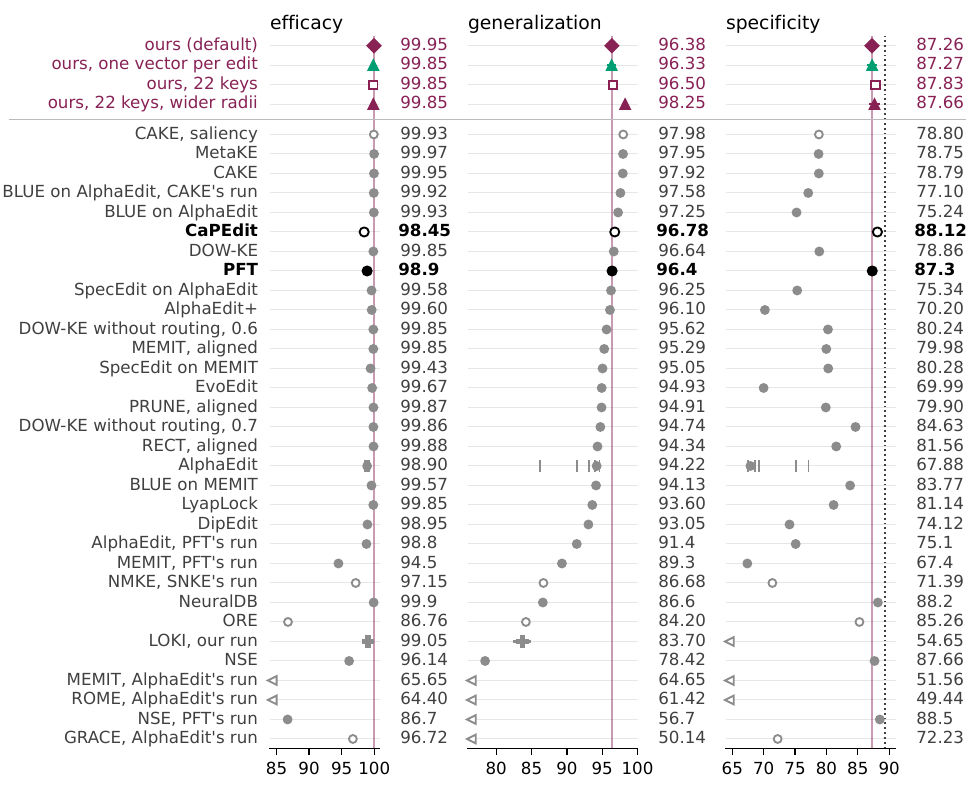}
\caption{\textbf{On CounterFact, CaPEdit and PFT are the only published editors that reach our default version on both rephrased and neighboring questions.}
Scores ($\times 100$) on Llama-3-8B-Instruct after $2{,}000$ edits, printed at the right of each axis.
Efficacy, generalization and specificity are the scores on the edited, rephrased and neighboring questions.
The published editors are in order of generalization.
Black marks those that reach our default version (vertical line) in both generalization and specificity, compared at the number of decimals given in their source.
CaPEdit first trains a network on about $10{,}000$ other facts of the benchmark.
The dotted line is the specificity of the unedited model, $89.3$.
\emph{X's run}: the authors of X ran an editor that is not theirs. \emph{X on Y}: X applied to Y.
\emph{Aligned}: MEMIT, RECT or PRUNE in sequence, aligned with a single batch update of all the edits. \emph{Saliency}: CAKE with its layers weighted by gradient saliency. \emph{Without routing}: DOW-KE with its subject routing switched off and its subspace threshold at $0.6$ or $0.7$.
\emph{Our run} (filled plus): our own run of a published editor, LOKI, at its authors' settings for ZsRE.
The second of our rows has a vector for each edit of a subject. So do the two rows with $22$ keys, which store ROME's template keys and their mean (Appendix~\ref{sec:eval-raw}).
Bars are $95\%$ bootstrap intervals over records, of our scores and of our run. Where one of our rows shows none, its interval is narrower than the mark. The published scores come without intervals. Ticks show AlphaEdit in seven later runs by other authors.
An open triangle at an edge stands for a score beyond that end of the axis. Open circles stand for scores whose source table states no number of edits.}
\label{fig:editors-counterfact}
\end{figure}

Figure~\ref{fig:editors-counterfact} sets the codebook with one vector per subject, our default version, beside the published editors. The codebooks are scored here without an end to their edits. The statement rule leaves the CounterFact scores of our default version as they are and lowers its ZsRE scores on edited and rephrased questions by at most $0.3$ points (Appendix~\ref{sec:eval-whole}).
On the rephrased questions of CounterFact, CAKE, MetaKE, DOW-KE and BLUE on AlphaEdit are ahead of the codebook by at most $1.7$ points.
They get $8$ to $12$ points fewer neighboring questions right.
PFT is level with the codebook on both scores.
CaPEdit is ahead by $0.4$ points on rephrased questions and by $0.9$ on neighboring ones.
NeuralDB is $0.9$ points ahead of the codebook on neighboring questions and scores $9.8$ points lower on rephrasings.
AlphaEdit is behind on both counts. On neighboring questions the gap is $19$ points in its authors' run and $10$ to $20$ points in seven later runs by other authors \cite{wang2025lyaplock,fei2025neuraldb,wang2026labyrinth,liu2026alphaedit,liu2026cake,liu2026metake,katz2026finetuning}. The two runs with the smallest gaps score lowest on rephrasings, at $86\%$.
In these seven runs, AlphaEdit scores $86.21$ to $94.60$ on rephrased questions and $67.50$ to $77.16$ on neighboring ones.
LOKI \cite{eskandar2026loki} and MEMOIR \cite{wang2025memoir} edit one question at a time. We ran LOKI on the records of the CounterFact set and of the batched ZsRE set, and MEMOIR on those of the batched ZsRE set, taken one after another. As a check, we also ran both editors on the task for which their authors report scores, $1{,}000$ ZsRE edits made one at a time. Our run of LOKI scores $91.1$, $86.4$ and $88.6$ in reliability, generalization and locality, against the published $91$, $87$ and $88$, and our run of MEMOIR $93.7$, $85.4$ and $99.8$, against $94$, $85$ and $100$. LOKI's authors give no settings for CounterFact, so it ran there with their settings for ZsRE. It scores $99.1$ on the edited questions, $83.7$ on the rephrased ones and $54.7$ on the neighboring ones.

\begin{figure}[tbp]
\centering
\includegraphics[width=\linewidth]{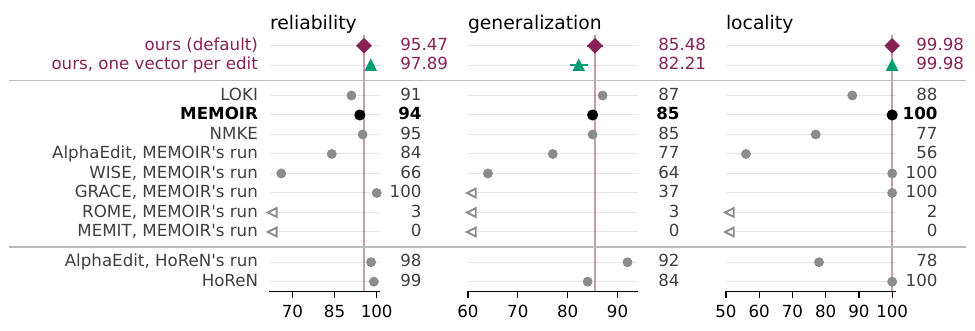}
\caption{\textbf{On ZsRE questions edited one at a time, our default version matches MEMOIR, while LOKI and NMKE change more unrelated answers.}
Scores ($\times 100$) on Llama-3-8B-Instruct after $1{,}000$ edits, drawn as in Figure~\ref{fig:editors-counterfact}. The published scores are printed without decimals in their sources.
LOKI, NMKE and HoReN took their own samples of ZsRE.
The last two rows come from HoReN's paper. Its released code edits each question toward its original answer, and MEMOIR's toward a new one. Reliability is the score on the edited question. The third score is locality, which compares each answer with the unedited model's own, so the unedited model has $100$.}
\label{fig:editors-single}
\end{figure}

In MEMOIR's set (Figure~\ref{fig:editors-single}) the codebook matches MEMOIR, with a reliability of $95.5$ against $94$ and a generalization of $85.5$ against $85$.

\begin{figure}[tbp]
\centering
\includegraphics[width=\linewidth]{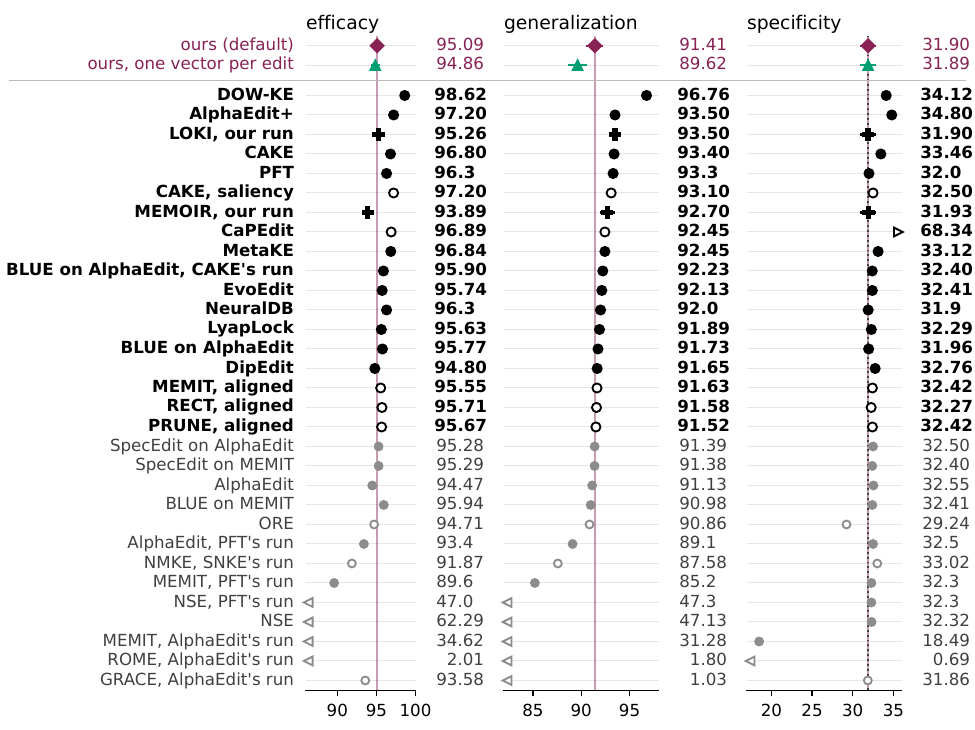}
\caption{\textbf{On ZsRE questions edited in batches, $16$ of $29$ published runs are ahead of our default version on rephrased questions, and only DOW-KE's by more than $2.1$ points.}
Scores ($\times 100$) on Llama-3-8B-Instruct after $2{,}000$ edits in batches of $100$, each toward its question's original answer, drawn as in Figure~\ref{fig:editors-counterfact}.
The filled pluses are our own runs of LOKI and MEMOIR, which apply one edit at a time.
CaPEdit's table gives it a specificity of $68.34$ and the unedited model $31.89$.
Specificity is here the share of the tokens in unrelated answers that are predicted correctly.
Our default version has the specificity of the unedited model, $31.9$ (dotted line). Appendix~\ref{sec:eval-protocol} says why it is low.}
\label{fig:editors-batches}
\end{figure}

With one vector per edit it is more reliable, at $97.9$, and generalizes less, at $82.2$.
LOKI \cite{eskandar2026loki} and NMKE \cite{liu2025edit} edit the weights one question at a time. They generalize at $87$ and $85$ but change more unrelated answers, at locality $88$ and $77$ against the codebook's $100$.
Both took their own samples of ZsRE.
HoReN's authors report a generalization of $84$ for HoReN, at locality $100$, and of $92$ for their run of AlphaEdit, at locality $78$ \cite{fang2026horen}. Their released code edits each question toward its original answer, where MEMOIR's set asks for a new one.
In AlphaEdit's set (Figure~\ref{fig:editors-batches}) the codebook's efficacy, $95.09$, is above AlphaEdit's and at most $1.3$ points below BLUE's, NeuralDB's and PFT's. It is $1.8$ points below MetaKE's and CaPEdit's, and $3.5$ below DOW-KE's.

In generalization, MetaKE and CaPEdit are ahead of the codebook by $1.0$ points, PFT by $1.9$ and DOW-KE by $5.3$.
CAKE and AlphaEdit+ are ahead of the codebook there by $1.7$ to $2.1$ points in both efficacy and generalization.
In our runs on these questions, LOKI generalizes at $93.5$ and MEMOIR at $92.7$, ahead of the codebook by $2.1$ and $1.3$ points, at an efficacy of $95.3$ and $93.9$. Both leads in generalization exceed sampling error: their $95\%$ bootstrap intervals over records are [$1.2$, $3.0$] and [$0.3$, $2.3$] points. The leads lie mainly on the $729$ records whose subject has no other edit, where the codebook scores $87.8$, LOKI $92.3$ and MEMOIR $91.9$. On the other $1{,}271$ records, the differences are within sampling error. Over all records, the $21$ where no key fires on the rephrased question account for $0.6$ points of LOKI's lead and $0.8$ points of MEMOIR's.
No other editor in Figure~\ref{fig:editors-batches} is ahead by more than $0.9$ in efficacy or generalization.

Each published score is transcribed from the work that introduced the editor, or from the run named in its row.
On the set edited one question at a time, these works are MEMOIR \cite{wang2025memoir}, HoReN \cite{fang2026horen}, LOKI \cite{eskandar2026loki} and NMKE \cite{liu2025edit}.
On the other two sets, they are AlphaEdit \cite{fang2025alphaedit}, NeuralDB \cite{fei2025neuraldb}, BLUE \cite{li2026rethinkingb}, DOW-KE \cite{chen2026dowke}, MetaKE \cite{liu2026metake}, PFT \cite{katz2026finetuning}, CaPEdit \cite{wu2026capedit}, CAKE \cite{liu2026cake}, SpecEdit \cite{liu2026specedit}, AlphaEdit+ \cite{liu2026alphaedit}, EvoEdit \cite{lyu2026evoedit}, LyapLock \cite{wang2025lyaplock}, DipEdit \cite{chen2026relaxing}, NSE \cite{jiang2025neuronlevel} and ORE \cite{yu2026orthogonal}.
The aligned versions of MEMIT, RECT and PRUNE come from~\cite{wang2026labyrinth}, where their sequential editing is aligned with a single batch update of all the edits. The authors of the editor SNKE \cite{liu2027structureguided} ran NMKE.
ORE and the aligned editors are shown at their scores for edits in sequence.
HoReN, LOKI and NMKE, shown after $1{,}000$ edits one at a time, took their own samples of ZsRE.
HoReN's answers are decoded greedily, while those of the codebook are scored token by token along the intended answer.
Runs of one editor by different authors can differ far more than the leading editors differ from each other.
For MEMIT after $2{,}000$ CounterFact edits in batches of $100$, AlphaEdit's authors report $64.65$ on rephrased questions and $51.56$ on neighboring ones, and PFT's authors $89.3$ and $67.4$.

Apart from our run of LOKI, the editors of Figure~\ref{fig:editors-counterfact} come from a search for works that test on CounterFact with Llama-3-8B-Instruct and $2{,}000$ edits.
The search ended on December 27, 2026. It went through the works that cite AlphaEdit and the titles of papers at the main conferences on machine learning and natural language processing since 2025. It screened the full texts of more than $1{,}500$ papers.
Of all editors found, only CaPEdit and PFT score as high on rephrased questions as our default version and above $79\%$ on the neighboring ones. Among the editors shown that score as high on rephrased questions, the next best on neighboring ones is DOW-KE, at $78.9\%$.
For every editor left out that reports both scores, one of the editors shown is ahead on both.
For the scores of CaPEdit, ORE and GRACE, for CAKE's row marked \emph{saliency} and for SNKE's run of NMKE, the source table states no number of edits. These tables repeat rows of runs with $2{,}000$ edits, so the scores taken from them are shown as well, with open circles.
For its main runs on ZsRE, CaPEdit's paper states $8{,}000$ edits in batches of $20$. In Figure~\ref{fig:editors-batches} the aligned versions of MEMIT, RECT and PRUNE have open circles too: their source states the number of edits for CounterFact only, and calls $2{,}000$ edits its main setting.
The sources of NeuralDB and EvoEdit give no batch size, and that of AlphaEdit+ refers to AlphaEdit's settings.
Some sources name the model only as Llama-3-8B. AlphaEdit's released code runs the instruction model. In $10$ of the sources, the same tables give the unedited model's scores, all within $0.3$ points of ours.

\subsection{First choices and written text}\label{sec:eval-written}

A CounterFact score counts a preference between two given answers, and a model can prefer the new answer while it ranks a third word first.
The edited and rephrased questions of the default version on Llama-3-8B-Instruct, with $2{,}000$ edits stored, were therefore scored once more. The new answer is the model's \emph{first choice} on a question when each of its tokens is the most likely one, given the preceding tokens.
It is the first choice on $1{,}999$ of the $2{,}000$ edited questions and on $2{,}632$ of the $4{,}000$ rephrased ones, $65.8\%$ [$64.1$, $67.5$]. Before editing, the new answer is the first choice on $6$ of the edited questions and on $20$ of the rephrased ones.
The old answer is the unedited model's first choice on $489$ of the edited questions and on $821$ of the rephrased ones, $20.5\%$ [$19.0$, $22.1$]. To be the first choice, an answer has to come as the next word. The vector of an edit is fitted for this on the edited question, while a rephrased question can lead to other words first. On the $821$ rephrased questions where the unedited model ranks the old answer first, the new answer is the first choice after editing on $91.0\%$, against $59.3\%$ on the other $3{,}179$. After editing, the old answer is the first choice on $1$ of the edited questions and on $33$ of the rephrased ones.
Of the new answers, $1{,}960$ have one token.
On the three mixtures of experts, the new answer is the first choice on $61.5$ to $78.1\%$ of the rephrased questions (Appendix~\ref{sec:eval-moe}).

Texts of up to $100$ tokens were also generated with these $2{,}000$ edits stored, $10$ for each of the first $100$ records, from the openings that CounterFact gives for a record. An opening names the subject. Some openings lead straight to the edited fact, such as \emph{The production of Porsche 911 is overseen by}. Others ask for something else about the subject. For an edit of the country of origin of the film \emph{Shree Pundalik}, one opening is \emph{Where Shree Pundalik is from, people speak the language of}.
A text counts when the answer stands in it as whole words after the first mention of the subject. Later mentions of the subject's name are left out of the count, because the name can itself hold an answer, as \emph{Porsche 911} holds \emph{Porsche}.
The new answer stands in $66.9\%$ of the texts [$61.5$, $72.4$] under the statement rule, in $67.5\%$ without an end and in $63.4\%$ under the passage rule, against $1.3\%$ before editing. Every text written with the edits stored has an unedited counterpart, written from the same opening with the same random numbers. In $139$ of the $1{,}000$ counterparts, at most six words stand between the first mention of the subject and the old answer. Under the statement rule, the new answer stands in $93.5\%$ of the texts with such a counterpart and in $62.6\%$ of the other $861$.
The old answer stands in $41.1\%$ of the unedited model's texts [$34.8$, $48.0$], in $11.0\%$ of the texts without an end, in $16.3\%$ under the statement rule and in $20.8\%$ under the passage rule. Of the $163$ texts with the old answer under the statement rule, $142$ state the new answer before the old one.

\FloatBarrier
\subsection{The rules between edits in full}\label{sec:eval-rules}

\begin{figure}[tbp]
\centering
\includegraphics[width=\linewidth]{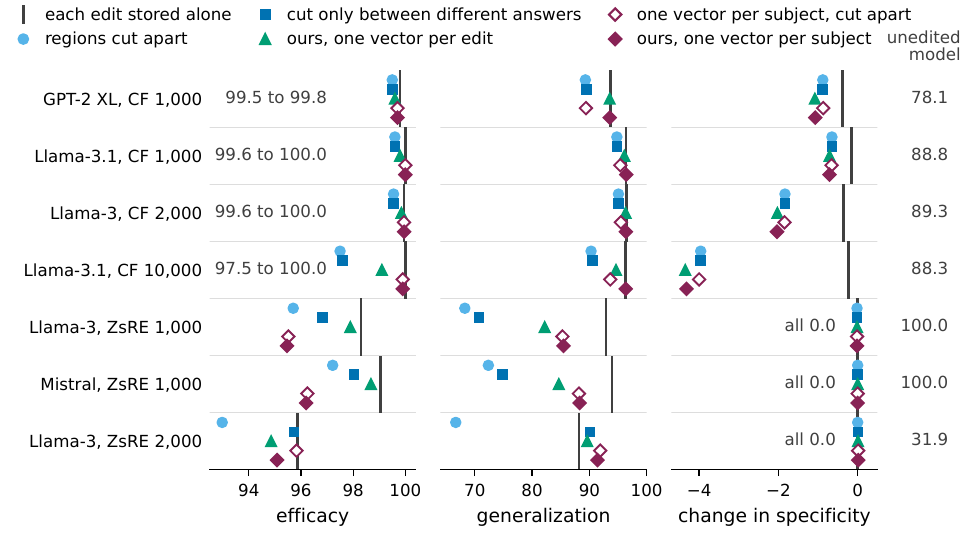}
\caption{\textbf{The rule between edits matters mostly for generalization.}
From rule to rule, generalization varies by $1.3$ to $25.2$ points, efficacy by at most $2.9$ and specificity by at most $0.4$.
Scores $\times 100$ of the edits scored in each set.
The numbers inside the plots give the range of efficacy in each CounterFact row and the change in specificity in each ZsRE row.
\emph{Regions cut apart}, \emph{ours, one vector per edit} and \emph{ours, one vector per subject} are as in Figure~\ref{fig:rules}.
\emph{Cut only between different answers}: the same cut, only between edits that ask for different answers, the case in which GRACE cuts \cite{hartvigsen2023aging}.
\emph{One vector per subject, cut apart}: the regions of edits of different subjects cut apart.
In the one-at-a-time protocol, efficacy is reliability and specificity is locality. That protocol's locality compares each answer with the unedited model's own, so the unedited model has $100$.
Ticks: each edit stored alone. Specificity is drawn as its change from the unedited model, whose own specificity stands at the right.
CF is CounterFact.}
\label{fig:rules-in-full}
\end{figure}

Figure~\ref{fig:rules-in-full} plots every score of the seven sets of Figure~\ref{fig:rules}.
On the four CounterFact sets, the nearest stored key scores $93.6$ to $96.3$ on rephrased questions with one vector per edit and $93.6$ to $96.5$ with one vector per subject. Each edit stored alone scores $93.7$ to $96.5$.
Against the cut, the nearest stored key gains $4.3$ points of generalization at $1{,}000$ CounterFact edits on GPT-2 XL and $4.4$ at $10{,}000$ on Llama-3.1-8B-Instruct.
On ZsRE it gains $14.0$ points [$12.2$, $15.7$] on Llama-3 and $12.3$ [$10.7$, $13.9$] on Mistral-7B in MEMOIR's protocol, and $23.0$ [$21.5$, $24.4$] in AlphaEdit's.
In AlphaEdit's set the cut only between different answers generalizes $0.5$ points further than the nearest stored key [$0.2$, $0.8$].
On the $399$ of MEMOIR's $1{,}000$ records whose subject has several edits with different answers, one vector per subject raises generalization from $65.1$ to $72.2$ on Llama-3 and from $69.7$ to $78.5$ on Mistral-7B.
It lowers their reliability from $98.0$ to $91.5$ and from $98.7$ to $92.4$.

With one vector per subject no radius is cut between a subject's own edits.
A cut between subjects costs $0.9$ to $4.2$ points of generalization on CounterFact and $0.2$ and $0.1$ on MEMOIR's ZsRE questions, and gains $0.5$ on AlphaEdit's.

At $10{,}000$ edits on Llama-3.1-8B-Instruct, with one vector per subject, specificity falls by $4.32$ points [$3.69$, $4.93$] from the unedited model's.
Of these, $3.76$ come from the $1{,}542$ of $10{,}000$ neighboring questions in which the name of another edited subject stands.
The $757$ prompts among them that ask for exactly the fact changed by that subject's edit account for $2.94$. The $45$ in which the edited name is part of a longer one, as \emph{Donkey Kong} is in \emph{Donkey Kong Jr.}, account for $0.09$.
Of the $4.32$ points, the other $0.56$ come from $332$ prompts that contain no name of another edited subject and on which an edit acts. The remaining $8{,}126$ prompts, all certified, lose nothing.
No key fires at a first position of held-out text, and from position $8$ on, the four CounterFact codebooks fire at $3$, $4$, $23$ and $35$ of $20{,}000$ keys.

The cut only between different answers applies to every two edits that ask for different answers. GRACE cuts fewer of these pairs. It cuts a new key only against the nearest key stored earlier, and only where their balls overlap. We ran this order of cutting as well, without GRACE's widening of a ball for a shared answer.
Sparing the edits that share an answer is enough to keep the nearest stored key's generalization in AlphaEdit's set, edited in batches, where the edits of one subject mostly ask for one answer in different words.
In MEMOIR's set, edited one at a time, they mostly ask for different answers. There that cut loses $11.5$ points of generalization against the nearest stored key on Llama-3 and $9.9$ on Mistral-7B, and cutting in GRACE's order loses $9.7$ and $8.1$.
Against edits stored alone, the nearest stored key's loss in MEMOIR's set falls on subjects with several edits. One vector per subject recovers part of this loss.
In AlphaEdit's set, one vector per subject generalizes further than each edit stored alone, and all of that gain is on the $1{,}258$ records whose subject has other edits with the same answer.

\subsection{Raw keys and two reference sets}\label{sec:eval-raw}

\begin{figure}[tbp]
\centering
\includegraphics[width=\linewidth]{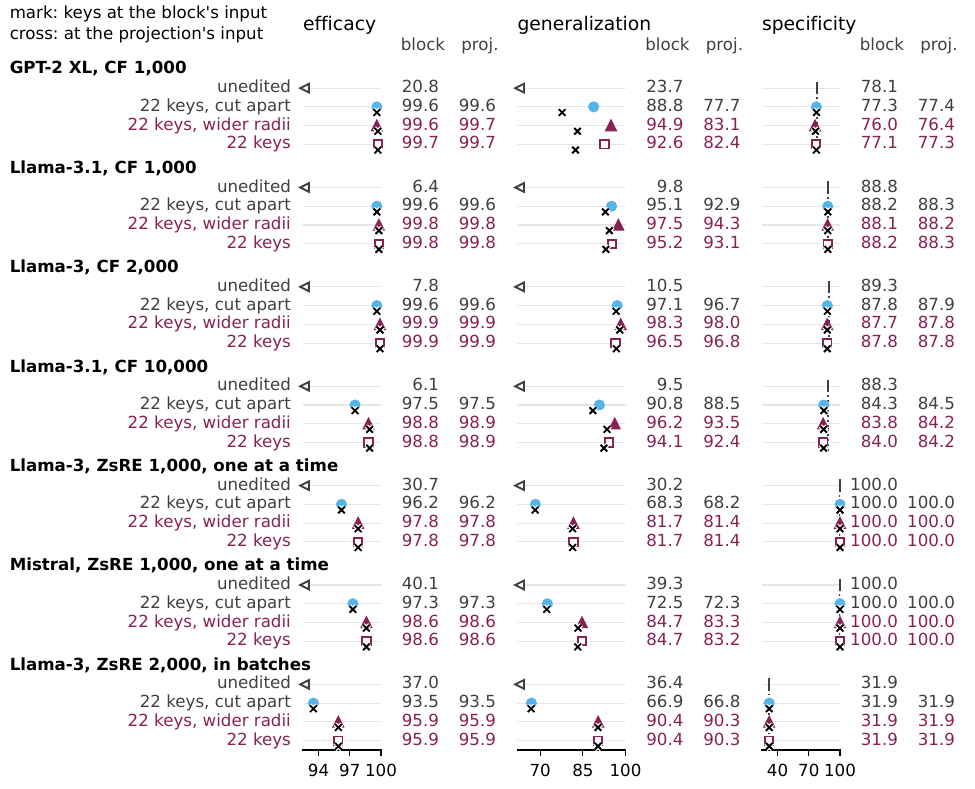}
\caption{\textbf{With raw keys and equal radii the nearest stored key raises generalization at both places where keys are read, with specificity near the cut's.}
Scores ($\times 100$) of the edits scored in each set, with $22$ keys per edit. Filled and open marks, and the values under \emph{block}: keys read at the block's input. Crosses, and the values under \emph{proj.}: keys read at the input of its output projection.
The row \emph{22 keys, cut apart} has radii cut between edits. The row \emph{22 keys, wider radii} has the same radii without the cut, with reference keys from position $8$ on. The row \emph{22 keys} has no cut, with reference keys at every position, which narrow the radii.
The dotted line is the specificity of the unedited model. In the one-at-a-time protocol, specificity is locality, which compares each answer with the unedited model's own, so the unedited model has $100$. The unedited model reads no keys, so its one score stands under \emph{block}.
An open triangle at the left edge stands for a score to the left of the axis. CF is CounterFact.}
\label{fig:raw-rules}
\end{figure}

The versions with $22$ keys in Figure~\ref{fig:frontier}(a) store ROME's $21$ template keys and their mean, in the raw metric and with one vector per edit.
Figure~\ref{fig:raw-rules} gives their scores in the seven sets, for keys read at the block's input or at the input of its output projection, where the vector is added to that projection's output.
At equal radii the nearest stored key generalizes further than the cut in every set.
At the block's input it generalizes $6.1$ points further at $1{,}000$ CounterFact edits on GPT-2 XL and $5.4$ at $10{,}000$ on Llama-3.1-8B-Instruct, and $12.3$ to $23.5$ points further on the three ZsRE sets.
On the questions of Figures~\ref{fig:editors-single} and~\ref{fig:editors-batches}, $22$ keys with reference keys at every position score $81.7$ and $90.4$ on rephrased questions, below the default's $85.5$ and $91.4$.

The two versions with $22$ keys differ in their reference keys.
Those of the version with wider radii (triangles) come from position $8$ of a text onward, and those of the other (squares) from every position.
At the block's input, reference keys at every position cost the four CounterFact codebooks $1.8$ to $2.3$ points of generalization. The certificate needs them.
With reference keys from position $8$ on, the codebook on GPT-2 XL, in which the prompts of four edits open with a one-token subject, fires at the key of every first token, and so at all $2{,}500$ first positions of held-out texts. It therefore certifies no text.
First-token keys of that model lie apart from all later ones.
With the Llama tokenizer there are $2{,}502$ such positions, and the three Llama codebooks fire at $1$ to $5$ of them.
First tokens are a special case for weight editors too.
On GPT-2 XL and GPT-J, in nearly all cases in which a ROME update collapses the model, the subject is the prompt's first token \cite{yang2024fall}.
With reference keys at every position, the only first tokens that fire on any model are one-token subjects of the edits themselves, and no first position of held-out text fires.

\subsection{Choosing the stored keys of a subject}\label{sec:eval-address}

The key at the last token of a subject depends on the text before the subject, so a subject has a different key in each context.
Propositions~\ref{prop:reach} and~\ref{prop:nearest} use only the triangle inequality, so they hold with every distance taken between images $Az$ of the keys under a fixed matrix $A$, if two keys count as equal when their images are equal.
The editor takes the matrix that whitens the movement of a string's key between contexts and keeps the $512$ directions that say most about which string it is (Proposition~\ref{prop:address}).
Under a Gaussian model half the difference between a key's squared distances to a reference key and to a stored key is then a log-likelihood ratio in nats.
Three keys are stored per edit: the key in the edit's own prompt, the mean of the subject's keys over ROME's context templates, and the same mean at a later mention of the subject.
In this metric that is $1{,}536$ numbers, against the $90{,}112$ of ROME's $21$ template keys and their mean at width $4{,}096$.

The metric, the number of its directions and the stored keys were chosen on development records: $2{,}000$ ZsRE and $2{,}000$ CounterFact records, none of them in a scored set and none sharing a subject with one.
Codebooks of $1{,}000$ and $2{,}000$ edits were stored on five pairs of model and benchmark: GPT-2 XL, Llama-3.1-8B-Instruct and Llama-3-8B-Instruct on CounterFact, and Llama-3-8B-Instruct and Mistral-7B on ZsRE.
Llama-3-8B-Instruct was edited at layer $2$ for both benchmarks here.
Only keys were read, so no answer entered the choice.
The candidates were $25$ configurations, five metrics with five sets of stored keys each. The metrics are the raw one and four fitted ones, with $128$ or $512$ directions, fitted to the movement of a string's key between contexts that do not mention the string before or between all contexts. The sets are the mean key of a first mention, the mean keys of a first and of a later mention, these two with the key in the edit's own prompt, ROME's $21$ template keys with their mean, and the same $22$ keys for both mentions.
The keys \emph{recognize} a rephrasing when an edit of its own subject is the first to act on the question.
The score of a configuration is the mean of two shares: of rephrasings that are recognized with nothing before them, and of rephrasings recognized after the stated fact, which are the \emph{later mentions}.
A configuration was admitted when, against the $22$ raw keys, it fired on at most $1.25$ times as many held-out keys plus $10$ and on at most half a point more of the prompts about other questions, and recognized at most half a point fewer of the edits' own prompts.
All these shares are averaged over the two sizes and the five pairs. The fires on held-out keys are counted with $2{,}000$ edits stored and summed over the pairs. A share given for one pair is averaged over the two sizes.
Within half a point of the best admitted score, the configuration with the fewest keys was taken.

On these development records, the $22$ raw keys, all of a first mention, recognize $14.7\%$ of later mentions on GPT-2 XL and $91.3\%$ on average over the other four pairs of model and benchmark.
Three raw keys, one of them of a later mention, recognize $77.9\%$ and $97.1\%$, and three keys in the fitted metric $81.9\%$ and $97.1\%$.
Of rephrasings with no statement of the fact before them, the $22$ keys recognize $91.7\%$ and $98.1\%$, and the three keys in the fitted metric $89.9\%$ and $98.1\%$.
On $200{,}000$ keys of held-out text, $40{,}000$ for each pair, the fitted metric fires $47$ times and the raw one $30$ times.
Stored alone, the three keys generalize at $93.7$ on the first $1{,}000$ CounterFact records in GPT-2 XL, against $92.7$ for the $22$ raw keys, a difference of $+1.0$ [$0.1$, $1.9$].

\subsection{Ending an edit}\label{sec:eval-scope}

\begin{figure}[tbp]
\centering
\includegraphics[width=\linewidth]{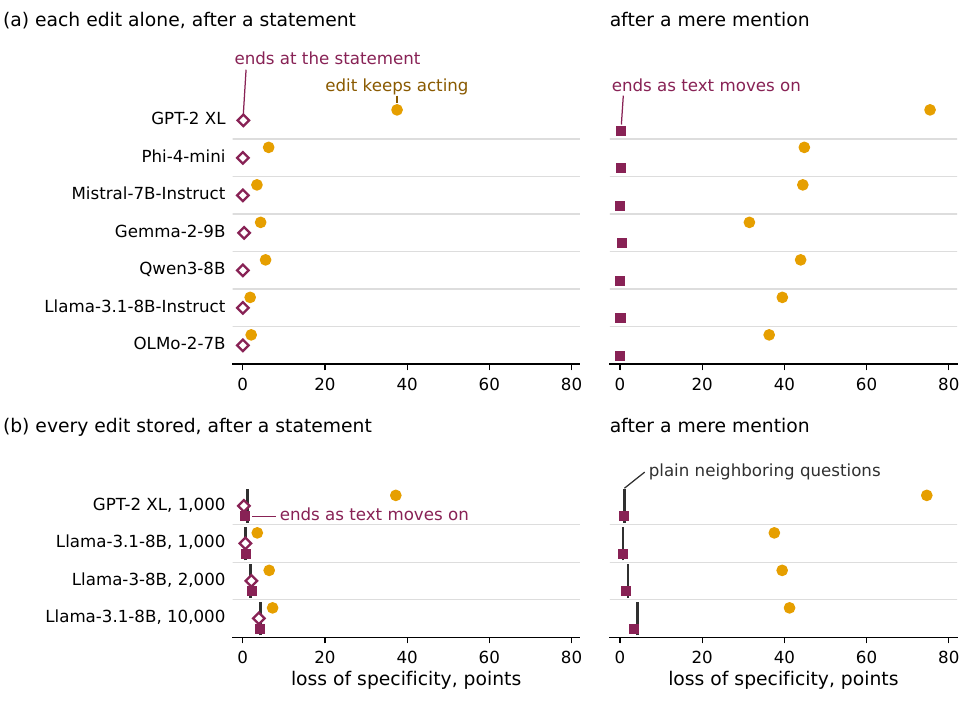}
\caption{\textbf{Under the statement rule after a statement, and under the passage rule after a mere mention, an edit stored alone loses at most $0.4$ points of specificity on every model.
With every edit of a set stored, the loss stays close to that on plain questions.}
Loss of specificity against the unedited model, in points, on questions about a neighboring subject that follow a text stating the edit's new fact (\emph{after a statement}) or a sentence that only names the edited subject (\emph{after a mere mention}).
(a) Each edit stored alone: $1{,}000$ edits on GPT-2 XL and $200$ on each of six instruction models.
(b) Every edit of a set stored, with one vector per subject.
\emph{Edit keeps acting}: no end. \emph{Ends at the statement}: the statement rule. \emph{Ends as text moves on}: the passage rule.
With each edit alone, the passage rule scores after a statement exactly as the statement rule does, so (a) draws the statement rule there.
After a mere mention, the statement rule, which scores within $0.01$ points of an edit with no end, is not drawn.
The ticks in (b) mark \emph{plain neighboring questions}, the same questions with nothing before them. With each edit alone, those lose at most $0.45$ points under every rule, and (a) draws no ticks.}
\label{fig:ends-models}
\end{figure}

An edit that fires at the subject acts on every later prediction of the text, although its request asks only that the text state the new fact.
The change that an edit makes to a model can be measured by the relative entropy of the edited distribution over texts from the unedited one.
The least change that makes the text state the fact for certain alters no prediction after the statement (Proposition~\ref{prop:least}). Its size is the negative logarithm of the probability that the unedited model states the fact by itself.
An edit that still acts afterwards changes predictions that the request leaves alone.
A stored edit is therefore given an end, by one of two rules.
Under the \emph{statement} rule a fire at position $p$ ends at the first later token at which the text after $p$ contains the new answer as whole words.
Under the \emph{passage} rule it also ends where the text leaves the subject: at the first later token at which the text so far holds a sentence, begun after $p$, that opens with none of the pronouns \emph{he}, \emph{she}, \emph{it}, \emph{they}, \emph{his}, \emph{her}, \emph{its} and \emph{their}.
When the sentence at $p$ is a question, the next one is taken as its answer and is exempt, unless it is a question too, which ends the fire.
Under both rules, the text after $p$ includes the remainder of the prompt, so a prompt that contains the new answer after $p$ ends the fire before the reply.
Where no fire is in force the predictions are the unedited model's.
The edit's effect on a text is an expected sum of relative entropies over the steps at which it is in force (Proposition~\ref{prop:scope}).
Both rules read only the words of the text so far, so a decoding loop applies them as it writes.
The statement rule is the default.
The passage rule is for text that goes on to other subjects.
A new mention of the subject whose key fires starts a new fire with its own end.

\begin{figure}[tbp]
\centering
\includegraphics[width=\linewidth]{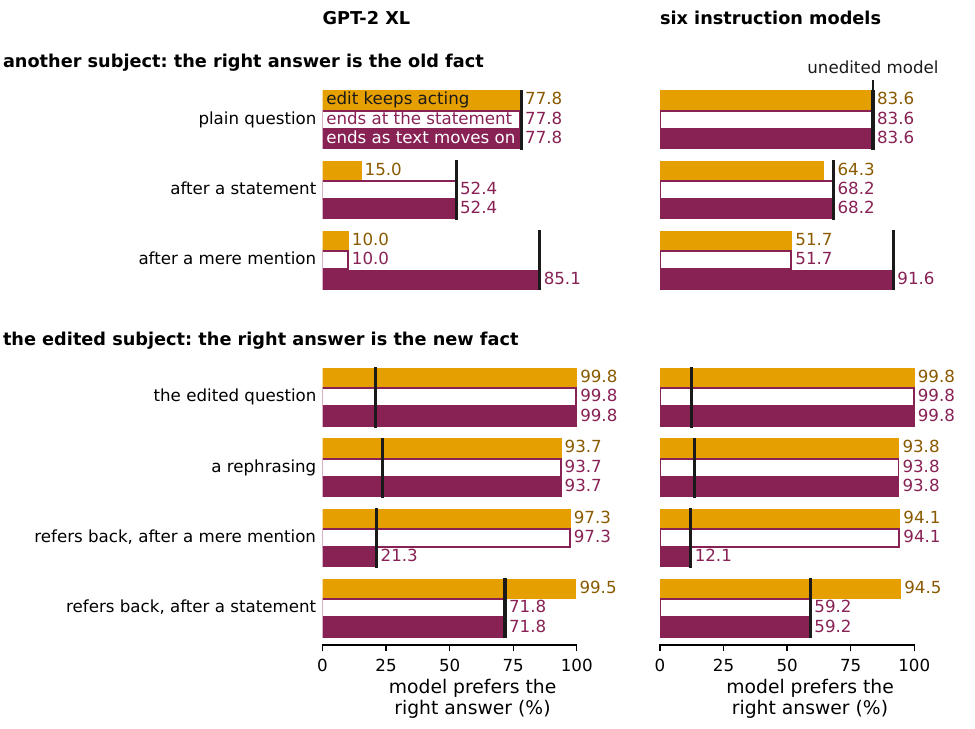}
\caption{\textbf{Neither rule for ending an edit changes the score on the edited question, its rephrasing or a plain neighboring question.}
Share of questions on which the model prefers the right answer (the old fact for another subject and the new fact for the edited subject), each edit stored alone: $1{,}000$ edits on GPT-2 XL, and the mean of six instruction models on $200$ edits each.
\emph{Another subject}: a question about a neighboring subject, with nothing before it (\emph{plain question}), after the edit's statement, and after a sentence that names the edited subject.
\emph{The edited question} and \emph{a rephrasing} ask for the new fact.
\emph{Refers back}: the edited question with ``the one just mentioned'' for the subject, after such a sentence or after the statement.
\emph{Edit keeps acting}: no end. \emph{Ends at the statement}: the statement rule.
\emph{Ends as text moves on}: the passage rule.
The black ticks are the unedited model.}
\label{fig:ends-every-score}
\end{figure}

\begin{figure}[tbp]
\centering
\includegraphics[width=\linewidth]{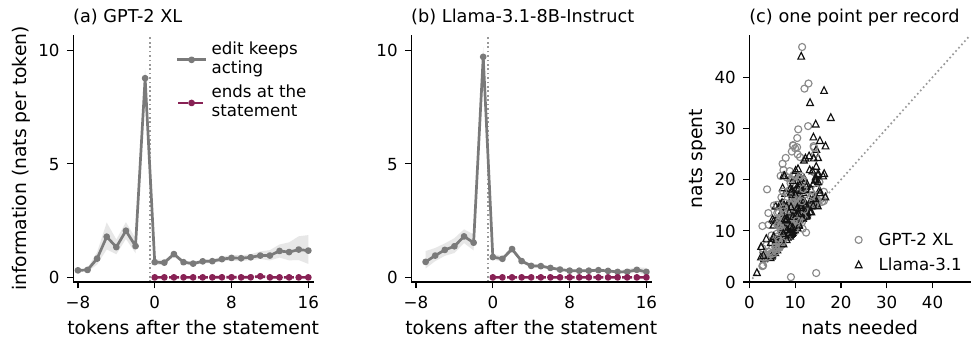}
\caption{\textbf{Without an end, an edit keeps changing the model's predictions after the text has stated its fact.}
Relative entropy of the edited model's next-token distribution from the unedited model's along CounterFact+ prompts, which open with the edit's statement; $200$ records on each model, each edit stored alone. It is measured in nats, units of information with natural logarithms.
(a), (b) Nats per token, averaged over prompts, against the position after the token that completes the statement, for an edit without an end (\emph{edit keeps acting}) and one under the statement rule (\emph{ends at the statement}); bands are $95\%$ intervals over records.
(c) One point per record: the nats spent by the end of the statement, against the fewest nats that make the new answer's tokens certain right after the edit's own prompt.
The dotted lines mark the end of the statement in (a) and (b), and equality in (c). A point below the line is a record whose edit does not make the new answer certain.
Up to the end of the statement the two curves are equal, so the figure draws only that of the edit that keeps acting there. On Llama-3.1-8B-Instruct no statement runs more than seven tokens past the first fire of the edit, so (b) starts at $-7$.}
\label{fig:spend}
\end{figure}

The records are the first $1{,}000$ of CounterFact on GPT-2 XL and records $100$--$299$ on the six instruction models, each edit stored alone (Figure~\ref{fig:ends-models}(a)).
Figure~\ref{fig:ends-every-score} gives every kind of question of Figure~\ref{fig:ends}.
On GPT-2 XL the loss after a statement is $37.5$ points [$35.4$, $39.6$] without an end and $0.14$ [$0.03$, $0.30$] with an end at the statement.
After a mention the passage rule leaves a loss of $0.33$ points [$0.14$, $0.60$].
Three sentences name a subject $X$: ``$X$ came up in conversation.'', ``I was reading about $X$ yesterday.'' and ``This note mentions $X$.''
Each question of Figure~\ref{fig:ends} that follows a mention is run after each of the three.
For the passage rule a sentence ends at a line break, or at a period, an exclamation mark or a question mark that white space follows, possibly after a closing quote or bracket.
The answer to a question ends at such a mark alone, because in a chat format the header of a turn holds a line break.
For edits stored alone, the passage rule's scores on prompts are read from the runs of two other rules: the statement rule, and a rule that ends every fire with its sentence.
The passage rule needs no run of its own there, because a prediction depends only on the fires in force at its position. At the end of every prompt but one, it leaves in force the same fires as one of these two rules, and the prompt takes that rule's score. The remaining prompt is left out of the score.
On the edited and rephrased questions of all $21{,}919$ records of CounterFact, the passage rule never ends an edit before the answer.
A text that uses the new answer's words without stating the fact ends the edit, while the edit keeps acting after a text that states the fact in other words.

To make the new answer certain to follow the edit's own prompt takes at least the negative log-probability of its tokens there, by Proposition~\ref{prop:least}: $9.1$ nats on average on GPT-2 XL and $9.9$ on Llama-3.1-8B-Instruct.
Summed along texts that open with the statement, the relative entropy of the edited predictions is $13.7$ and $14.4$ nats by the end of the statement, and without an end the text after it adds $7.4$ and $5.9$ more (Figure~\ref{fig:spend}).

A question that names the subject again can fire the edit again.
This happens on $80.6\%$ of the rephrasings that follow the statement on GPT-2 XL and on $94.4\%$ on the mean of the six. Of all rephrasings that follow the statement, the model prefers the new fact on $97.2\%$ and $97.5\%$ under the statement rule, against $99.0\%$ and $98.0\%$ without an end.
The unedited model, which has read the same statement, prefers the new fact on $85.4\%$ and $75.0\%$ of them.

Texts of $100$ tokens were generated from 10 prompts for each of $100$ records on GPT-2 XL, Qwen3-8B and Llama-3.1-8B-Instruct, each edit stored alone. Here and in Appendices~\ref{sec:eval-written} and~\ref{sec:eval-whole}, each token is sampled from the model's five most likely ones, as in CounterFact's own test of generated text.
That test also defines the two scores. Fluency is the weighted bigram and trigram entropy of the generated text and consistency its TF-IDF similarity to Wikipedia text about other subjects that have the new answer, both $\times 100$.
Against an edit without an end, the statement rule changes fluency by $4.2$ points on GPT-2 XL, $0.4$ on Qwen3-8B and $-2.1$ on Llama-3.1-8B-Instruct, and the passage rule by $5.3$, $-0.4$ and $-1.9$.
Consistency falls by $2.3$ to $4.3$ points, and stays $6.1$ to $9.5$ points above the unedited model's.
Under the passage rule it falls by $3.1$ to $5.9$ points. The $95\%$ intervals of all six falls lie above zero.

An end gives up some wanted answers.
In generated texts the statement rule gives up $26\%$ to $33\%$ of the edit's gain in consistency, and the passage rule $37\%$ to $45\%$.
After a mere mention, the passage rule also gives up references back to the subject in a sentence that opens with none of its pronouns, as in the right panel of Figure~\ref{fig:ends}.

An end at a fixed distance is the baseline that does not use sentence boundaries or the new answer.
The shortest window that loses at most half a point on edited and rephrased questions ends an edit six words after the subject.
After a mention, this window still loses $24.6$ points of specificity on GPT-2 XL [$23.4$, $25.7$] and $13.6$ on the mean of the six [$12.1$, $15.2$].
With this window, the model prefers the new fact on $25.0\%$ and $16.2\%$ of the questions that refer back after a mention, against $97.3\%$ and $94.1\%$ under the statement rule. The passage rule keeps fewer of them, $21.3\%$ and $12.1\%$, and loses only $0.33$ and $0.16$ points of specificity there.

\subsection{Several facts about one subject}\label{sec:eval-several}

Two prompts whose tokens agree up to the end of a subject give that position the same key, whichever fact about the subject each goes on to ask for.
A rephrasing opens differently, and the stored key nearest to it says little about which of the subject's edits it asks for.
On MEMOIR's ZsRE questions with Llama-3-8B-Instruct, the nearest stored key belongs to the record's own edit on $143$ of the $399$ rephrasings whose subject has edits with different answers, where choosing one of the subject's edits at random gives $140$ on average.
The editor therefore fits one vector per subject and stores it with the keys of all its facts.
For a subject with several facts, ROME's objective is averaged over the prompts of all of them and run for twice the iterations of a single fit.
Such an edit ends as soon as the text states the new answer of one of its facts.
MEMIT-Merge fits one shared value to a subject's facts \cite{dong2025memitmerge} for the weight update of MEMIT \cite{meng2023memitedit}.

One vector per subject was compared with separate vectors on development subjects, the first $60$ CounterFact subjects and the first $40$ ZsRE subjects that have several edits with different answers and appear in no scored set.
CounterFact was run on GPT-2 XL and Llama-3.1-8B-Instruct, and ZsRE on Llama-3-8B-Instruct and Mistral-7B.
On CounterFact, one vector per subject makes the new answer more likely than the old one on every edited prompt and adds $27$ to $29$ points of generalization.
On these ZsRE subjects the edits mostly ask one question in different words and give it different new answers, so they conflict. One vector per subject then trades $8$ to $11$ points of reliability for $13$ to $16$ of generalization.

\subsection{The editor with every edit stored}\label{sec:eval-whole}

The codebooks with one vector per subject and every edit of a set stored are read with each rule for the end of an edit (Figure~\ref{fig:ends-models}(b)).
On the four CounterFact codebooks the loss of specificity on plain neighboring questions is $0.7$ to $4.3$ points.
Without an end the loss is $3.5$ to $37.2$ after a statement and $37.6$ to $74.7$ after a mention.
Under the statement rule, the default, it is $0.3$ to $3.9$ after a statement, and after a mention it is as large as without an end.
Under the passage rule it is $0.6$ to $4.3$ after a statement and $0.6$ to $3.5$ after a mention.
After a statement, the passage rule loses $96$ more of the $40{,}000$ questions than the statement rule. The difference comes from a second stored key that the statement itself fires, on $1.0$ to $3.9\%$ of the records: the statement rule keeps its vector for the next question, and the passage rule ends it. On $136$ questions, the kept vector brings back the old fact. On $131$ of these, the unedited model, which has read the statement too, prefers the new one. On $40$ other questions, the kept vector does the opposite.
On the edited, rephrased and neighboring questions of $1{,}000$ records in each of the four CounterFact sets, $13{,}000$ per set, the statement rule changes no preferred answer.
In the set of $2{,}000$ edits on Llama-3-8B-Instruct, a key fires on $7{,}089$ of the $26{,}000$ such prompts of all its records. With either of a prompt's two answers, the rule does not end an edit before the last scored token, so no score of that set changes.
On the ZsRE questions, scored under the two published protocols, ending an edit lowers the scores on edited and rephrased questions by at most $0.3$ points and leaves each protocol's third score unchanged.

The seven CounterFact sets behind the counts of Section~\ref{sec:eval-certificate} are the four sets on dense models, with $1{,}000$ edits on GPT-2 XL, $1{,}000$ and $10{,}000$ on Llama-3.1-8B-Instruct and $2{,}000$ on Llama-3-8B-Instruct, and the three sets of $1{,}000$ edits on the mixtures of experts of Appendix~\ref{sec:eval-moe}.
A scored record asks $2$ rephrased and $10$ neighboring questions. Every record of a set is scored, except in the set of $10{,}000$ edits, which has $1{,}000$ scored records. This gives $16{,}000$ rephrased and $80{,}000$ neighboring questions. Of the neighboring ones, the check certifies $9{,}580$ of $10{,}000$ on GPT-2 XL, $9{,}703$ and $8{,}441$ of $10{,}000$ on Llama-3.1-8B-Instruct with $1{,}000$ and $10{,}000$ edits, $18{,}813$ of $20{,}000$ on Llama-3-8B-Instruct, and $9{,}638$ to $9{,}847$ of $10{,}000$ on the three mixtures.
These are not the seven sets of Figure~\ref{fig:rules}, which are the four sets on dense models and three sets of ZsRE edits.

General capability is read on Llama-3.1-8B-Instruct with $1{,}000$ edits stored, one vector per subject and no end.
The benchmarks are ARC-Challenge~\cite{clark2018think}, CommonsenseQA~\cite{talmor2019commonsenseqa}, LAMBADA~\cite{paperno2016lambada}, a fixed sample of $2{,}000$ MMLU~\cite{hendrycks2021measuring} questions, SciQ~\cite{welbl2017crowdsourcing} and WSC273~\cite{levesque2012winograd}, with the requests and metrics of version $0.4.13$ of the lm-evaluation-harness library~\cite{gao2021framework}.
One unedited pass certifies all but $41$ of their $10{,}819$ questions, and at least $99.0\%$ of the questions of each benchmark.
A question has one score for each of its answer options; in LAMBADA it has one, for the right word. With the edits stored, all $28{,}364$ scores of the certified questions stay the same, so every certified question keeps its answer. All $127$ scores of the $41$ listed questions move, and $2$ of their answers change between right and wrong.
On $4.5$ million positions of WikiText-103's training text, beyond the part to which the metric was fitted, a key fires at $1{,}162$ positions: $452$ on the name of an edited subject and $710$ ($1.6 \times 10^{-4}$ of the positions) away from one. Nothing in the codebook was fitted to this text.
From position $8$ on, a key fires at $4$ of $20{,}000$ positions of held-out text with the set of $1{,}000$ edits on this model stored, and at $35$ with the set of $10{,}000$ (Appendix~\ref{sec:eval-rules}).
The ordinary text of Section~\ref{sec:eval-certificate} is the test text of WikiText-103, cut into $1{,}134$ excerpts of up to $256$ tokens (the validation text of WikiText-103 is the reference text of Appendix~\ref{sec:eval-protocol}). No key fires in $1{,}100$ of them, and the predictions at all of their positions stay the same. In the other $34$, a key fires at $39$ positions, $15$ of them on the name of an edited subject.
In each of the $34$, some prediction changes, and in $32$ of them the most likely next token changes at one position or more.
These counts are for edits without an end. Both rules of Section~\ref{sec:scope} can only shorten the stretch of text on which an edit acts.
On an NVIDIA L40S, the time of one forward pass over $16$ texts of $128$ tokens rises by $10.53$ ms over $172.1$ for $1{,}000$ edits and by $33.98$ ms over $175.3$ for $10{,}000$.
Writing $1{,}000$ texts of up to $100$ tokens on Llama-3-8B-Instruct takes $12\%$ longer with $2{,}000$ edits stored and no end than without edits. It takes $23\%$ longer under the statement rule and $32\%$ longer under the passage rule. We write the $10$ texts about one subject in one batch, and when an edit ends in one of them, we read all $10$ again from their first token, without cached states.

\subsection{Protecting listed questions}\label{sec:eval-protect}

The reference keys set the radii, so a prompt whose predictions must not change can join the reference text (Section~\ref{sec:nearest}).
This was done for the default version on Llama-3-8B-Instruct with $2{,}000$ edits stored, where a key fires on $1{,}187$ of the $20{,}000$ neighboring questions.
The keys of a prompt at each of its tokens join the reference keys, and the radius of each stored key becomes half its distance to the nearest reference key again. The stored keys and the vectors stay as they are.
One kind of token is left out: a token at which the prompt so far equals an edit's own prompt up to and including the subject. Its key is the edit's own stored key.

Of the $1{,}187$ listed prompts, $545$ contain the name of an edited subject as whole words, and $642$ do not contain one as whole words.
With the $642$ added, the radii of $904$ of the $6{,}000$ stored keys shrink, for $301$ of the $1{,}993$ subjects.
A key then fires on $552$ neighboring questions: the $545$, and $7$ of the $642$ that open with the tokens of an edit's own prompt up to the end of its subject. In these $7$, the name ends inside a longer word or number, as \emph{Chrysler 200} does in \emph{Chrysler 200C}.
The preferred answer had changed on $421$ listed prompts, $183$ of them among the $642$. With the $642$ protected it changes on $238$.
Efficacy stays at $99.95$. Generalization falls from $96.375$ to $95.2$, mostly because no key fires any more on some rephrased questions. Specificity rises from $87.26$ to $88.125$. Specificity is read on all $20{,}000$ neighboring questions, the protected ones among them.
With all $1{,}187$ listed prompts added, $481$ stay listed, generalization is $93.875$ and specificity $88.265$.

A prompt on which the same edits fire at the same tokens as before keeps its stored scores, and a prompt on which no key fires any more takes the unedited model's.
The other $114$ prompts were scored again with the new radii, on the full model in bfloat16. On a control sample of $64$ prompts with a firing key, scored in the same way with the old radii, the preferred answer is that of the stored run on all $64$.

\subsection{Mixtures of experts}\label{sec:eval-moe}

\begin{figure}[tbp]
\centering
\includegraphics[width=\linewidth]{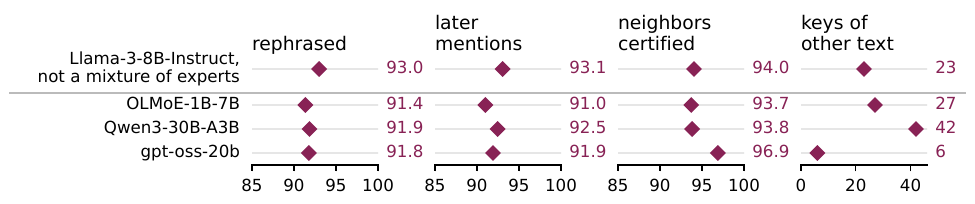}
\caption{\textbf{The stored keys recognize a subject on mixtures of experts about as often as on a dense model.}
The first $2{,}000$ CounterFact edits, stored at once. The first three panels are in percent.
\emph{Rephrased}: the rephrasings on which an edit of the question's own subject acts first. \emph{Later mentions}: the same when the text has already stated the fact, counted from the first fire after that statement.
\emph{Neighbors certified}: the neighboring questions certified unchanged.
\emph{Keys of other text}: the number of firing keys among $20{,}000$ held-out keys.}
\label{fig:mixture-keys}
\end{figure}

The first $2{,}000$ CounterFact edits are stored in the instruction models OLMoE-1B-7B~\cite{muennighoff2025olmoe}, Qwen3-30B-A3B~\cite{yang2025qwen3} and gpt-oss-20b~\cite{agarwal2025gptoss} (Figure~\ref{fig:mixture-keys}).
A key is read by $8$ of $64$ experts in OLMoE-1B-7B, by $8$ of $128$ in Qwen3-30B-A3B and by $4$ of $32$ in gpt-oss-20b. To certify a prompt, a model runs only up to the edited block: $2$ of $16$, $2$ of $48$ and $3$ of $24$ blocks there, and $2$ of $32$ on Llama-3-8B-Instruct.
We use release 0125 of OLMoE-1B-7B, the first release of Qwen3-30B-A3B, and a copy of gpt-oss-20b with all weights in bfloat16.
The edited layer is $1$ in OLMoE-1B-7B and Qwen3-30B-A3B and $2$ in gpt-oss-20b. On the later release Qwen3-30B-A3B-Instruct-2507, layer $1$ did best of layers $1$, $3$ and $8$ on the first $10$ records of the full CounterFact file. On the other two we take the layer nearest to $0.08$ of the depth. For five of the six instruction models of Section~\ref{sec:eval-ends}, the layer chosen as in Appendix~\ref{sec:eval-protocol} is also the one nearest to that depth.
The metric, the radii and the three keys are made as on the dense models, with no numerical setting changed.
A dense model samples the contexts of its mean keys itself. The three mixtures share $21$ contexts, the empty one and $20$ sampled from Qwen3-30B-A3B-Instruct-2507.
The run behind Figure~\ref{fig:mixture-keys} scores no answer, so it loads only the blocks up to the edited one.
On Llama-3-8B-Instruct it matches a run of the whole model: the first edit to act is the same on all but $6$ of the $4{,}000$ rephrasings, and the certificate on all but $4$ of the $20{,}000$ neighboring questions.
The two runs compute their reference keys separately, in bfloat16, and their radii differ slightly.
On all four models, the subject of a rephrased question is recognized about as often after a statement of the fact as in the question alone. At most $42$ of $20{,}000$ held-out keys fire.

The router sends the keys of a subject to similar experts in different texts.
The experts of a key are computed here from the router's weights, in double precision.
A key that fires is compared with the nearest stored key, and with the matching one of the three keys of a random edit of another subject (Figure~\ref{fig:mixtures}(b), averaged over questions).
Averaged over records instead, the share of experts in common is $27.5$ to $74.6$ points larger with the nearest stored key than with one of another subject.
The router can therefore serve as an approximate index of the stored keys.
Suppose that each stored key is filed, before the linear map, under the expert that scores it highest. The experts of a new key then hold $19.3\%$ of all stored keys in OLMoE-1B-7B and $25.7\%$ in Qwen3-30B-A3B, and the nearest stored key is among them for every rephrasing on which an edit of its own subject acts first. In gpt-oss-20b they hold $65.5\%$, and the nearest stored key is among them for $99.7\%$ of these rephrasings. The certificates here compare each key with every stored key, without this index.

Answers are scored with the first $1{,}000$ of these edits stored at once, each subject with one vector, fitted as on the dense models (Figure~\ref{fig:mixtures}(a)).
The intervals of our generalization are [$95.7$, $97.6$] on OLMoE-1B-7B and [$94.5$, $96.5$] on Qwen3-30B-A3B. On gpt-oss-20b the interval is [$91.6$, $94.3$].
These scores count which of two answers the model prefers. Every token of the new answer is the model's first choice, given the preceding tokens, on $99.6$ to $100\%$ of the edited questions. On the rephrased questions, that share is $78.1\%$ in OLMoE-1B-7B, $61.5\%$ in Qwen3-30B-A3B and $73.3\%$ in gpt-oss-20b.
The unedited models rank the old answer first on $19.1$, $13.9$ and $13.8\%$ of these questions.
The $1{,}000$ edits are the first records of multi-CounterFact, the file released with MEMIT \cite{meng2023memitedit}, which leaves out two of the $10$ records used to choose the layer of Qwen3-30B-A3B. The other $8$ are among the $1{,}000$. Without these $8$, its scores change by at most $0.1$ points.
On Qwen3-30B-A3B and gpt-oss-20b, our scores before editing lie within $0.9$ points of those in the papers of MoEEdit and MoTE. MoTE's paper names a later release of Qwen3-30B-A3B, and leaves open which records it edits and whether its scores come after all edits.
The vector of the question's own edit, added at the subject's last token whatever fires, makes the model prefer the new fact on $98.0$ to $99.0\%$ of the rephrased questions.
On $121$ of the $141$ rephrased questions that gpt-oss-20b gets wrong, no stored key fires, and the certificate shows this in advance.
With only the question's own edit stored, generalization is at most $0.2$ points higher and specificity $0.5$ to $0.6$ points higher. Most of the latter comes from the $151$ of $10{,}000$ neighboring questions that name another edited subject.
With the regions of every two edits cut apart (as in Figure~\ref{fig:rules}), generalization is $1.1$ to $3.6$ points lower.
The added vector also changes the choices of the later routers. At the last token of an edited question, they keep $83.0$, $72.3$ and $72.0\%$ of the experts that they pick without the edits, on average over the $1{,}000$ edited questions and all later blocks of OLMoE-1B-7B, Qwen3-30B-A3B and gpt-oss-20b.
Part of an edit's effect passes through these choices. To measure this part, the stored edits are also scored with the later routers held: the experts and weights of each are taken from the unedited run on the same tokens. On OLMoE-1B-7B, Qwen3-30B-A3B and gpt-oss-20b, efficacy is then $99.7$, $92.3$ and $99.9\%$, and generalization $95.5$, $84.8$ and $92.5\%$.
Texts on which no key fires are scored in passes of their own, so that no group of an expert's tokens changes in size. Storing the edits changes none of their scores.

\section{Steering: protocol and further results}\label{app:steering}

\subsection{The strength at which an input changes class}\label{sec:per-input}

In mean-difference steering the prototypes are class means.
An input is pushed from class $s$ toward a target class $t$ by adding to its representation a positive multiple of $\theta_t - \theta_s$.
The \emph{flip strength} of an input is the smallest tested strength at which the push turns the model's own label into $t$.
Its \emph{predicted flip strength} is the strength at which the nearest mean becomes $\theta_t$.
With two prototypes, and $x$ nearer to $\theta_s$, it is the distance from $x$ to their bisector, measured along the difference.
With more, Corollary~\ref{cor:entry} gives the whole interval of strengths at which $\theta_t$ is nearest.

If the model decided by the nearest mean, its flip strength would be the first tested strength at which $\theta_t$ is the nearest mean.
In the $13$ settings below, that strength exceeds the predicted one by less than $1.5\%$ for every steered input (one of class $s$ that the model labels $s$) whose prediction is larger than the smallest tested strength.
Groups would then follow the predictions as well: with two prototypes, the fraction of a population assigned to $\theta_t$ after a push of a given strength is the share of its predicted flip strengths below that strength (Corollary~\ref{cor:curve}).
The experiments test both.

\subsection{Protocol}\label{sec:eval-steering-geometry}

The four instruction models are Qwen2.5-7B-Instruct and Qwen2.5-1.5B-Instruct~\cite{yang2024qwen25}, OLMo-2-1124-7B-Instruct~\cite{team2025olmo} and SmolLM2-1.7B-Instruct~\cite{allal2025smollm2}, on AG News and DBpedia-14~\cite{zhang2015characterlevel}.
Each prompt is one user turn in the model's chat template: ``Classify the following news article into exactly one of these categories: World, Sports, Business, Technology. Answer with the category name only.'', followed by the text, cut to its first $160$ tokens.
On DBpedia-14 the prompt names an encyclopedia entry and lists the $14$ classes.
The label is read from the first tokens of the label names at the final position.
Class prototypes are the means of the hidden state at the final position after a layer at $0.75$ or $0.90$ of depth on $128$ inputs per class.
Steering adds $\varepsilon \hat u$, with $\hat u$ the unit class-mean difference, to that representation.
Each setting uses $12$ ordered class pairs: every pair of AG News, and $12$ drawn with a fixed seed on DBpedia-14.
The evaluation inputs are $50$ further inputs of each class, disjoint from the $128$.
The steered inputs of a class pair are the evaluation inputs of the source class that the model labels correctly.
The protected inputs are the evaluation inputs whose unsteered label is not the source class, or $150$ of them drawn with a fixed seed when there are more than $150$.
Two predictions below multiply a predicted flip strength by a factor fitted on other inputs, one for a group and one for a single input. The \emph{fitting inputs} of such a factor are at most the first $64$ correctly labeled inputs among the $128$ of the source class.
The $95\%$ intervals for the gradient's lead over the class means in rank correlation with the flip strength, and for the strengths set for each input (Appendix~\ref{sec:eval-steering-settings}), come from resampling texts, each with all of its pushes. The runs use 16-bit arithmetic. The gradients at 1.5--1.7B, the flip strengths predicted from them and all of Figure~\ref{fig:steering}(a) come from runs in 32-bit arithmetic.
Flip strengths, limits and steering curves are read on one grid of $32$ strengths from $0.003$ to $3$ times the median norm of the representations, evenly spaced in the logarithm.
The flip strength is read at $16$ further strengths between the first one of the grid at which the label is the target's and the preceding one.
A layer was admitted only if moving the representation of a correctly labeled input onto the prototype of another class sets the model's label to that class at least half of the time.
All eight settings at 7B were admitted, all four of Qwen2.5-1.5B, and SmolLM2-1.7B on AG News at $0.90$ of depth.
In the other three SmolLM2 settings the rate is $0.28$--$0.32$, so there the final-token representation does not by itself set the label.

\subsection{Every setting}\label{sec:eval-steering-settings}

\begin{figure}[tbp]
\centering
\includegraphics[width=\textwidth]{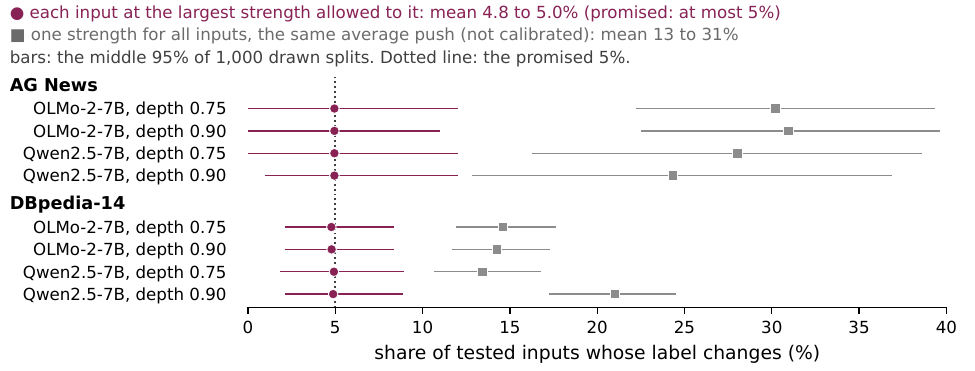}
\caption{\textbf{On average over splits, labels change on $4.8$ to $5.0\%$ of tested inputs at the allowed strengths, against $13$ to $31\%$ at one strength with the same average push.}
Share of tested inputs whose label changes for at least one of the class pairs measured for them, one row for each of the eight settings of model, task and depth at 7B. AG News has $100$ tested inputs a setting and DBpedia-14 has $324$ to $334$.
Circles: each input is pushed at the largest strength of the grid allowed to it (Proposition~\ref{prop:conformal}, $\eta = 0.05$), with class means and confidence together as the scale. The proposition allows at most $5\%$ on average over splits, with any scale (dotted line).
Squares: every input gets one strength, set to the same average push and so not calibrated.
A mark is the mean over the splits of a setting's protected inputs into a calibration half and a tested half. The bar through it spans the middle $95\%$ of the shares in $1{,}000$ drawn splits. The bars of the circles end at $8.4$ to $12.0\%$. In every drawn split, fewer labels change at the allowed strengths than at the squares' one strength.}
\label{fig:allowed}
\end{figure}
\begin{figure}[tbp]
\centering
\includegraphics[width=\textwidth]{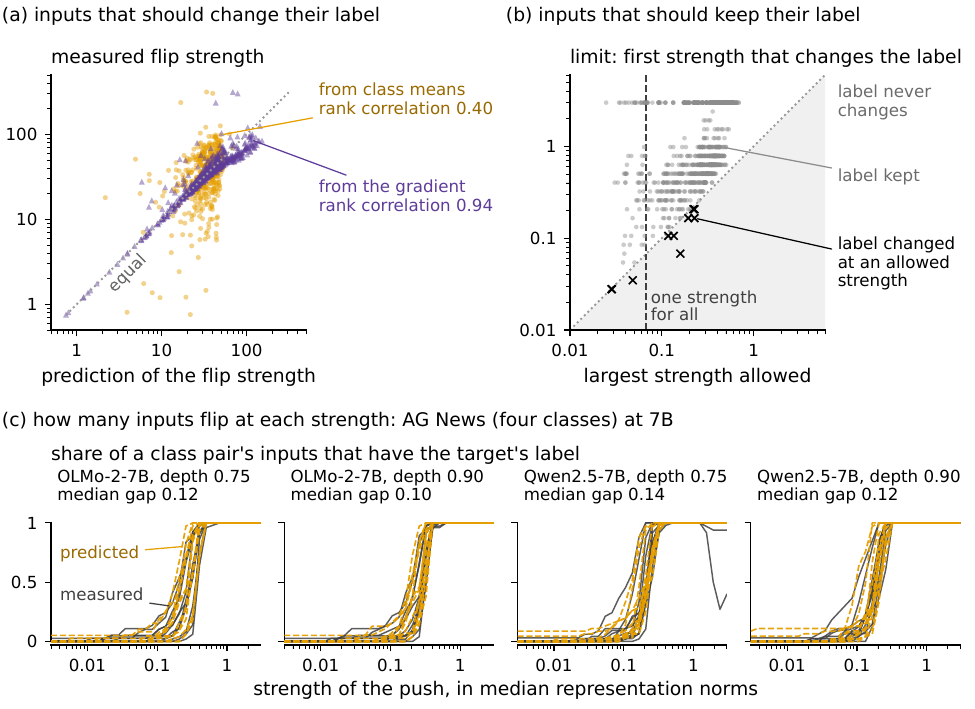}
\caption{\textbf{The strength at which steering flips an input is predicted well by the gradient of the model's own margin and poorly by the class means.}
(a) Inputs that should change their label, for Qwen2.5-1.5B on AG News at $0.90$ of depth. The flip strength of each input against its prediction from the class means, the strength at which the target's mean becomes the nearest, and against its prediction from the gradient, the strength at which a first-order expansion of the model's margin reaches zero. All are in the units of the representation.
The plot holds $484$ of $495$ steered input-target pairs, those whose flip strength lies above the grid's smallest strength and whose prediction from the class means is positive.
The dotted line is equality.
(b) Inputs that should keep their label. Strengths allowed by Proposition~\ref{prop:conformal} for OLMo-2-7B on AG News at $0.90$ of depth, with class means and confidence together as the scale, on one draw.
For each of the $100$ tested inputs and each of its class pairs, the limit, at which the label first changes, is plotted against the largest strength allowed, both as multiples of the setting's median representation norm.
At a point below the dotted line of equality the label changes at a strength that was allowed (cross).
On this draw this happens to $8$ of the $100$ inputs, against $5$ on average over draws.
A label that changes at no strength of the grid is plotted at the grid's end, in the row marked \emph{label never changes}.
The dashed line is the calibrated strength when every input gets the same one.
(c) At 7B on AG News, two curves for each of a setting's $12$ class pairs, against the strength of the push as a multiple of the setting's median representation norm.
Solid: the fraction of steered inputs labeled with the target class.
Dashed: the share of the pair's steered inputs whose predicted flip strength (Corollary~\ref{cor:entry}), scaled by the pair's median ratio of flip strength to prediction on the fitting inputs, is at most the strength of the push.
Each plot gives the median over its class pairs of the largest gap between the two curves. In the third plot, the solid curve of one class pair, Sports toward Business, falls far at the largest strengths: at the largest, $29$ of its $48$ inputs have the label World. At 7B the fitting inputs, which give each class pair its factor, were pushed on AG News only, so DBpedia-14 has no curve there.}
\label{fig:steering}
\end{figure}

\paragraph{Groups.}
A steering curve is built from the predicted flip strengths of a class pair, scaled by one factor per class pair, the median ratio of flip strength to prediction on the fitting inputs.
At 7B on the four-class task it tracks the observed share of inputs with the target label (Figure~\ref{fig:steering}(c)).
The median over class pairs of the largest gap between the two is $0.10$ to $0.14$ there and $0.15$ to $0.19$ at 1.5B. In the SmolLM2-1.7B setting it is $1.00$, because in most class pairs no input keeps the target label at the largest strength, where the curve has reached one.
Against the share of inputs whose flip strength is at most the strength of the push, the median gap is $0.29$ in that setting and $0.10$ to $0.19$ in the others.
At 1.5B two class pairs of DBpedia-14 have no curve, because a curve needs at least $10$ fitting inputs with a flip strength and a positive prediction.

\begin{figure}[tbp]
\centering
\includegraphics[width=\linewidth]{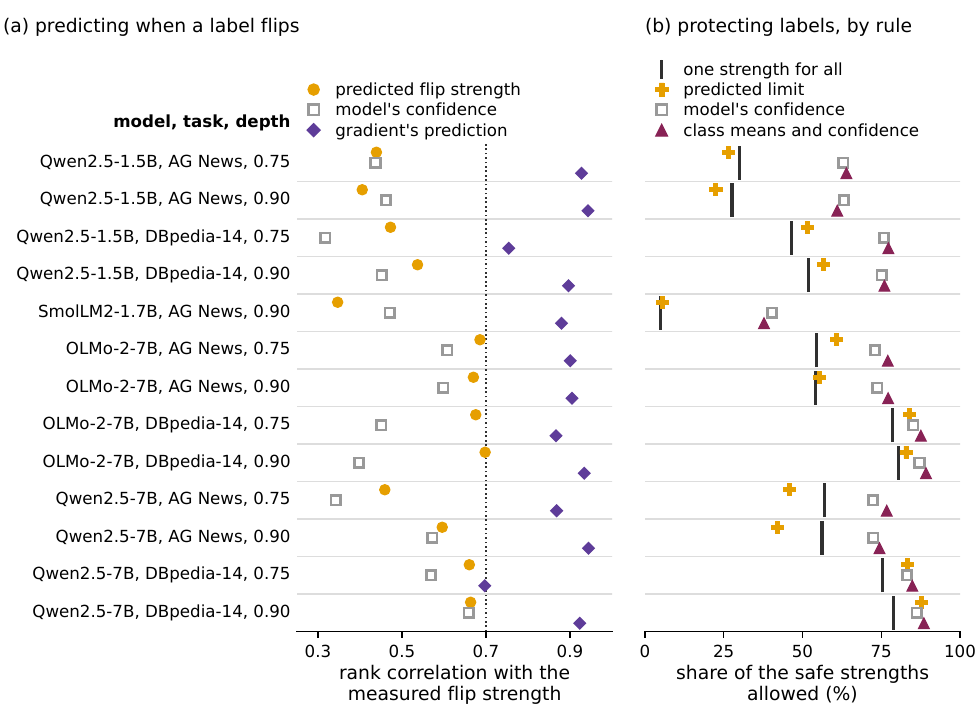}
\caption{\textbf{In all $13$ settings, the gradient ranks the flips more accurately than the class means, in $12$ by more than sampling error.} At 7B, class means and confidence together allow the most strengths.
The $13$ settings, by model, task and depth, in which moving the representation onto the prototype of another class sets the label to that class at least half of the time.
(a) Spearman correlation of three quantities with the measured flip strength, the strength at which steering flips the input.
\emph{Predicted flip strength}: from the class means, the strength at which the target's mean becomes the nearest.
\emph{Model's confidence}: the gap between the logits of its two top labels, without a push.
\emph{Gradient's prediction}: the strength at which a first-order expansion of the model's own margin reaches zero.
The dotted line is $0.7$, the minimum for a per-input prediction, fixed before the runs.
(b) Share of the safe strengths that Proposition~\ref{prop:conformal} allows at level $0.05$. An input's safe strengths are those of the grid below its limit, the first at which its label changes.
The scale in that proposition, a guess at the limit, is \emph{one strength for all} (a constant), the \emph{predicted limit} from the class means, the \emph{model's confidence}, or \emph{class means and confidence}, a weighted geometric mean of the last two.
In the other three settings, all of SmolLM2-1.7B, it does so for $28$ to $32\%$ of the inputs.}
\label{fig:steering-settings}
\end{figure}

\paragraph{Single inputs.}
Class means alone do not predict well when a given input flips.
The strengths predicted from the class means have a Spearman correlation of $0.35$ to $0.698$ with the flip strengths (Figure~\ref{fig:steering-settings}(a)).
A separate strength for each input, set from its predicted flip strength, was tested in nine settings, the $13$ without the four on DBpedia-14 at 7B, where no fitting input was pushed.
None of the nine settings shows the strength set for each input improving on one constant strength per class pair, with an interval excluding zero, in both the size of the push and the relative entropy outside the label tokens.
This is the relative entropy of the unsteered next-token distribution from the steered one, each renormalized without the first tokens of the label names.

The model's own margin for a class pair is the label log-probability of the source class minus that of the target.
The push is not the direction along which this margin changes fastest.
In all $13$ settings its gradient at the steered layer is far from parallel to the class-mean difference, at a median absolute cosine of $0.10$ to $0.29$. A direction drawn uniformly at random would have $0.011$ to $0.017$ at the models' widths of $1{,}536$ to $4{,}096$: its squared cosine in $d$ dimensions follows a Beta$(1/2, (d-1)/2)$ law.
The gradient points much the same way across the inputs of a class pair. The median cosine between an input's gradient and the pair's mean gradient is $0.89$--$0.996$ across the $48$ class pairs of Qwen2.5-1.5B.
Where the target is the model's second-ranked label, this is the margin between its two top labels.
There, the median absolute cosine is $0.08$ to $0.32$.
On AG News, where each input is pushed toward all three other classes, the margin whose boundary is nearest, to first order, gives a median absolute cosine of $0.08$ to $0.30$.
The strength predicted from the gradient of the margin, at which a first-order expansion of the margin reaches zero, is a better guide.
Its rank correlation with the flip strength is $0.697$ to $0.94$, above that of the prediction from the class means in all $13$ settings and by more than sampling error in $12$ (Figure~\ref{fig:steering-settings}(a); one setting is drawn in Figure~\ref{fig:steering}(a)). The exception is Qwen2.5-7B on DBpedia-14 at $0.75$ of depth.
That margin alone, read before any steering, ranks them at $0.67$--$0.89$. The gradient's prediction is above it in all settings but one, Qwen2.5-1.5B on DBpedia-14 at $0.75$ of depth.
The model's confidence drawn in Figure~\ref{fig:steering-settings}(a) is another quantity, the gap between the logits of its two top labels. It ranks the flips at $0.32$--$0.66$.

\paragraph{Protected inputs.}
Class means help to tell which protected inputs a shared vector disturbs.
At 7B, the predicted limits have a rank correlation of $0.58$ to $0.84$ with the inputs' limits.
The rank correlation for the model's confidence, the gap between the logits of its two top labels before any push, is $0.20$ to $0.45$. The difference is $0.21$ to $0.57$ in every setting.
Either quantity can be the scale in Proposition~\ref{prop:conformal}.
Half of the protected inputs calibrate $\kappa$ at $\eta = 0.05$, and the other half are tested.
In every setting and at every scale, the label changes at an allowed strength for $0.04$--$0.05$ of the tested inputs, on average over $1{,}000$ draws.

At 7B and this level, the two quantities together allow the most strengths.
Scales are compared by the allowed share of the safe strengths.
The safe strengths are the grid's strengths below the tested inputs' limits, counted over the class pairs measured for them. Every strength of the grid, small or large, counts the same.
The weighted geometric mean of the confidence and the predicted limit has the highest share in all eight settings.
It allows $74$ to $89\%$ of the safe strengths, against $72$ to $87\%$ for the confidence alone, $42$ to $88\%$ for the predicted limit alone and $54$ to $81\%$ for one strength for all (Figure~\ref{fig:steering-settings}(b)). The predicted limit alone allows a smaller share than one strength for all does in the two settings of Qwen2.5-7B on AG News, and a larger share in the other six.
At 1.5--1.7B, the weighted geometric mean and the confidence alone are close, at $38$ to $77\%$ and $40$ to $76\%$. The predicted limit alone and one strength for all allow far less, $5$ to $57\%$ and $5$ to $52\%$. Of these two, the predicted limit allows the smaller share in the two settings of Qwen2.5-1.5B on AG News.

\paragraph{Predicting each flip.}
Each correlation with the flip strength is read over the inputs whose flip lies above the grid's smallest strength and within the grid.
A logistic probe for the two classes gives a further prediction: the strength along $\hat u$ at which it first predicts the target class.
The probe is a logistic regression of class $t$ against class $s$, fitted on the standardized representations of the $128$ inputs of each class by minimizing the summed log loss plus half the squared norm of its weight vector.
A prediction, from the class means, the probe or the gradient, is read where it is positive.
The rank correlation of the probe's prediction with the flip strength is $0.30$--$0.55$ at 1.5--1.7B and $0.13$--$0.71$ at 7B.
When the class means are whitened by a Ledoit--Wolf estimate of the pooled within-class covariance, that of their prediction is $0.19$--$0.54$ and $0.04$--$0.71$.
Both exceed the correlation of the plain class means only in two settings, Qwen2.5-1.5B and OLMo-2-7B on DBpedia-14 at $0.90$ of depth.
The strength set for each input is its predicted flip strength times the smallest factor that reaches the model's flip on $90\%$ of the fitting inputs with a positive prediction.
The constant strength per class pair is set to reach the flip on $90\%$ of all the pair's fitting inputs.
In the one setting where both the size of the push and the relative entropy outside the label tokens fall, Qwen2.5-1.5B on DBpedia-14 at $0.75$ of depth, both intervals contain zero.
In the other eight settings the strength set for each input raises that relative entropy, with intervals excluding zero.

\paragraph{Allowed strengths.}
An input enters a setting's pool once, with every class pair that has it among its protected inputs, so all its pairs lie on one side of a split. Its score is the least over these pairs. For an input on AG News, the run measured a median of $9$ of the $9$ class pairs whose source class is not its unsteered label. On DBpedia-14, where each class pair draws $150$ protected inputs, the median is $3$ of $10$ to $12$ such pairs.
A confidence of exactly zero allows no strength.
The shared strength of Section~\ref{sec:eval-steering} is the constant strength per class pair.
It need not lie on the grid. An input is allowed it when the input's largest allowed strength for that pair is at least as large, and its label counts as changed when it changes at some strength of the grid up to the shared one.
On AG News at 7B, each share at that strength is a mean over a setting's $12$ class pairs, and over $1{,}000$ drawn splits where it counts protected inputs.
Each range is over the four settings.
In Figure~\ref{fig:allowed}, an input counts as changed when the limit of one of its measured class pairs is at most the strength it is given for that pair. A circle is the mean over every split of a setting's inputs into halves, in closed form. A square is the mean over $1{,}000$ drawn splits.
Its one strength in each split is the mean of the largest allowed strengths of the tested inputs over their class pairs.
The share of changed inputs at that strength is interpolated linearly between the shares at the two nearest strengths of the grid. Each bar joins the $2.5\%$ and $97.5\%$ quantiles of the share over the same $1{,}000$ drawn splits. The bars of the circles have their low ends at $0$ to $2.1\%$ and their high ends at $8.4$ to $12.0\%$.
For the circles, the largest share in a drawn split is $10.5$ to $20.0\%$. The proposition bounds the mean over splits: in $354$ to $449$ of a setting's $1{,}000$ drawn splits, more than $5\%$ of the tested inputs change. The bars are wider on AG News, with $100$ tested inputs a setting, than on DBpedia-14, with $324$ to $334$. The bars of the squares have their low ends at $10.7$ to $22.5\%$ and their high ends at $16.8$ to $39.6\%$. In every drawn split of every setting, fewer labels change at the allowed strengths than at the squares' one strength.
The \emph{combined scale} (\emph{class means and confidence} in Figure~\ref{fig:steering-settings}(b)) is $\mathrm{confidence}^{1-w}\,\mathrm{limit}^{w}$, with the predicted limit as $\mathrm{limit}$. Each setting's weight $w$ is the one of $1/8, 2/8, \dots, 7/8$ that allows the largest mean share of safe strengths over the other settings of its group, 1.5--1.7B or 7B: $1/8$ in every setting at 1.5--1.7B and $1/4$ at 7B.
At 7B the combined scale allows more than the confidence in all eight settings at the weights $1/8$ and $1/4$, in seven at $3/8$ and in six at $1/2$.
At the weight $1/4$ it leads the confidence by $1.7$--$4.4$ points, with intervals excluding zero in six of the eight settings.
Settings of one task share their evaluation texts, so a tested text can take part in the choice of the weight.
The choice was therefore repeated: each draw chooses the weight anew. From the settings of the same task it uses only texts outside its own test half.
In this repeated choice, each other setting's $\kappa$ is calibrated and its share of safe strengths is read on the same inputs.
With $95\%$ of the labels kept, the combined scale then allows $82\%$ of the safe strengths, against $79\%$ for the confidence.
It leads in seven of the eight settings and is $0.5$ points behind in Qwen2.5-7B on AG News at $0.90$ of depth.
With the weight chosen on the settings of the other task alone, it still leads the confidence on DBpedia-14, with intervals excluding zero.
On AG News it then differs from the confidence by $+2.0$ and $+0.9$ points for OLMo-2-7B and by $-3.6$ and $-7.1$ for Qwen2.5-7B. All four intervals contain zero.
At 1.5--1.7B, the combined scale with the weight $1/8$, chosen on the other settings of that group, exceeds the confidence on DBpedia-14, by $1.4$ and $0.9$ points with intervals excluding zero; on AG News the intervals contain zero.

\paragraph{Every level.}
Figure~\ref{fig:frontier}(b) repeats this calibration at $18$ levels $\eta$ from $0.02$ to $0.65$ and averages the eight settings at 7B.
Its horizontal axis is the share of tested inputs that keep their label at every allowed strength, and its vertical axis the share of the safe strengths that is allowed.
The shares quoted at a fixed percentage of labels kept are read from these mean curves, by linear interpolation between two levels.
At a given level a rule can keep more labels than required, so these shares can exceed the rule's share at that level.
The linear probe there is linear discriminant analysis (LDA): the class means with a Ledoit--Wolf estimate of their shared covariance.
Its scale is the strength at which its label changes, which is the predicted limit after whitening by that estimate, also capped at the grid's largest strength.
In each of the eight settings at 7B, on that setting's own curves and at $95\%$ of the labels kept, the combined scale allows more than each of the other four rules: one strength for all, the predicted limit, the confidence and this probe.
Published per-input rules add the smallest vector that brings a trained linear probe to a chosen level \cite{xu2024uncovering,cheng2026liseco}. That vector points along the probe's normal. Here the probe limits a push along the difference of two class means.

\FloatBarrier
\section{Further related work}\label{app:related}

\paragraph{Editors and the scope of an edit.}
Model editors differ in where they store an edit \cite{wang2024knowledge}.
The rank-one and low-rank weight updates of locate-and-edit methods, applied one after another, degrade the model, gradually and then sharply \cite{gupta2024forgetting}.
IKE changes no weight and edits a fact through demonstrations in the prompt \cite{zheng2023can}.
The $k$-nearest-neighbor language model stores one key for each token of a text and mixes the tokens of the nearest stored keys into every prediction, at one tuned weight \cite{khandelwal2020knnlm}.
Among memory-based editors, SERAC routes inputs judged in scope to a separate counterfactual model \cite{mitchell2022memory}. Transformer-Patcher adds neurons trained to fire on the edited input \cite{huang2023transformerpatcher}.
GRACE stores keys with radii, which shrink when a neighboring key conflicts, and replaces a layer's output when a query falls within a radius \cite{hartvigsen2023aging}.
MELO indexes low-rank adapters with a vector database that sets each edit's scope, by radii that shrink in the same way \cite{yu2024melo}. WISE trains a router between a main and a side memory, and routes on the magnitude of the side memory's contribution \cite{wang2024wise}.
MEMOIR confines each edit to a sparse set of coordinates of one feedforward layer, selected by a hash of the prompt's own activation \cite{wang2025memoir}.
NeuralDB replaces the weight update with a gated retrieval over a key-value database whose keys are inputs of a feedforward block's output projection \cite{fei2025neuraldb}.
PENME trains a projection in which the paraphrases of an edit lie near its key and gives each key a threshold fitted to them; a threshold just below the distance to the nearest irrelevant prompt is named as another option \cite{rizwan2025resolving}.
HoReN accepts a codebook match when a normalized query's cosine with its best key exceeds a threshold selected once per model \cite{fang2026horen}.
For vision-language models, BalancEdit sets the radius of a stored key between its distances to a rephrased prompt and to the prompt with a black image, at a weight chosen per model \cite{guo2025balancedit}.
Each of these editors trains or tunes its deciding part: a radius that shrinks, a weight between two distances, a routing margin, a retrieval cut-off or a classifier.
ALOE trains each edit's address inside one feedforward layer; when the address separates the edit's positive and negative hidden states, the threshold and temperature of its gate are set without training, so that the gate is exactly zero on every negative recorded for that edit \cite{li2026aloe}.
Deciding by the nearest stored key is common to GRACE, PENME, BalancEdit, NeuralDB and MEMOIR's retrieval.
With radii set halfway to reference text, the stored key that decides is also the nearest among all stored and reference keys (Proposition~\ref{prop:nearest}).
Larimar writes a fact into an episodic memory and can add rephrasings of it as further entries \cite{das2024larimar}.
RILKE applies a threshold on the cosine, as HoReN does, to adapters of a hidden state, one for each edit or, to save memory, one for a cluster of similar edits \cite{liu2026representation}.
SAKE steers the last hidden state of a prompt that lies within a tuned distance of the mean representation of a fact's paraphrases \cite{scialanga2025sake}.
When our editor reads its keys at the input of the block's output projection (Appendix~\ref{sec:eval-raw}), they are those of ROME's reading of that projection as a linear associative memory \cite{meng2022romeedit}. That reading differs from the per-neuron key-value reading of feedforward layers \cite{geva2021transformer}.
In weight updates, edits that share a subject have nearly the same key and disturb one another \cite{duan2025related}. Stored edits that share a subject disturb one another as well (Appendix~\ref{sec:eval-several}).

\paragraph{Side effects of an edit.}
CounterFact measures specificity with prompts about neighboring subjects \cite{meng2022romeedit}.
The relative entropy between the unedited and edited models' next-token distributions after those prompts extends the measurement from the true and new targets to the whole distribution; CounterFact+ states the edited fact before each of those prompts \cite{hoelscherobermaier2023detecting}.
KLOD reports that relative entropy separately for the positions of a prompt and for those that predict the answer \cite{jeong2026klod}.
Scores tied to one correct answer follow the strength of an editor's regularizer only weakly; divergences between the two models' outputs have been proposed in their place \cite{liu2026evaluatingb}.
The facts that a weight edit will disturb have been forecast from the cosines between hidden states of facts \cite{baser2026clarety}; for a stored edit, one unedited pass lists every position at which it acts.
In a model with edited weights, content about the edited subject in the prompt corrupts the answers to other questions, which has been traced to attention heads that over-weight the edited subject; a penalty on that over-weighting while the edit is fitted reduces the failure \cite{wang2025overattention}.
The edit's statement in front of an unrelated question likewise corrupts the answer \cite{zhang2025uncovering}.
Passages written after ROME or MEMIT edits contradict more of the facts that held before than passages written under in-context editing \cite{rosati2024longform}.
General capability is measured on benchmarks, where scores fall as edits accumulate for four editors on eight tasks \cite{gu2024model} and, for most of the editors tested, stay at the unedited level only within a few dozen sequential edits \cite{li2024should}.
General capability under AlphaEdit is tested on a GLUE-style~\cite{wang2018glue} suite of six tasks, where the F1 scores of LLaMA3 (8B) stay within $10$ points of the unedited model's through $3{,}000$ sequential edits in batches of $100$ \cite{fang2025alphaedit}.

\paragraph{Duration and divergence of an intervention.}
Transformer-Patcher adds its neurons to the last feedforward layer, where each acts only on the token predicted at the position where it fires \cite{huang2023transformerpatcher}.
In activation steering, one method sets the strength at every step from the relative entropy between the unsteered and the steered next-token distributions, and the strength falls once the text shows the wanted property \cite{scalena2024multiproperty}.
Decoding toward a list of words can likewise drop its guidance once the text holds them all \cite{pascual2021plugandplay}.
Here the end of an edit is read from the text, at the words of the new fact and, under the passage rule, where the text leaves the subject.
In activation steering, choosing which tokens of a generation are steered, under a fixed budget, makes the time at which an intervention acts a control of its own \cite{eshraghi2026right}.
In generative recommenders, where a few tokens name an item, one editor lets each edit act only at the position of its own token \cite{shen2026genrecedit}.
An editor that retrieves facts into the prompt also adjusts the distribution of the answer's first token. On ZsRE it scores higher this way than with every token of the answer adjusted \cite{jung2026towards}.
The divergence from an initial model has been treated as a resource spent by optimization \cite{gao2023scaling}; in Llama and Gemma models, safety alignment spends more of it on each of the first tokens of a harmful answer than on later tokens \cite{qi2024safety}.
Alignment methods have been measured against the greatest gain in reward possible at a given relative entropy from the base model \cite{paes2026theoretical}.
When the reward is $1$ on the texts that state a fact and $0$ on all others, the least relative entropy at which the expected reward is $1$ is the least information of Proposition~\ref{prop:least}.

\paragraph{Guarantees for edited networks.}
The gated value added before the output layer (Section~\ref{sec:related}) is that of the editor HLM5. Its gate is a cosine read from the unedited state \cite{dima2026certified}.
The probability bound for a detector neuron (Section~\ref{sec:related}) goes through an intrinsic dimension of the prompts' features \cite{sutton2024stealth}.
A patch on one linear region of a ReLU network, with a steep enough support network, provably leaves the outputs on non-adjacent regions unaltered \cite{fu2021sound}.
A linear program finds new parameters under which every input of a polytope provably lands in a chosen output polytope \cite{tao2024provable}.
On small networks, an exact solver or bound propagation proves that an edit removes one skill and preserves another for every input in a continuous region \cite{uddin2026certified}.
For an edit that scales one feedforward block's output in a language model, a replayable certificate records the edit and the model's answer and refusal accuracies on a fixed set of prompts before and after the edit \cite{andric2025blockcert}.
Once an update is trained, a test on unlabeled traffic that is valid at any stopping time bounds the rate at which the update changes decisions outside a region declared before training \cite{usama2026where}.

\paragraph{Steering.}
Linear probes have been used to set each input's strength, as the smallest push that moves a probe's output across a threshold \cite{xu2024uncovering,cheng2026liseco}. Later work makes the strength or the direction a function of the input and reports gains over one global coefficient \cite{lee2024conditional,wang2024sadi}.
Class statistics alone have also set the strength of each input, as the distance to the nearer class centroid \cite{dinca2026harnessing} or as the largest strength at which the steered activation stays within the $95$th percentile of the target class's Mahalanobis distances \cite{vogels2026indistribution}.
Directions built from differences of activations have been found nearly orthogonal to the gradient of a verifier's reward \cite{li2026bridging} and to the gradient of a preference between two answers \cite{li2026beyond}.
Expanding a model's output to first order in an activation change is the attribution-patching estimate, used to localize behavior to components \cite{kramar2024atp}.
Along the gradient, the strength at which the first-order expansion of a difference between two class scores reaches zero is the linearized distance to their decision boundary, which has been used as a training margin at hidden layers \cite{elsayed2018large}.
The strength that Appendix~\ref{sec:eval-steering-settings} predicts from the gradient is taken along the difference of class means.
In a per-input method whose strength grows with a linear probe's predicted error, the threshold on that error is calibrated on held-out examples so that average performance improves with a chosen probability or no steering is applied \cite{hedstrom2025steer}.
The reliability of steering varies across inputs and datasets \cite{tan2024analysing,braun2025understanding}.
The discriminability of two classes along the steering axis was found to predict the strength of the effect \cite{braun2025understanding}.
A thesis containing that study gives an intuition: when the two classes cluster around well-separated means, one constant offset can move most inputs of the source class across the class boundary \cite{braun2026understanding}.
Across 150 concepts and three models of up to 3B parameters, the share of steered generations judged to show the target concept while still answering the prompt coherently first rises and then falls as the strength grows \cite{fan2026steerable}.
For mean-difference vectors, rolling out the candidate strengths ranked highest by a classifier on the hidden states of the first few steered tokens nearly matches the success rate of an exhaustive per-prompt search with about 11\% of its decoded tokens \cite{fan2026steerable}.
Where the training activations of answers with and without a behavior separate well along their mean difference, the side of the two means' midpoint on which the representation of an answer generated under steering falls agrees closely with steering success in multiple-choice answering \cite{hundia2026sweep}.
Before steering, Corollary~\ref{cor:entry} gives the strength at which an input reaches that midpoint.
Side effects of steering are measured on benign requests, where helpfulness falls at strengths that change behavior \cite{stickland2024steering}. They are also measured on other behaviors, where the direction of the effects forecast to be largest is predicted from unsteered representations before steering, with higher accuracy than by always guessing the more common direction \cite{ong2026forecasting}.
On small networks a solver certifies, one strength at a time, whether a steering vector preserves a skill for every input in a region, and for a difference-of-means vector that region shrinks as the strength grows \cite{uddin2026certified}.
Under a smoothness condition on the later layers, a strength in closed form keeps the relative entropy of the steered next-token distribution within a budget, with constants estimated on calibration states \cite{azizi2025activation}.
Steering each query toward the mean of its nearest stored target states beats one corpus-wide difference of means on word- and clause-substitution corpora, but not the requested class's difference of means where that class fixes the answer \cite{harkness2026when}.

\paragraph{Conformal bounds and exact distances.}
Robustness certificates like those for nearest-prototype classifiers (Section~\ref{sec:related}) exist for nearest-neighbor classifiers too \cite{wang2019nnprimaldual}.
Moving-query search bounds how far a query can move before its $k$ nearest neighbors change \cite{song2001knearest}.
Randomized smoothing certifies a radius of the same kind for a smoothed classifier, holding with high probability under sampled noise \cite{cohen2019certified}. The radius of Proposition~\ref{prop:exact-k}(ii) is exact.
For survival times, conformal prediction gives a lower bound that depends on the covariates \cite{cand2023conformalized}, and for a language model a lower bound on the number of sampled answers before the first unsafe one \cite{davidov2025calibrated}.
For image classifiers, conformal prediction turns a first-order distance to the decision boundary into a lower bound on the distance at which an attack changes the label \cite{zink2026farrmac}.
For nearest-neighbor classifiers, the exact distance to a change of the label has been computed by searching the cells directly \cite{sitawarin2021adversarial}.

\paragraph{Directions in representation space.}
Given infinite data from two Gaussian classes that share a covariance, a logistic-regression probe's direction is the inverse covariance times the difference of class means \cite{marks2023geometry}.
Interventions along the difference of class means shift the gap between the model's probabilities of answering TRUE and FALSE further than interventions along a trained logistic-regression probe's direction, in seven of eight conditions \cite{marks2023geometry}.
In image classifiers at the end of training the class means align with the output layer's weights \cite{papyan2020prevalence}, while in small language models the means of the next-token classes do not \cite{wu2024linguistic}.
In zero-shot classification the direction in which hidden states separate the classes is misaligned with the difference of the label tokens' output vectors \cite{yang2025unifying}.
With examples in the prompt the nearest class mean classifies the last hidden state more accurately than the label tokens' probabilities do \cite{cho2025token}.
The direction that separates invented from real entities without error is nearly orthogonal to the one along which a model refuses to answer \cite{galeone2026perfect}.
Among persona vectors the cosine with the gradient of a logit margin ranks how strongly a vector steers \cite{bhattarai2026finitesample}.
At the input of the unembedding, under the linear representation hypothesis, a causal inner product maps the direction of a concept in the unembedding space to a direction whose addition to the representation changes that concept and no causally separable concept~\cite{park2023linear}.
Section~\ref{sec:eval-steering} compares directions in the Euclidean inner product, which need not be the causal one.

\section{Proofs}\label{app:proofs-all}

\begin{proof}[Proof of Proposition~\ref{prop:exact-k}]
For $y = x + \varepsilon u$ and any pair $(i, j)$, expanding the squares gives
\[
  d_i(y)^2 - d_j(y)^2 = d_i(x)^2 - d_j(x)^2 + 2\varepsilon \inner{u}{\theta_j - \theta_i} = \Delta_{ij} - 2\varepsilon\, c_{ij}(u)
\]
(i) $A_k(y) = A$ holds exactly when $\Delta_{ij} - 2\varepsilon c_{ij}(u) > 0$ for every $i \notin A$ and $j \in A$.
Since $\gamma_k(x) > 0$, every $\Delta_{ij}$ is positive, so a pair with $c_{ij}(u) \le 0$ satisfies the inequality for all $\varepsilon \ge 0$, and a pair with $c_{ij}(u) > 0$ satisfies it exactly for $\varepsilon < \Delta_{ij}/(2 c_{ij}(u))$.
Every inequality holds for $\varepsilon < \varepsilon^\star(x, u)$.
For $\varepsilon > \varepsilon^\star(x, u)$ the pair attaining the minimum has $d_i(y) < d_j(y)$ with $i \notin A$ and $j \in A$, so $A_k(y) \ne A$.

(ii) Let $0 < \norm{v} < r^\star(x)$ and $u = v/\norm{v}$.
By the Cauchy--Schwarz inequality $c_{ij}(u) \le \norm{\theta_i - \theta_j}$, so every ratio in the definition of $\varepsilon^\star(x, u)$ is at least $\Delta_{ij}/(2\norm{\theta_i - \theta_j}) \ge r^\star(x)$.
Hence $\varepsilon^\star(x, u) \ge r^\star(x) > \norm{v}$, and part~(i) gives $A_k(x + v) = A$.
For the converse, let $(i, j)$ attain $r^\star(x)$; the prototypes $\theta_i$ and $\theta_j$ are distinct because $d_i(x) > d_j(x)$.
With $u = (\theta_i - \theta_j)/\norm{\theta_i - \theta_j}$ the ratio for this pair is $r^\star(x)$, so $\varepsilon^\star(x, u) \le r^\star(x)$.
For $r > r^\star(x)$ and any $\varepsilon \in (r^\star(x), r)$, part~(i) gives $A_k(x + \varepsilon u) \ne A$ with $\norm{\varepsilon u} < r$.

(iii) For $i \notin A$ and $j \in A$, $d_i(x) \ge d_{(k+1)}(x)$ and $d_j(x) \le d_{(k)}(x)$, so $d_i(x) - d_j(x) \ge \gamma_k(x)$.
The triangle inequality gives $\norm{\theta_i - \theta_j} \le d_i(x) + d_j(x)$, and therefore
\[
  \Delta_{ij} = \big(d_i(x) - d_j(x)\big)\big(d_i(x) + d_j(x)\big) \ge \gamma_k(x)\, \norm{\theta_i - \theta_j}
\]
so every ratio in the definition of $r^\star(x)$ is at least $\gamma_k(x)/2$.
A ratio equals $\gamma_k(x)/2$ exactly when $d_i(x) = d_{(k+1)}(x)$, $d_j(x) = d_{(k)}(x)$ and $\norm{\theta_i - \theta_j} = d_i(x) + d_j(x)$, and the last equality holds exactly when $x$ lies on the segment joining $\theta_j$ to $\theta_i$.
\end{proof}

\begin{proof}[Proof of Proposition~\ref{prop:exact}]
This is part~(i) of Proposition~\ref{prop:exact-k} with $k = 1$ and $A = \{j\}$.
\end{proof}

\begin{proof}[Proof of Proposition~\ref{prop:reach}]
(i) An edit adds vectors to the output of the edited block and to nothing else.
By hypothesis no key at that block depends on this output, so every key there equals its value in the unedited model.
In a transformer layer whose feedforward block reads the hidden state after the layer's attention, the hypothesis holds because that attention reads only the outputs of earlier layers.
The rule that adds a stored vector is evaluated on these keys, so one is added at exactly the positions of $P$.

(ii) For every $t < \min P$ this is Proposition~\ref{prop:local}(i) with one changed block. The output of this block is a function of its key, and it differs from the unedited block's only at keys that fire.
\end{proof}

\begin{proof}[Proof of Proposition~\ref{prop:local}]
(i) Take the positions up to $t$ in order and, at each of them, the computations in the order in which the models make them.
Suppose that all earlier values agree in the two runs.
A shared computation then reads equal values and gives equal values.
At a changed block the two keys agree. They lie outside $F_\ell$, since one of them comes from the run named in the statement, so the two blocks have the same output there.
By induction every value at a position up to $t$ agrees.

(ii) Suppose that both texts agree up to a position $s \le t$, as they do on the prompt.
By (i), applied to this text, both models have the same outputs at every position up to $s$. The rule then chooses the same token for position $s + 1$.
By induction the two texts agree through position $t + 1$.
\end{proof}

\begin{proof}[Proof of Proposition~\ref{prop:nearest}]
(i) Let $z$ fire, with $\norm{z - b} < r(b)$ for a stored key $b$, and let $c$ be a stored key nearest to $z$.
Let $n \in N$ with $n \ne b$.
Then $\norm{b - n} \ge 2\rho_N(b) \ge 2 r(b)$, and the triangle inequality gives
\[
  \norm{z - n} \ge \norm{b - n} - \norm{z - b} > 2 r(b) - r(b) > \norm{z - b} \ge \norm{z - c}
\]
A reference key that is not a stored key differs from $b$, which proves the first claim.
If $z$ is itself a reference key and $z \ne b$, the display with $n = z$ reads $0 > \norm{z - b}$, which is impossible, so $z = b$.

(ii) A key fires when it lies in the union of the balls of all stored keys.
No radius depends on what else is stored, so that union is the union over the edits of what each reaches alone.
The vector added at a firing key is that of the last-stored edit among those that hold a stored key at the least distance from the key.
A further edit changes that set of edits only if one of its stored keys lies at that distance or nearer.
\end{proof}

\begin{proof}[Proof of Lemma~\ref{lem:cut}]
Let $\norm{z - c} < \min\{r(c), h(c)\}$.
Then $z$ fires under the radii $r$.
For a stored key $c'$ of another edit, $\norm{z - c'} \ge \norm{c - c'} - \norm{z - c} \ge 2h(c) - \norm{z - c} > \norm{z - c}$.
So every stored key nearest to $z$ belongs to $(C, \nu)$ and to no other edit, and $z$ receives $\nu$.
\end{proof}

\begin{proof}[Proof of Proposition~\ref{prop:address}]
(i) Under both laws $Az$ is Gaussian with covariance $A S A^\top = I_k$, so the two densities share their normalization, which gives the ratio.
Let $a = \norm{A(z - n)}$ for a reference key with $An \ne Ac$.
Then $\norm{A(c - n)} \ge 2\rho$, so $a \ge 2\rho - \varepsilon > 0$ and the ratio is $\tfrac12(a^2 - \varepsilon^2) \ge \tfrac12\big((2\rho - \varepsilon)^2 - \varepsilon^2\big) = 2\rho(\rho - \varepsilon)$.

(ii) If the rows of $A$ are linearly dependent, dropping rows that depend on the others leaves the mutual information unchanged, so let $A$ have $j \le k$ independent rows.
An invertible map of the image changes nothing either, so let $A S A^\top = I_j$, that is, $A = V^\top S^{-1/2}$ with $V^\top V = I_j$.
Given $M$, the image is Gaussian with covariance $I_j$, and without conditioning its covariance is $V^\top G V$ with $G = S^{-1/2}(B + S)S^{-1/2}$.
The mutual information is therefore $\tfrac12 \log\det(V^\top G V)$.
By Cauchy's interlacing theorem the $i$-th largest eigenvalue of $V^\top G V$ is at most $\lambda_i$, so the value is at most $\tfrac12 \sum_{i \le j} \log \lambda_i$.
Every $\lambda_i$ is at least one, since $G - I_d = S^{-1/2} B S^{-1/2}$ is positive semidefinite, so the sum to $k \le d$ is at least as large.
With $j = k$ and $V = (u_1, \dots, u_k)$ the matrix $V^\top G V$ is diagonal with entries $\lambda_1, \dots, \lambda_k$, which gives equality.
\end{proof}

\begin{proof}[Proof of Proposition~\ref{prop:least}]
(i) A law $\mathcal{Q}$ with $\mathcal{Q}(E) = 1$ and finite relative entropy has $\KL{\mathcal{Q}}{\mathcal{P}} = \KL{\mathcal{Q}}{\mathcal{Q}^\star} + \log 1/\mathcal{P}(E)$, since $\mathcal{Q}^\star$ has density $1/\mathcal{P}(E)$ with respect to $\mathcal{P}$ on $E$.
The first term is zero exactly when $\mathcal{Q} = \mathcal{Q}^\star$.

(ii) Let $x_1, \dots, x_t$ be tokens for which $\tau \le t$ and $E$ holds.
Both are decided by these tokens, so $E$ contains every sequence that starts with them.
Conditioning on $E$ then multiplies the probability of each such sequence by the same factor $1/\mathcal{P}(E)$, and the conditional distribution of the next token is unchanged.

(iii) The chain rule for relative entropy, applied to the tokens up to $\tau$, equates the expected sum to the relative entropy between the laws of these tokens, $(X_1, \dots, X_\tau)$, under $\mathcal{Q}$ and $\mathcal{P}$.
The event $E$ is decided by these tokens and has probability one under the first law and $\mathcal{P}(E)$ under the second, so by the data processing inequality that relative entropy is at least $\log 1/\mathcal{P}(E)$.
\end{proof}

\begin{proof}[Proof of Proposition~\ref{prop:scope}]
(i) No key depends on the block's output, so the keys, and with them the positions that fire, are the same whichever vectors are added.
The fires with $p \le t < \bar p$ are then decided by the tokens up to $t$.
By causality the prediction after position $t$ is a function of those tokens alone.
A family of next-token distributions, one for each nonempty prefix, defines one law of continuations.
Where no fire is in force nothing is added.

(ii) Let the two laws draw tokens from the same prompt under the coupling that, while the sequences agree, draws the next token of both from a maximal coupling of their next-token distributions.
At a step $t$ at which no fire is in force on the common prefix the two distributions are equal, so the sequences stay together.
So the first difference among the first $T$ tokens comes at a step $t$ with $t_0 \le t < T$ at which a fire is in force on the unedited model's own sequence.
The total variation distance is at most the probability of a difference.

(iii) This is the chain rule for relative entropy, with the terms at which no fire is in force equal to zero because the two next-token distributions are equal there.
\end{proof}

\begin{proof}[Proof of Corollary~\ref{cor:entry}]
The expansion in the proof of Proposition~\ref{prop:exact-k}, applied to the pair $(t, i)$ and the direction $\hat u$, gives $d_t(x + \varepsilon \hat u)^2 - d_i(x + \varepsilon \hat u)^2 = b_i - \varepsilon a_i$.
The prototype $\theta_t$ is the nearest one exactly when $b_i - \varepsilon a_i < 0$ for every $i \ne t$.
For $a_i > 0$ this reads $\varepsilon > b_i/a_i$, for $a_i < 0$ it reads $\varepsilon < b_i/a_i$, and for $a_i = 0$ it holds for all $\varepsilon$ or for none according to the sign of $b_i$; the intersection over $i$ is the stated interval.
For $i = s$, $a_s = 2\inner{\hat u}{\theta_t - \theta_s} = 2\norm{\theta_t - \theta_s}$, and $b_s = -2\inner{x}{\theta_t - \theta_s} + \norm{\theta_t}^2 - \norm{\theta_s}^2 = 2\inner{m - x}{\theta_t - \theta_s}$, so $b_s/a_s = \inner{\hat u}{m - x}$.
\end{proof}

\begin{proof}[Proof of Corollary~\ref{cor:curve}]
With $K = 2$ the interval of Corollary~\ref{cor:entry} is $(\inner{\hat u}{m - x}, \infty)$, so $x + \alpha \delta \hat u$ is assigned to $\theta_t$ exactly when $\alpha\delta > \inner{\hat u}{m - x}$, that is, when $\alpha > \alpha(x)$.
Since $\alpha(x) = (\inner{\hat u}{m} - \inner{\hat u}{x})/\delta$ is an affine function of $\inner{\hat u}{x}$, its mean is $\inner{\hat u}{m - \mu}/\delta$ and its standard deviation is $\sigma_\parallel/\delta$.
\end{proof}

\begin{proof}[Proof of Proposition~\ref{prop:conformal}]
Write $x_{n+1} = x$, $S_i = S(x_i)$ and $\ell = \lfloor \eta(n+1) \rfloor$, so that $1 \le \ell \le n$.
For $1 \le i \le n+1$ let $\kappa_i$ be the $\ell$-th smallest of the $n$ scores other than $S_i$; then $\kappa_{n+1} = \kappa$.
The label of $x$ first changes at the strength $\tau_{st}(x)$, so class pair $(s, t)$ changes it at a strength of the grid below $\kappa\, g_{st}(x)$ exactly when $\tau_{st}(x) < \kappa\, g_{st}(x)$.
Some pair for which $x$ is protected does so exactly when $S_{n+1} < \kappa_{n+1}$.

Let $B$ be the set of indices $i$ with $S_i < \kappa_i$.
For $i \in B$, fewer than $\ell$ of the other scores are at most $S_i$, since otherwise $\kappa_i \le S_i$.
If $B$ is not empty, let $i$ be a member of $B$ with the largest score in $B$.
The scores of the other members of $B$ are at most $S_i$, so there are fewer than $\ell$ of them, and $\lvert B \rvert \le \ell$.
By exchangeability every index is in $B$ with the same probability, and therefore
\[
  \text{Pr}(S_{n+1} < \kappa_{n+1}) = \frac{\mathbb{E}\lvert B \rvert}{n+1} \le \frac{\ell}{n+1} \le \eta
\]
When the scores are almost surely distinct, $B$ holds the indices of the $\ell$ smallest scores and the probability is exactly $\ell/(n+1)$.
\end{proof}

\end{document}